\PassOptionsToPackage{table}{xcolor}
\documentclass[10pt,twocolumn,letterpaper]{article}
\pdftrailerid{}
\usepackage[pagenumbers]{cvpr}
\usepackage[T1]{fontenc}
\usepackage{textcomp}%
\renewcommand{\ttdefault}{lmtt}
\newcommand{\tvfigfonts}{\renewcommand{\sfdefault}{lmss}\renewcommand{\ttdefault}{lmtt}%
  \renewcommand{\tiny}{\fontsize{5}{6}\selectfont}\renewcommand{\scriptsize}{\fontsize{6}{7}\selectfont}%
  \renewcommand{\footnotesize}{\fontsize{7}{8}\selectfont}\renewcommand{\small}{\fontsize{8}{10}\selectfont}}
\usepackage{array}
\usepackage{multirow}
\usepackage{listings}
\usepackage{pifont}
\usepackage{tikz}
\usetikzlibrary{positioning}
\usepackage{algorithm}
\usepackage{algorithmic}

\definecolor{tkTV}{HTML}{EB6834}%
\definecolor{tkSS}{HTML}{2A78D6}%
\definecolor{tkIG}{HTML}{1BAF7A}%
\definecolor{tkTVHalf}{HTML}{F5B49A}%
\definecolor{tkBadge}{HTML}{EB6834}%
\definecolor{tkBoxFill}{HTML}{F6F6F3}%
\definecolor{tkBoxStroke}{HTML}{E7E7E3}%
\definecolor{tkPulled}{HTML}{4A3AA7}%
\definecolor{tkUnstable}{HTML}{D03B3B}%
\definecolor{tkMoved}{HTML}{C98500}%
\definecolor{tkSimGeom}{HTML}{D8D5CF}%
\definecolor{tkCollFixed}{HTML}{D6D3CC}%
\definecolor{tkCollFixedEdge}{HTML}{A8A49B}%
\definecolor{tkCollMoving}{HTML}{8C80DB}%
\definecolor{tkCollMovingEdge}{HTML}{4A3AA7}%
\definecolor{tkInk}{HTML}{0F1115}%
\definecolor{tkInkTwo}{HTML}{2A2F38}%
\definecolor{tkMuted}{HTML}{5D6471}%
\definecolor{tkFaint}{HTML}{8A909B}%
\definecolor{tkHairline}{HTML}{E7E7E3}%
\definecolor{tkTint}{HTML}{F6F6F3}%
\definecolor{tkGrid}{HTML}{E4E3DF}%
\definecolor{tkAxis}{HTML}{52514E}%
\definecolor{tkField}{HTML}{F6F6F3}%
\definecolor{tkTVRow}{HTML}{FDF0EB}%
\definecolor{tkTVDark}{HTML}{D95926}%
\definecolor{tkSSDark}{HTML}{3987E5}%
\definecolor{tkIGDark}{HTML}{199E70}%
\definecolor{tkDarkSurface}{HTML}{0B0C0F}%

\providecommand{\tkbadge}[1]{\tikz[baseline=(tkb.base)]\node[circle,fill=tkBadge,text=white,inner sep=0pt,minimum size=1.25em,font=\sffamily\bfseries\footnotesize](tkb){#1};}
\providecommand{\mkTV}{\tikz[baseline=-0.6ex]\fill[tkTV,draw=white,line width=0.25pt] (0,0) circle (2.2pt);}
\providecommand{\mkSS}{\tikz[baseline=-0.6ex]\fill[tkSS,draw=white,line width=0.25pt] (-2pt,-2pt) rectangle (2pt,2pt);}
\providecommand{\mkIG}{\tikz[baseline=-0.6ex]\fill[tkIG,draw=white,line width=0.25pt] (-2.3pt,-1.6pt) -- (2.3pt,-1.6pt) -- (0,2.4pt) -- cycle;}
\definecolor{tkEG}{HTML}{7D3C98}%
\definecolor{tkEGDark}{HTML}{B8509F}%
\providecommand{\mkEG}{\tikz[baseline=-0.6ex]\fill[tkEG,draw=white,line width=0.25pt] (0,-2.6pt) -- (2.6pt,0) -- (0,2.6pt) -- (-2.6pt,0) -- cycle;}
\definecolor{tkCodeRel}{HTML}{C4501F}%
\definecolor{tkCodeStr}{HTML}{8B2252}%
\definecolor{tkCodeNum}{HTML}{AF49A1}%
\DeclareRobustCommand{\hlE}[1]{\textcolor{tkCodeNum}{\underline{#1}}}%
\DeclareRobustCommand{\hlL}[1]{\textcolor{tkFaint}{#1}}%
\expandafter\def\csname tkensopath1\endcsname{(3.60,2.52) -- (3.51,2.89) -- (3.34,3.22) -- (3.12,3.53) -- (2.88,3.81) -- (2.61,4.08) -- (2.31,4.32) -- (1.98,4.54) -- (1.64,4.73) -- (1.27,4.88) -- (0.90,5.01) -- (0.50,5.10) -- (0.10,5.16) -- (-0.30,5.18) -- (-0.71,5.17) -- (-1.12,5.12) -- (-1.52,5.04) -- (-1.91,4.92) -- (-2.30,4.76) -- (-2.67,4.57) -- (-3.02,4.35) -- (-3.35,4.10) -- (-3.66,3.83) -- (-3.94,3.52) -- (-4.20,3.20) -- (-4.43,2.85) -- (-4.62,2.49) -- (-4.79,2.12) -- (-4.92,1.73) -- (-5.03,1.33) -- (-5.10,0.93) -- (-5.13,0.53) -- (-5.14,0.13) -- (-5.11,-0.27) -- (-5.05,-0.67) -- (-4.96,-1.06) -- (-4.85,-1.44) -- (-4.70,-1.81) -- (-4.53,-2.16) -- (-4.33,-2.50) -- (-4.11,-2.82) -- (-3.87,-3.13) -- (-3.60,-3.42) -- (-3.32,-3.68) -- (-3.02,-3.93) -- (-2.70,-4.15) -- (-2.37,-4.35) -- (-2.02,-4.52) -- (-1.66,-4.67) -- (-1.30,-4.79) -- (-0.92,-4.89) -- (-0.53,-4.96) -- (-0.15,-5.00) -- (0.25,-5.02) -- (0.64,-5.00) -- (1.04,-4.96) -- (1.43,-4.88) -- (1.81,-4.78) -- (2.19,-4.65) -- (2.56,-4.48) -- (2.92,-4.29) -- (3.26,-4.07) -- (3.59,-3.82) -- (3.89,-3.54) -- (4.18,-3.24) -- (3.51,-2.73) -- (3.25,-2.96) -- (2.97,-3.16) -- (2.68,-3.35) -- (2.39,-3.51) -- (2.08,-3.64) -- (1.77,-3.75) -- (1.45,-3.83) -- (1.14,-3.89) -- (0.82,-3.93) -- (0.51,-3.94) -- (0.19,-3.93) -- (-0.11,-3.90) -- (-0.41,-3.85) -- (-0.71,-3.78) -- (-1.00,-3.69) -- (-1.27,-3.58) -- (-1.54,-3.45) -- (-1.80,-3.31) -- (-2.05,-3.15) -- (-2.29,-2.97) -- (-2.51,-2.78) -- (-2.72,-2.58) -- (-2.91,-2.36) -- (-3.09,-2.13) -- (-3.26,-1.88) -- (-3.41,-1.63) -- (-3.54,-1.36) -- (-3.65,-1.08) -- (-3.74,-0.80) -- (-3.81,-0.51) -- (-3.86,-0.21) -- (-3.89,0.10) -- (-3.89,0.40) -- (-3.87,0.71) -- (-3.83,1.02) -- (-3.76,1.32) -- (-3.67,1.62) -- (-3.55,1.92) -- (-3.41,2.20) -- (-3.25,2.47) -- (-3.06,2.73) -- (-2.85,2.98) -- (-2.62,3.20) -- (-2.37,3.41) -- (-2.10,3.60) -- (-1.81,3.76) -- (-1.52,3.90) -- (-1.21,4.01) -- (-0.89,4.09) -- (-0.57,4.15) -- (-0.24,4.18) -- (0.08,4.19) -- (0.41,4.16) -- (0.73,4.11) -- (1.05,4.03) -- (1.36,3.93) -- (1.66,3.80) -- (1.95,3.65) -- (2.22,3.48) -- (2.48,3.29) -- (2.73,3.08) -- (2.96,2.86) -- (3.18,2.62) -- (3.44,2.41) -- cycle (3.06,-3.42) -- (3.30,-3.24) -- (3.53,-3.04) -- (3.74,-2.82) -- (3.95,-2.58) -- (4.13,-2.33) -- (4.30,-2.07) -- (4.45,-1.79) -- (4.58,-1.51) -- (4.69,-1.21) -- (4.79,-0.91) -- (4.86,-0.59) -- (4.91,-0.28) -- (4.91,-0.28) -- (4.84,-0.59) -- (4.74,-0.90) -- (4.63,-1.19) -- (4.50,-1.48) -- (4.35,-1.75) -- (4.18,-2.01) -- (4.00,-2.26) -- (3.80,-2.49) -- (3.59,-2.70) -- (3.37,-2.90) -- (3.14,-3.08) -- (2.90,-3.25) -- cycle (3.29,-3.68) -- (3.67,-3.36) -- (4.02,-2.99) -- (4.33,-2.59) -- (4.60,-2.16) -- (4.82,-1.69) -- (4.99,-1.21) -- (5.11,-0.70) -- (5.17,-0.19) -- (5.17,0.33) -- (5.12,0.85) -- (5.02,1.37) -- (4.86,1.86) -- (4.86,1.86) -- (5.01,1.36) -- (5.09,0.85) -- (5.12,0.33) -- (5.09,-0.18) -- (5.00,-0.69) -- (4.86,-1.18) -- (4.67,-1.64) -- (4.43,-2.08) -- (4.15,-2.48) -- (3.83,-2.85) -- (3.48,-3.18) -- (3.11,-3.47) -- cycle (3.47,-3.88) -- (3.80,-3.60) -- (4.10,-3.28) -- (4.38,-2.94) -- (4.62,-2.58) -- (4.83,-2.19) -- (5.01,-1.79) -- (5.15,-1.37) -- (5.26,-0.94) -- (5.32,-0.50) -- (5.34,-0.06) -- (5.33,0.38) -- (5.27,0.82) -- (5.27,0.82) -- (5.31,0.38) -- (5.31,-0.06) -- (5.27,-0.50) -- (5.19,-0.93) -- (5.07,-1.35) -- (4.91,-1.75) -- (4.72,-2.14) -- (4.50,-2.51) -- (4.24,-2.85) -- (3.96,-3.17) -- (3.66,-3.47) -- (3.34,-3.73) -- cycle}%
\expandafter\def\csname tkensopath2\endcsname{(2.20,4.14) -- (1.92,4.41) -- (1.59,4.60) -- (1.24,4.75) -- (0.88,4.86) -- (0.50,4.94) -- (0.12,4.99) -- (-0.27,5.00) -- (-0.65,4.98) -- (-1.04,4.92) -- (-1.42,4.83) -- (-1.79,4.70) -- (-2.14,4.55) -- (-2.49,4.37) -- (-2.81,4.15) -- (-3.12,3.92) -- (-3.40,3.66) -- (-3.67,3.37) -- (-3.91,3.07) -- (-4.12,2.75) -- (-4.31,2.42) -- (-4.47,2.07) -- (-4.60,1.71) -- (-4.71,1.35) -- (-4.78,0.98) -- (-4.83,0.60) -- (-4.85,0.23) -- (-4.85,-0.15) -- (-4.81,-0.52) -- (-4.75,-0.89) -- (-4.67,-1.26) -- (-4.55,-1.61) -- (-4.42,-1.96) -- (-4.26,-2.30) -- (-4.07,-2.62) -- (-3.86,-2.94) -- (-3.63,-3.23) -- (-3.38,-3.51) -- (-3.11,-3.78) -- (-2.82,-4.02) -- (-2.51,-4.25) -- (-2.18,-4.45) -- (-1.84,-4.63) -- (-1.49,-4.78) -- (-1.12,-4.91) -- (-0.74,-5.01) -- (-0.35,-5.08) -- (0.04,-5.13) -- (0.44,-5.14) -- (0.84,-5.12) -- (1.24,-5.07) -- (1.64,-4.99) -- (2.03,-4.87) -- (2.41,-4.72) -- (2.79,-4.55) -- (3.14,-4.34) -- (3.49,-4.10) -- (3.81,-3.83) -- (4.10,-3.54) -- (4.38,-3.22) -- (4.62,-2.88) -- (4.84,-2.51) -- (5.03,-2.13) -- (5.18,-1.74) -- (5.30,-1.33) -- (4.51,-1.14) -- (4.38,-1.47) -- (4.23,-1.80) -- (4.05,-2.11) -- (3.85,-2.40) -- (3.63,-2.67) -- (3.38,-2.91) -- (3.12,-3.14) -- (2.84,-3.34) -- (2.55,-3.52) -- (2.25,-3.67) -- (1.94,-3.79) -- (1.62,-3.89) -- (1.30,-3.96) -- (0.98,-4.01) -- (0.66,-4.03) -- (0.34,-4.03) -- (0.03,-4.00) -- (-0.27,-3.95) -- (-0.57,-3.88) -- (-0.86,-3.78) -- (-1.14,-3.67) -- (-1.41,-3.54) -- (-1.67,-3.39) -- (-1.91,-3.23) -- (-2.14,-3.05) -- (-2.35,-2.86) -- (-2.55,-2.65) -- (-2.74,-2.44) -- (-2.91,-2.21) -- (-3.06,-1.97) -- (-3.20,-1.73) -- (-3.32,-1.47) -- (-3.43,-1.21) -- (-3.51,-0.95) -- (-3.59,-0.67) -- (-3.64,-0.39) -- (-3.67,-0.11) -- (-3.69,0.17) -- (-3.68,0.46) -- (-3.66,0.75) -- (-3.61,1.03) -- (-3.54,1.32) -- (-3.46,1.60) -- (-3.35,1.88) -- (-3.22,2.15) -- (-3.07,2.41) -- (-2.90,2.66) -- (-2.70,2.90) -- (-2.49,3.13) -- (-2.26,3.34) -- (-2.01,3.53) -- (-1.74,3.70) -- (-1.46,3.86) -- (-1.17,3.99) -- (-0.86,4.09) -- (-0.55,4.17) -- (-0.23,4.23) -- (0.10,4.26) -- (0.43,4.26) -- (0.77,4.24) -- (1.10,4.19) -- (1.43,4.12) -- (1.76,4.03) -- (2.11,3.97) -- cycle (4.41,-2.00) -- (4.54,-1.72) -- (4.66,-1.42) -- (4.75,-1.12) -- (4.81,-0.81) -- (4.86,-0.50) -- (4.88,-0.18) -- (4.88,0.13) -- (4.86,0.45) -- (4.82,0.76) -- (4.75,1.07) -- (4.67,1.37) -- (4.56,1.67) -- (4.56,1.67) -- (4.65,1.36) -- (4.71,1.06) -- (4.76,0.75) -- (4.78,0.44) -- (4.78,0.13) -- (4.75,-0.18) -- (4.71,-0.48) -- (4.65,-0.78) -- (4.56,-1.08) -- (4.46,-1.36) -- (4.34,-1.64) -- (4.20,-1.91) -- cycle (4.71,-2.14) -- (4.91,-1.66) -- (5.05,-1.17) -- (5.14,-0.66) -- (5.18,-0.14) -- (5.15,0.37) -- (5.07,0.88) -- (4.93,1.37) -- (4.75,1.84) -- (4.52,2.29) -- (4.24,2.71) -- (3.92,3.10) -- (3.57,3.44) -- (3.57,3.44) -- (3.91,3.09) -- (4.21,2.69) -- (4.47,2.27) -- (4.68,1.81) -- (4.83,1.34) -- (4.94,0.85) -- (4.99,0.36) -- (4.99,-0.14) -- (4.94,-0.63) -- (4.83,-1.12) -- (4.68,-1.58) -- (4.47,-2.03) -- cycle (4.95,-2.24) -- (5.12,-1.83) -- (5.25,-1.41) -- (5.34,-0.97) -- (5.39,-0.53) -- (5.39,-0.08) -- (5.36,0.36) -- (5.29,0.79) -- (5.18,1.22) -- (5.03,1.63) -- (4.84,2.02) -- (4.63,2.39) -- (4.38,2.74) -- (4.38,2.74) -- (4.61,2.38) -- (4.82,2.01) -- (4.98,1.61) -- (5.11,1.20) -- (5.20,0.78) -- (5.26,0.35) -- (5.27,-0.08) -- (5.25,-0.51) -- (5.18,-0.94) -- (5.08,-1.36) -- (4.95,-1.77) -- (4.77,-2.16) -- cycle}%
\expandafter\def\csname tkensopath3\endcsname{(4.28,1.56) -- (4.23,1.93) -- (4.09,2.27) -- (3.92,2.60) -- (3.71,2.91) -- (3.47,3.19) -- (3.21,3.46) -- (2.93,3.70) -- (2.62,3.92) -- (2.31,4.12) -- (1.97,4.28) -- (1.63,4.42) -- (1.27,4.54) -- (0.91,4.63) -- (0.54,4.68) -- (0.17,4.72) -- (-0.20,4.72) -- (-0.57,4.70) -- (-0.94,4.65) -- (-1.31,4.57) -- (-1.67,4.46) -- (-2.03,4.33) -- (-2.37,4.18) -- (-2.70,4.00) -- (-3.03,3.79) -- (-3.33,3.56) -- (-3.63,3.30) -- (-3.90,3.02) -- (-4.15,2.72) -- (-4.38,2.41) -- (-4.59,2.07) -- (-4.78,1.71) -- (-4.93,1.34) -- (-5.06,0.95) -- (-5.16,0.55) -- (-5.23,0.14) -- (-5.26,-0.27) -- (-5.26,-0.69) -- (-5.23,-1.11) -- (-5.16,-1.53) -- (-5.05,-1.94) -- (-4.91,-2.35) -- (-4.74,-2.75) -- (-4.53,-3.13) -- (-4.29,-3.49) -- (-4.02,-3.83) -- (-3.71,-4.15) -- (-3.38,-4.45) -- (-3.03,-4.71) -- (-2.65,-4.94) -- (-2.26,-5.14) -- (-1.85,-5.31) -- (-1.42,-5.44) -- (-0.99,-5.53) -- (-0.55,-5.58) -- (-0.10,-5.59) -- (0.34,-5.57) -- (0.77,-5.51) -- (1.20,-5.41) -- (1.62,-5.27) -- (2.02,-5.10) -- (2.40,-4.90) -- (2.76,-4.67) -- (3.10,-4.41) -- (3.42,-4.12) -- (2.86,-3.45) -- (2.58,-3.67) -- (2.29,-3.87) -- (1.98,-4.04) -- (1.65,-4.19) -- (1.32,-4.31) -- (0.98,-4.40) -- (0.63,-4.46) -- (0.27,-4.49) -- (-0.08,-4.50) -- (-0.44,-4.47) -- (-0.79,-4.41) -- (-1.13,-4.32) -- (-1.46,-4.21) -- (-1.78,-4.06) -- (-2.09,-3.89) -- (-2.38,-3.69) -- (-2.64,-3.48) -- (-2.89,-3.23) -- (-3.12,-2.98) -- (-3.32,-2.70) -- (-3.49,-2.41) -- (-3.64,-2.11) -- (-3.76,-1.80) -- (-3.85,-1.48) -- (-3.92,-1.16) -- (-3.96,-0.84) -- (-3.97,-0.52) -- (-3.96,-0.20) -- (-3.93,0.11) -- (-3.87,0.41) -- (-3.78,0.71) -- (-3.68,1.00) -- (-3.56,1.27) -- (-3.42,1.54) -- (-3.26,1.79) -- (-3.08,2.02) -- (-2.89,2.24) -- (-2.69,2.45) -- (-2.48,2.64) -- (-2.25,2.81) -- (-2.01,2.97) -- (-1.77,3.12) -- (-1.51,3.24) -- (-1.25,3.35) -- (-0.99,3.44) -- (-0.71,3.51) -- (-0.43,3.57) -- (-0.15,3.61) -- (0.13,3.62) -- (0.42,3.62) -- (0.71,3.60) -- (1.00,3.56) -- (1.29,3.50) -- (1.58,3.42) -- (1.86,3.32) -- (2.14,3.19) -- (2.41,3.05) -- (2.67,2.88) -- (2.92,2.69) -- (3.17,2.48) -- (3.40,2.26) -- (3.62,2.01) -- (3.83,1.75) -- (4.08,1.49) -- cycle (2.33,-4.16) -- (2.59,-3.99) -- (2.83,-3.79) -- (3.07,-3.58) -- (3.28,-3.36) -- (3.48,-3.12) -- (3.66,-2.87) -- (3.83,-2.61) -- (3.98,-2.35) -- (4.10,-2.07) -- (4.22,-1.79) -- (4.31,-1.50) -- (4.38,-1.21) -- (4.38,-1.21) -- (4.29,-1.49) -- (4.17,-1.77) -- (4.04,-2.04) -- (3.90,-2.30) -- (3.73,-2.55) -- (3.55,-2.79) -- (3.36,-3.02) -- (3.15,-3.23) -- (2.93,-3.43) -- (2.70,-3.62) -- (2.46,-3.79) -- (2.21,-3.95) -- cycle (2.50,-4.47) -- (2.92,-4.17) -- (3.30,-3.82) -- (3.64,-3.44) -- (3.94,-3.03) -- (4.19,-2.59) -- (4.39,-2.13) -- (4.55,-1.66) -- (4.66,-1.18) -- (4.72,-0.70) -- (4.73,-0.22) -- (4.71,0.26) -- (4.64,0.73) -- (4.64,0.73) -- (4.69,0.26) -- (4.70,-0.22) -- (4.66,-0.69) -- (4.57,-1.16) -- (4.44,-1.62) -- (4.27,-2.07) -- (4.05,-2.50) -- (3.78,-2.91) -- (3.48,-3.29) -- (3.14,-3.64) -- (2.77,-3.95) -- (2.36,-4.23) -- cycle (2.64,-4.72) -- (3.00,-4.45) -- (3.34,-4.16) -- (3.65,-3.83) -- (3.92,-3.48) -- (4.16,-3.12) -- (4.37,-2.73) -- (4.54,-2.34) -- (4.68,-1.93) -- (4.78,-1.52) -- (4.85,-1.10) -- (4.88,-0.69) -- (4.88,-0.27) -- (4.88,-0.27) -- (4.86,-0.68) -- (4.82,-1.10) -- (4.73,-1.50) -- (4.61,-1.90) -- (4.46,-2.29) -- (4.28,-2.67) -- (4.06,-3.04) -- (3.81,-3.38) -- (3.53,-3.71) -- (3.23,-4.01) -- (2.89,-4.29) -- (2.54,-4.54) -- cycle}%
\expandafter\def\csname tkensopath4\endcsname{(2.78,3.09) -- (2.59,3.37) -- (2.34,3.60) -- (2.07,3.80) -- (1.78,3.98) -- (1.48,4.13) -- (1.16,4.26) -- (0.83,4.37) -- (0.49,4.45) -- (0.15,4.51) -- (-0.21,4.54) -- (-0.56,4.55) -- (-0.92,4.53) -- (-1.28,4.48) -- (-1.64,4.40) -- (-2.00,4.30) -- (-2.35,4.17) -- (-2.69,4.01) -- (-3.02,3.83) -- (-3.34,3.61) -- (-3.64,3.37) -- (-3.93,3.11) -- (-4.20,2.82) -- (-4.44,2.50) -- (-4.66,2.17) -- (-4.86,1.81) -- (-5.02,1.44) -- (-5.15,1.05) -- (-5.26,0.65) -- (-5.32,0.24) -- (-5.36,-0.17) -- (-5.36,-0.59) -- (-5.32,-1.01) -- (-5.24,-1.43) -- (-5.14,-1.84) -- (-4.99,-2.24) -- (-4.81,-2.62) -- (-4.60,-2.99) -- (-4.36,-3.35) -- (-4.08,-3.68) -- (-3.78,-3.98) -- (-3.46,-4.26) -- (-3.11,-4.51) -- (-2.75,-4.73) -- (-2.36,-4.91) -- (-1.97,-5.06) -- (-1.56,-5.18) -- (-1.15,-5.27) -- (-0.73,-5.31) -- (-0.32,-5.33) -- (0.10,-5.31) -- (0.51,-5.26) -- (0.91,-5.17) -- (1.30,-5.05) -- (1.68,-4.91) -- (2.05,-4.73) -- (2.39,-4.53) -- (2.72,-4.31) -- (3.03,-4.06) -- (3.32,-3.79) -- (3.58,-3.50) -- (3.83,-3.20) -- (4.04,-2.87) -- (4.24,-2.54) -- (4.40,-2.19) -- (3.66,-1.82) -- (3.50,-2.10) -- (3.33,-2.36) -- (3.13,-2.62) -- (2.92,-2.85) -- (2.69,-3.07) -- (2.45,-3.28) -- (2.19,-3.47) -- (1.92,-3.64) -- (1.64,-3.79) -- (1.34,-3.92) -- (1.04,-4.02) -- (0.72,-4.10) -- (0.40,-4.16) -- (0.08,-4.20) -- (-0.25,-4.21) -- (-0.58,-4.19) -- (-0.90,-4.14) -- (-1.23,-4.07) -- (-1.54,-3.97) -- (-1.85,-3.85) -- (-2.15,-3.70) -- (-2.43,-3.52) -- (-2.70,-3.32) -- (-2.95,-3.10) -- (-3.18,-2.86) -- (-3.39,-2.60) -- (-3.58,-2.33) -- (-3.74,-2.04) -- (-3.87,-1.74) -- (-3.98,-1.42) -- (-4.06,-1.11) -- (-4.12,-0.78) -- (-4.14,-0.46) -- (-4.14,-0.13) -- (-4.11,0.19) -- (-4.06,0.50) -- (-3.98,0.81) -- (-3.87,1.11) -- (-3.75,1.40) -- (-3.60,1.67) -- (-3.43,1.93) -- (-3.24,2.17) -- (-3.04,2.40) -- (-2.82,2.61) -- (-2.59,2.80) -- (-2.35,2.97) -- (-2.09,3.12) -- (-1.83,3.25) -- (-1.56,3.37) -- (-1.29,3.46) -- (-1.01,3.54) -- (-0.73,3.59) -- (-0.45,3.63) -- (-0.17,3.65) -- (0.12,3.65) -- (0.40,3.63) -- (0.68,3.60) -- (0.96,3.54) -- (1.24,3.47) -- (1.52,3.39) -- (1.79,3.29) -- (2.06,3.17) -- (2.34,3.04) -- (2.65,2.94) -- cycle (3.47,-2.60) -- (3.63,-2.36) -- (3.77,-2.12) -- (3.90,-1.87) -- (4.01,-1.61) -- (4.10,-1.35) -- (4.18,-1.08) -- (4.24,-0.80) -- (4.29,-0.53) -- (4.32,-0.25) -- (4.34,0.04) -- (4.34,0.32) -- (4.32,0.60) -- (4.32,0.60) -- (4.32,0.32) -- (4.29,0.03) -- (4.26,-0.24) -- (4.20,-0.52) -- (4.13,-0.78) -- (4.05,-1.04) -- (3.96,-1.30) -- (3.85,-1.55) -- (3.72,-1.79) -- (3.59,-2.02) -- (3.45,-2.24) -- (3.29,-2.46) -- cycle (3.74,-2.80) -- (3.99,-2.40) -- (4.19,-1.98) -- (4.36,-1.55) -- (4.48,-1.11) -- (4.56,-0.65) -- (4.60,-0.19) -- (4.60,0.27) -- (4.56,0.73) -- (4.48,1.18) -- (4.35,1.63) -- (4.19,2.07) -- (3.99,2.49) -- (3.99,2.49) -- (4.18,2.06) -- (4.32,1.62) -- (4.42,1.17) -- (4.48,0.71) -- (4.49,0.26) -- (4.47,-0.19) -- (4.40,-0.63) -- (4.30,-1.06) -- (4.16,-1.48) -- (3.98,-1.89) -- (3.77,-2.27) -- (3.53,-2.64) -- cycle (3.96,-2.96) -- (4.17,-2.61) -- (4.35,-2.25) -- (4.50,-1.87) -- (4.62,-1.49) -- (4.71,-1.10) -- (4.77,-0.71) -- (4.80,-0.31) -- (4.79,0.09) -- (4.76,0.48) -- (4.70,0.87) -- (4.61,1.26) -- (4.49,1.63) -- (4.49,1.63) -- (4.60,1.25) -- (4.67,0.87) -- (4.72,0.48) -- (4.73,0.09) -- (4.71,-0.30) -- (4.66,-0.69) -- (4.59,-1.07) -- (4.48,-1.45) -- (4.35,-1.81) -- (4.19,-2.17) -- (4.01,-2.51) -- (3.80,-2.84) -- cycle}%

\newcommand{\tkensoselect}[1]{\ifcsname tkensopath#1\endcsname\expandafter\let\expandafter\tkensocur\csname tkensopath#1\endcsname
  \else\expandafter\let\expandafter\tkensocur\csname tkensopath1\endcsname\fi}
\tikzset{tkenso/.pic={\tkensoselect{#1}\fill[tkBadge,x=1pt,y=1pt]\tkensocur;
  \node[tkenso numeral] at (0,0) {#1};}}
\tikzset{tkenso numeral/.style={shape=rectangle, anchor=center, inner sep=0pt, outer sep=0pt, minimum size=0pt, text width=,
  align=none, font=\sffamily\bfseries\footnotesize, text=tkInk, fill=none, draw=none}}

\usetikzlibrary{arrows.meta,calc,decorations.pathmorphing}
\tikzset{
  tk pen/.style={draw=tkInkTwo, line width=0.5pt, line cap=round, line join=round, decorate,
    decoration={random steps, segment length=4.5pt, amplitude=0.30pt, pre length=0.6pt, post length=0.6pt}},
  tk pen ghost/.style={draw=tkInkTwo, draw opacity=0.45, line width=0.32pt, line cap=round, line join=round, decorate,
    decoration={random steps, segment length=6pt, amplitude=0.45pt, pre length=0.6pt, post length=0.6pt}},
  tk leader/.style={draw=tkMuted, line width=0.35pt, line cap=round},
  tk leader dot/.style={fill=tkMuted, draw=none, circle, inner sep=0pt, minimum size=0.8pt},
  tk pencil/.style={draw=tkTV, line width=0.8pt, line cap=round, line join=round, decorate,
    decoration={random steps, segment length=5pt, amplitude=0.25pt, pre length=2.5pt, post length=2.5pt}},
  tk wash/.style={fill=tkTV, fill opacity=0.13, draw=none, decorate,
    decoration={random steps, segment length=3pt, amplitude=1.1pt}},
  tk tip/.style={-{Stealth[round, length=3.2pt, width=2.6pt]}},
}

\definecolor{tkVTV}{HTML}{E4572E}%
\definecolor{tkVBase}{HTML}{6B6B6B}%
\definecolor{tkVTVTint}{HTML}{FBE3DC}%
\definecolor{tkVBaseTint}{HTML}{E9E9E9}%
\definecolor{tkVSpring}{HTML}{9A9A9A}%
\definecolor{tkVGrav}{HTML}{F2A58E}%
\providecommand{\mkVTV}{\tikz[baseline=-0.6ex]\fill[tkVTV,draw=white,line width=0.3pt] (0,0) circle (2.6pt);}
\providecommand{\mkVSS}{\tikz[baseline=-0.6ex]\draw[tkVBase,line width=0.55pt,fill=white] (-1.7pt,-1.7pt) rectangle (1.7pt,1.7pt);}
\providecommand{\mkVIG}{\tikz[baseline=-0.6ex]\draw[tkVBase,line width=0.55pt,fill=white] (0,2.1pt) -- (-1.9pt,-1.25pt) -- (1.9pt,-1.25pt) -- cycle;}
\providecommand{\mkVEG}{\tikz[baseline=-0.6ex]\draw[tkVBase,line width=0.55pt,fill=white] (0,-2.2pt) -- (2.2pt,0) -- (0,2.2pt) -- (-2.2pt,0) -- cycle;}
\robustify\mkVTV\robustify\mkVSS\robustify\mkVIG\robustify\mkVEG%
\robustify\mkTV\robustify\mkSS\robustify\mkIG\robustify\mkEG\robustify\tkbadge%
\newcolumntype{T}{>{\columncolor{tkTVRow}}r}
\definecolor{codebg}{HTML}{F6F8FA}
\definecolor{kw}{HTML}{C4501F}
\definecolor{cm}{HTML}{6A737D}
\newcommand{\best}[1]{\textbf{#1}}

\newcommand{\sys}{ScenePress}
\newcommand{\kit}{PartKit}

\newcommand{\code}[1]{\texttt{\small #1}}
\providecommand{\Description}[1]{}
\newcommand{\NRelKinds}{28}
\newcommand{\NConstructors}{40}
\newcommand{\AuthorModel}{Claude Haiku 4.5}
\newcommand{\JudgeModel}{Claude Sonnet 5.5}
\newcommand{\PartKitNBuilds}{2{,}709}
\newcommand{\HHMatchSonnetOurs}{7.86}
\newcommand{\HHMatchSonnetSmith}{7.86}
\newcommand{\HHMatchGPTOurs}{8.86}
\newcommand{\HHMatchGPTSmith}{9.00}
\newcommand{\HHMatchSonnetSage}{6.43}
\newcommand{\HHMatchGPTSage}{7.14}
\newcommand{\HHCollOurs}{0.00}
\newcommand{\HHCollSmith}{0.00}
\newcommand{\HHEvaluatedOurs}{325}
\newcommand{\HHEvaluatedSmith}{245}
\newcommand{\VBenchN}{60}
\newcommand{\VBenchTypes}{20}
\newcommand{\VGateDropped}{95}
\newcommand{\VCores}{22}
\newcommand{\VFixApplied}{292}
\newcommand{\VFixResolved}{273}
\newcommand{\VFixClean}{255}
\newcommand{\VFixExec}{302}
\newcommand{\VRexLinePlant}{48}
\newcommand{\VRexLineNs}{9}
\newcommand{\VAblCtrlObj}{138}
\newcommand{\VAblCtrlColl}{0.3}
\newcommand{\VAblCtrlReach}{99.1}
\newcommand{\VAblNoCompileObj}{121}
\newcommand{\VAblNoCompileReach}{83.3}
\newcommand{\VAblNoPassesColl}{2.0}
\newcommand{\VAblN}{8}
\newcommand{\VAuthorBudget}{120}
\newcommand{\PTAEGArt}{0}
\newcommand{\PTAEGColl}{7.4}
\newcommand{\PTAEGFree}{0}
\newcommand{\PTAEGGrasp}{0}
\newcommand{\PTAEGIntjoints}{0}
\newcommand{\PTAEGN}{7}
\newcommand{\PTAEGOwnphys}{0}
\newcommand{\PTAEGOwnphyskn}{0/133}
\newcommand{\PTAEGRichbehind}{0}
\newcommand{\PTAEGWallmedmin}{29.4}
\newcommand{\PTAIGArt}{0}
\newcommand{\PTAIGColl}{0.53}
\newcommand{\PTAIGGrasp}{0}
\newcommand{\PTAIGIntjoints}{0}
\newcommand{\PTAIGN}{6}
\newcommand{\PTAIGOwnphys}{0}
\newcommand{\PTAIGOwnphyskn}{0/264}
\newcommand{\PTAIGRichbehind}{0}
\newcommand{\PTAIGUnst}{19.8}
\newcommand{\PTAIGWallmedmin}{59.6}
\newcommand{\PTAN}{7}
\newcommand{\PTAPairTVSSHi}{+0.43}
\newcommand{\PTAPairTVSSLo}{-0.07}
\newcommand{\PTAPairTVSSMean}{+0.18}
\newcommand{\PTARatioWallEGoverTV}{7}
\newcommand{\PTARatioWallSSoverTV}{30}
\newcommand{\PTASSArt}{1.4}
\newcommand{\PTASSGrasp}{0}
\newcommand{\PTASSIntjoints}{4.0}
\newcommand{\PTASSJudge}{6.89}
\newcommand{\PTASSOwnphys}{97.1}
\newcommand{\PTASSOwnphyskn}{238/245}
\newcommand{\PTASSPullclean}{88.9}
\newcommand{\PTASSPullkn}{24/27}
\newcommand{\PTASSRichbehind}{0.1}
\newcommand{\PTASSUnst}{8.9}
\newcommand{\PTASSWallmedmin}{212}
\newcommand{\PTATVArt}{6.4}
\newcommand{\PTATVGrasp}{100.7}
\newcommand{\PTATVIntjoints}{20.7}
\newcommand{\PTATVJudge}{7.07}
\newcommand{\PTATVOwnphys}{98.9}
\newcommand{\PTATVOwnphyskn}{556/562}
\newcommand{\PTATVPullclean}{93.5}
\newcommand{\PTATVPullkn}{87/93}
\newcommand{\PTATVRichbehind}{36.4}
\newcommand{\PTATVUnst}{0.0}
\newcommand{\PTATVWallmeanmin}{8.3}
\newcommand{\PTATVWallmedmin}{7.5}
\newcommand{\PTAKBencharticfrac}{57}
\newcommand{\PTAKBenchclean}{99.9}
\newcommand{\PTAKTemplates}{903}
\newcommand{\PTBRatioWallMed}{12}
\newcommand{\PTEAIGPOnestrict}{63.1}
\newcommand{\PTEASSPOnestrict}{55.2}
\newcommand{\PTEATVPOnestrict}{99.4}
\newcommand{\PTLTVDiagloc}{96.9}
\newcommand{\PTPABathroomSoneSSJudge}{6.50}
\newcommand{\PTPABathroomSoneTVJudge}{6.75}
\newcommand{\PTPABedroomSoneSSJudge}{7.50}
\newcommand{\PTPABedroomSoneTVJudge}{7.25}
\newcommand{\PTPADiningRoomSoneSSJudge}{7.25}
\newcommand{\PTPADiningRoomSoneTVJudge}{7.25}
\newcommand{\PTPAHomeOfficeSoneSSJudge}{6.50}
\newcommand{\PTPAHomeOfficeSoneTVJudge}{7.00}
\newcommand{\PTPAKidsRoomSoneSSJudge}{7.50}
\newcommand{\PTPAKidsRoomSoneTVJudge}{7.25}
\newcommand{\PTPALivingRoomSoneSSJudge}{6.50}
\newcommand{\PTPALivingRoomSoneTVJudge}{6.75}
\newcommand{\PTPAStudioApartmentSoneSSJudge}{6.50}
\newcommand{\PTPAStudioApartmentSoneTVJudge}{7.25}
\newcommand{\PTASSTrellismed}{64.8}
\newcommand{\PTATVAkobjmed}{3.3}
\newcommand{\RVTwoN}{10}
\newcommand{\RVTwoCnDef}{4.1}
\newcommand{\RVTwoCnJudge}{5.55}
\newcommand{\RVTwoRnDef}{0.2}
\newcommand{\RVTwoRnJudge}{6.53}
\newcommand{\RVTwoClDef}{4.1}
\newcommand{\RVTwoClJudge}{5.35}
\newcommand{\RVTwoRlDef}{0.4}
\newcommand{\RVTwoRlJudge}{6.70}
\newcommand{\RVTwoCsDef}{1.9}
\newcommand{\RVTwoCsJudge}{6.25}
\newcommand{\RVTwoRsDef}{0.7}
\newcommand{\RVTwoRsJudge}{6.65}
\newcommand{\RVTwoRoDef}{0.8}
\newcommand{\RVTwoRoJudge}{6.70}
\newcommand{\RVTwoThreeN}{30}
\newcommand{\RVTwoThreeDefRncnWtl}{29/1/0}
\newcommand{\RVSolSevenWallmeanmin}{4.2}
\newcommand{\RVSolSevenUsd}{0.051}
\newcommand{\CENStNumRecipepct}{19.7\%}
\newcommand{\CENRel}{8{,}097}
\newcommand{\CENRelHeldpct}{77.1\%}
\newcommand{\CENRelChanged}{1{,}331}
\newcommand{\CENRelChangedRec}{1{,}141}
\newcommand{\CENRelDroppedpct}{6.1\%}
\newcommand{\JTwoModel}{GPT-6.1-Sol}
\newcommand{\JTwoATvGpt}{8.00}
\newcommand{\JTwoASsGpt}{7.32}
\newcommand{\JTwoATvssGptP}{0.06}
\newcommand{\RCAkcMinMed}{35}
\newcommand{\RCAkcUsdMed}{4.82}
\providecommand{\EVDivCatsEG}{10.0}
\providecommand{\EVDivCatsIG}{15.3}
\providecommand{\EVDivCatsSS}{17.6}
\providecommand{\EVDivCatsTV}{25.0}
\providecommand{\EVDivSeedTypes}{9}
\providecommand{\EVDivSeedjacIG}{0.30}
\providecommand{\EVDivSeedjacTV}{0.41}
\providecommand{\EVDivUnionEG}{20}
\providecommand{\EVDivUnionIG}{34}
\providecommand{\EVDivUnionSS}{80}
\providecommand{\EVDivUnionTV}{89}
\providecommand{\EVFidAreaEG}{165}
\providecommand{\EVFidAreaIG}{104}
\providecommand{\EVFidAreaSS}{5}
\providecommand{\EVFidAreaTV}{3}
\providecommand{\EVCostCPUEG}{2.19}
\providecommand{\EVCostCPUIG}{2.35}
\providecommand{\EVCostCPUSS}{3.29}
\providecommand{\EVCostCPUTV}{0.12}
\providecommand{\EVCostGPUEG}{0.00}
\providecommand{\EVCostGPUIG}{0.00}
\providecommand{\EVCostGPUSS}{1.98}
\providecommand{\EVCostGPUTV}{0.00}
\providecommand{\EVCostLLMEG}{0.001}
\providecommand{\EVCostLLMIG}{0.000}
\providecommand{\EVCostLLMSS}{5.64}
\providecommand{\EVCostLLMTV}{0.155}
\providecommand{\EVCostNEG}{7}
\providecommand{\EVCostNIG}{6}
\providecommand{\EVCostNSS}{6}
\providecommand{\EVCostNTV}{7}
\providecommand{\EVCostTotalEG}{0.111}
\providecommand{\EVCostTotalIG}{0.118}
\providecommand{\EVCostTotalSS}{11.75}
\providecommand{\EVCostTotalTV}{0.161}
\providecommand{\RCAkcBreakEvenSS}{380}
\providecommand{\RCAkcLibUsdK}{4.4}
\newcommand{\ILRows}{198}
\newcommand{\ILRulesTopOne}{65.7}
\newcommand{\ILIntentTopOne}{90.9}
\newcommand{\ILRulesTopOneConf}{56.4}
\newcommand{\ILIntentTopOneConf}{89.7}
\newcommand{\ILRulesRefuse}{33.3}
\newcommand{\ILIntentRefuse}{85.4}
\newcommand{\ILRulesParams}{54.8}
\newcommand{\ILIntentParams}{86.0}
\newcommand{\ILRulesFully}{29.3}
\newcommand{\ILIntentFully}{65.7}
\newcommand{\ILRulesCalls}{0.0}
\newcommand{\ILIntentCalls}{11.9}
\newcommand{\ILRulesUsd}{0.00}
\newcommand{\ILIntentUsd}{3.17}
\newcommand{\ILRulesLat}{0.9}
\newcommand{\ILIntentLat}{3.9}
\providecommand{\BMAHaikuFiveJudge}{6.89}
\providecommand{\BMAHaikuFourGptJudge}{7.89}
\providecommand{\BMALunaTotal}{0.098}
\providecommand{\BMAQwenJudge}{7.11}
\providecommand{\BMAQwenTotal}{0.116}
\providecommand{\QMSPHaikuMinutes}{1.6}
\providecommand{\QMSPHaikuUsd}{0.18}
\providecommand{\QMSPHaikuJudge}{7.16}
\providecommand{\QMSPHaikuObjects}{74.9}
\providecommand{\QMSPHaikuArt}{5.1}
\providecommand{\QMSPHaikuRest}{99.6}
\providecommand{\QMSPQwenMinutes}{1.8}
\providecommand{\QMSPQwenUsd}{0.12}
\providecommand{\QMSPQwenJudge}{7.32}
\providecommand{\QMSPQwenObjects}{96.7}
\providecommand{\QMSPQwenArt}{6.0}
\providecommand{\QMSPQwenRest}{98.3}
\providecommand{\QMSPLunaMinutes}{1.6}
\providecommand{\QMSPLunaUsd}{0.11}
\providecommand{\QMSPLunaJudge}{6.96}
\providecommand{\QMSPLunaObjects}{61.6}
\providecommand{\QMSPLunaArt}{6.0}
\providecommand{\QMSPLunaRest}{98.4}
\providecommand{\QMSPDeepSeekMinutes}{1.5}
\providecommand{\QMSPDeepSeekUsd}{0.15}
\providecommand{\QMSPDeepSeekJudge}{7.25}
\providecommand{\QMSPDeepSeekObjects}{93.0}
\providecommand{\QMSPDeepSeekArt}{9.0}
\providecommand{\QMSPDeepSeekRest}{97.5}
\providecommand{\QMOpusMaxMinutes}{62.4}
\providecommand{\QMOpusMaxUsd}{10.62}
\providecommand{\QMOpusMaxJudge}{7.73}
\providecommand{\QMOpusMaxObjects}{90.3}
\providecommand{\QMOpusMaxArt}{7.0}
\providecommand{\QMOpusMaxRest}{70.2}
\providecommand{\QMSolMaxMinutes}{20.4}
\providecommand{\QMSolMaxUsd}{2.45}
\providecommand{\QMSolMaxJudge}{7.34}
\providecommand{\QMSolMaxObjects}{46.6}
\providecommand{\QMSolMaxArt}{11.7}
\providecommand{\QMSolMaxRest}{85.6}
\providecommand{\QMCostRatioMaxEffort}{13}
\providecommand{\QMTimeRatioMaxEffort}{11.3}
\providecommand{\HXCCHaikuGpt}{3.52}
\providecommand{\HXCCHaikuJudge}{3.36}
\providecommand{\HXSPHaikuFourJudgeMtwo}{7.27}
\providecommand{\EXPhysASSSage}{92.0}
\providecommand{\EXPhysASSStb}{56.8}
\providecommand{\EXPhysATVSage}{98.4}
\providecommand{\EXPhysATVStb}{98.4}
\newcommand{\SoftHDRelations}{2,423}
\newcommand{\SoftHDHMetPct}{81.3}
\newcommand{\SoftHDHDMetPct}{32.9}
\newcommand{\SoftHDHPlacedPct}{97.6}
\newcommand{\SoftHDHDPlacedPct}{98.3}
\newcommand{\SoftHDRealizable}{1,780}
\newcommand{\SoftHDRealHPct}{78.7}
\newcommand{\SoftHDRealHDPct}{44.8}
\providecommand{\RTPCandCap}{64}
\providecommand{\RTPCandMax}{256}
\providecommand{\RTPRuleTopK}{6}
\providecommand{\RTPWallStepCm}{10}
\providecommand{\RTPSurfaceGrid}{5}
\providecommand{\RTPSurfaceGridMax}{24}
\providecommand{\RTPWClear}{0.6}
\providecommand{\RTPWAlign}{0.8}
\providecommand{\RTPWIdeal}{1}
\providecommand{\RTCAFailed}{2}
\providecommand{\RTCAPre}{1}
\providecommand{\RTCAFree}{458}
\providecommand{\RTCACand}{461}
\newcommand{\SimAOpenK}{4}
\newcommand{\SimAOpenN}{13}
\newcommand{\SimAPlaceK}{0}
\newcommand{\SimAPlaceN}{3}
\newcommand{\PullXSSmjExpHalfK}{13}
\newcommand{\PullXSSmjExpHalfN}{28}
\newcommand{\PullXSSmjZeroHalfK}{23}
\newcommand{\PullXTVisExpHalfK}{106}
\newcommand{\PullXTVmjExpHalfK}{107}
\newcommand{\PullXTVmjExpHalfN}{119}
\providecommand{\SimAHingeNm}{5}
\providecommand{\SimASlideN}{25}
\providecommand{\SimAPushS}{2}
\providecommand{\SimAHoldS}{2}
\providecommand{\SimAStaysPct}{10}
\providecommand{\HDAttempted}{7}
\providecommand{\HDN}{5}
\providecommand{\HDJudge}{5.00}
\providecommand{\HDJudgeAdh}{5.40}
\providecommand{\HDWallmedmin}{7.0}
\providecommand{\HDUsd}{0.08}
\providecommand{\HDColl}{9.0}
\providecommand{\SGSoneArt}{0.0}
\providecommand{\SGSoneCatsFf}{13.1}
\providecommand{\SGSoneColl}{0.0}
\providecommand{\SGSoneErsPonestrict}{73.2}
\providecommand{\SGSoneFidArea}{5}
\providecommand{\SGSoneGpuh}{2.00}
\providecommand{\SGSoneGrasp}{0.0}
\providecommand{\SGSoneIntjoints}{0.0}
\providecommand{\SGSoneJudge}{5.71}
\providecommand{\SGSoneN}{7}
\providecommand{\SGSoneOwnphys}{100}
\providecommand{\SGSoneOwnphyskn}{136/136}
\providecommand{\SGSoneRichbehind}{0.0}
\providecommand{\SGSoneTotal}{7.80}
\providecommand{\SGSoneUnion}{57}
\providecommand{\SGSoneUnst}{8.3}
\providecommand{\SGSoneWallmedmin}{73}
\providecommand{\BAJudgeLRMean}{$+0.67$}
\providecommand{\BAJudgeFRzMean}{$+0.76$}
\providecommand{\LCRebuilt}{7}
\providecommand{\LCPrimSonA}{7.16}
\providecommand{\LCPrimSonB}{6.98}
\providecommand{\LCPrimSonDiff}{+0.18}
\providecommand{\LCPrimSonLo}{-0.11}
\providecommand{\LCPrimSonHi}{+0.50}
\providecommand{\LCPrimSonP}{0.69}
\providecommand{\LCPrimGptA}{7.95}
\providecommand{\LCPrimGptB}{7.32}
\providecommand{\LCPrimGptP}{0.13}
\providecommand{\EXPortTVFree}{420}
\providecommand{\EXPortTVIsMoved}{23}
\providecommand{\EXPortTVN}{7}
\providecommand{\RSRecipeRooms}{104}
\providecommand{\RSRooms}{107}

\newsavebox{\ptFitBox}
\newenvironment{ptfit}{\begin{lrbox}{\ptFitBox}}{\end{lrbox}\ifdim\wd\ptFitBox>\linewidth
  \resizebox{\linewidth}{!}{\usebox{\ptFitBox}}\else\usebox{\ptFitBox}\fi}
\providecommand{\sys}{ScenePress}\providecommand{\best}[1]{\textbf{#1}}
\providecommand{\AuthorModel}{Claude Haiku 4.5}\providecommand{\JudgeModel}{Claude Sonnet 5.5}

\makeatletter
\newcommand{\PTPct}[1]{\expandafter\PT@pct#1}
\def\PT@pct#1\%{#1\,\%}
\makeatother

\lstdefinestyle{scene}{
  language=Python, basicstyle=\ttfamily\scriptsize, backgroundcolor=\color{codebg},
  keywordstyle=\color{kw}\bfseries, commentstyle=\color{cm}\itshape, stringstyle=\color{tkCodeStr},%
  frame=single, rulecolor=\color{black!15}, framesep=2pt, xleftmargin=3pt,
  xrightmargin=3pt, showstringspaces=false, columns=fullflexible, upquote=true,
  morekeywords={along_wall,ring_seat,in_array,beside,facing,surrounds,place_on,at_head_side,front_against,
    companion_of,overhead_of,on_floor,mounted,inside,under}}
\lstdefinelanguage{tvrec}{
  alsoletter={:.},
  morekeywords=[1]{code:,object:,room:,at:,at_asset:,detail:,tried:,fix:,cost:,gain:,reference:,lost:,lost_at:,lost_remedy:},
  morekeywords=[2]{place_on,inside,along_wall,ring_seat,at_head_side,beside,facing,front_against,mounted,under},
  morekeywords=[3]{scene.place},
  morestring=[b]',
  moredelim=**[is][\color{tkCodeRel}]{@}{@}}
\lstdefinestyle{rec}{
  language=tvrec, basicstyle=\ttfamily\scriptsize, backgroundcolor=\color{codebg}, frame=single,
  rulecolor=\color{black!15}, framesep=2pt, xleftmargin=3pt, xrightmargin=3pt, breaklines=true,
  columns=fullflexible, showstringspaces=false, upquote=true,
  keywordstyle=[1]\color{tkMuted}\bfseries, keywordstyle=[2]\color{tkCodeRel}\bfseries, keywordstyle=[3]\color{tkInk}\bfseries,
  stringstyle=\color{tkCodeStr}}

\makeatletter
\renewcommand\paragraph{\@startsection{paragraph}{4}{\z@}{1.1ex \@plus 0.6ex \@minus 0.2ex}{-0.8em}{\normalfont\normalsize\bfseries}}
\makeatother
\definecolor{cvprblue}{rgb}{0.21,0.49,0.74}
\usepackage[breaklinks,colorlinks,allcolors=cvprblue,hyperfootnotes=false]{hyperref}
\title{ScenePress: Fast, Low-Cost, Simulation-Ready Indoor Worlds from Lightweight LLMs}
\author{Yi-Hua Huang, Yuting He, Ziyi Yang, Mingxian Lin, Zi-Xin Zou, Yan-Pei Cao, and Xiaojuan Qi}
\date{}
\hypersetup{
  pdftitle={ScenePress: Fast, Low-Cost, Simulation-Ready Indoor Worlds from Lightweight LLMs},
  pdfauthor={Yi-Hua Huang, Yuting He, Ziyi Yang, Mingxian Lin, Zi-Xin Zou, Yan-Pei Cao, Xiaojuan Qi},
  pdfsubject={Simulation-ready indoor scene generation with lightweight language models},
  pdfcreator={LaTeX}
}

\newcommand{\authorrole}[2]{\hyperlink{#1}{\textcolor{black}{#2}}}
\begin{document}
\twocolumn[{
  \begin{center}
    {\LARGE\bfseries ScenePress: Fast, Low-Cost, Simulation-Ready\\[3pt]
       Indoor Worlds from Lightweight LLMs\par}
    \vspace{0.8em}
    {\large Yi-Hua Huang\textsuperscript{1,3,\authorrole{equal-first}{*}}\quad Yuting He\textsuperscript{2,\authorrole{equal-first}{*}}\quad
      Ziyi Yang\textsuperscript{1}\quad Mingxian Lin\textsuperscript{1}\\[3pt]
      Zi-Xin Zou\textsuperscript{3}\quad Yan-Pei Cao\textsuperscript{3,\authorrole{corresponding}{\textdagger}}\quad
      Xiaojuan Qi\textsuperscript{1,\authorrole{corresponding}{\textdagger}}\par}
    \vspace{0.45em}
    {\normalsize \textsuperscript{1}The University of Hong Kong\quad
      \textsuperscript{2}The Chinese University of Hong Kong\quad
      \textsuperscript{3}VAST\par}
  \end{center}
  \vspace{0.55em}
  \begin{center}
  \vspace{-1.2em}
  \includegraphics[width=\textwidth]{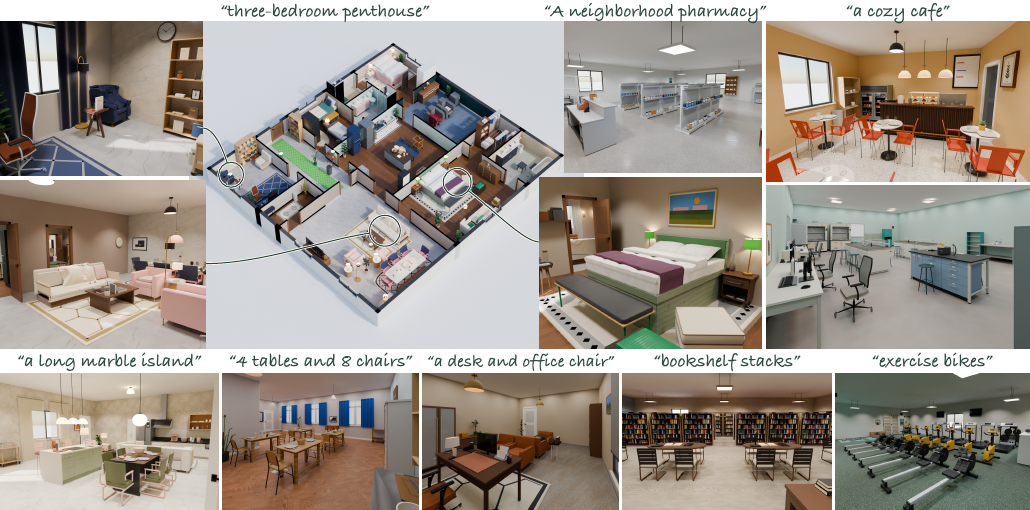}
  \vspace{-0.6em}
  \captionof{figure}{\textbf{Across seven household prompts, \sys{} averaged \PTATVWallmeanmin{} minutes and \$\fpeval{round(\EVCostTotalTV,2)} per scene.} Both averages cover model calls and CPU scene construction through export. Circles link the 13-room penthouse to eye-level views of its study, living area and bedroom. The gallery also shows a pharmacy, caf\'e and robotics lab. Below, prompt excerpts accompany a kitchen, restaurant, office, library and gym.}
  \label{fig:teaser}%
  \vspace{0.05em}
\end{center}

}]
\begingroup
  \renewcommand{\thefootnote}{\fnsymbol{footnote}}
  \footnotetext[1]{\hypertarget{equal-first}{}Equal contribution.}
  \footnotetext[2]{\hypertarget{corresponding}{}Corresponding authors.}
\endgroup
\begin{abstract}
Robot policies need varied indoor worlds for training and unfamiliar layouts for testing. For a kitchen retrieval task, each new layout must still have doors that open and shelves that hold graspable objects. The cost and time of building each world limit the range of settings a policy can encounter. To control scene-authoring costs, \sys{} supports lightweight language models through either low-cost APIs or self-hosted open-weight deployments. Both use the same harness to turn prompts into simulation-ready indoor scenes. The model chooses the furnishings and describes their appearance, supports and spatial relations in a high-level language. These relations narrow the search for poses so a CPU compiler can quickly lay out the room. When a placement fails a check, the compiler reports the violated rule and can return a tested edit at the responsible source line. In PartKit, a lightweight model turns an asset description into a retrieval query, selects a program and sets dimensions, style and part counts. The program builds the visible parts, joints and interior supports from these shared settings. We generate settings ranging from homes to pharmacies and robotics labs. On seven household prompts, median generation time was 7.5 minutes and mean online cost was \$0.16 per scene. We further validate the generated scenes through robot task execution in simulation, demonstrating their utility as interactive environments for embodied agents.
The source code is available at \href{https://github.com/VAST-AI-Research/ScenePress}{\textup{https://github.com/VAST-AI-Research/ScenePress}}.
\end{abstract}

{}
\section{Introduction}
\label{sec:intro}

\begin{figure*}[t]
  \centering
  \resizebox{\textwidth}{!}{\tvfigfonts\input{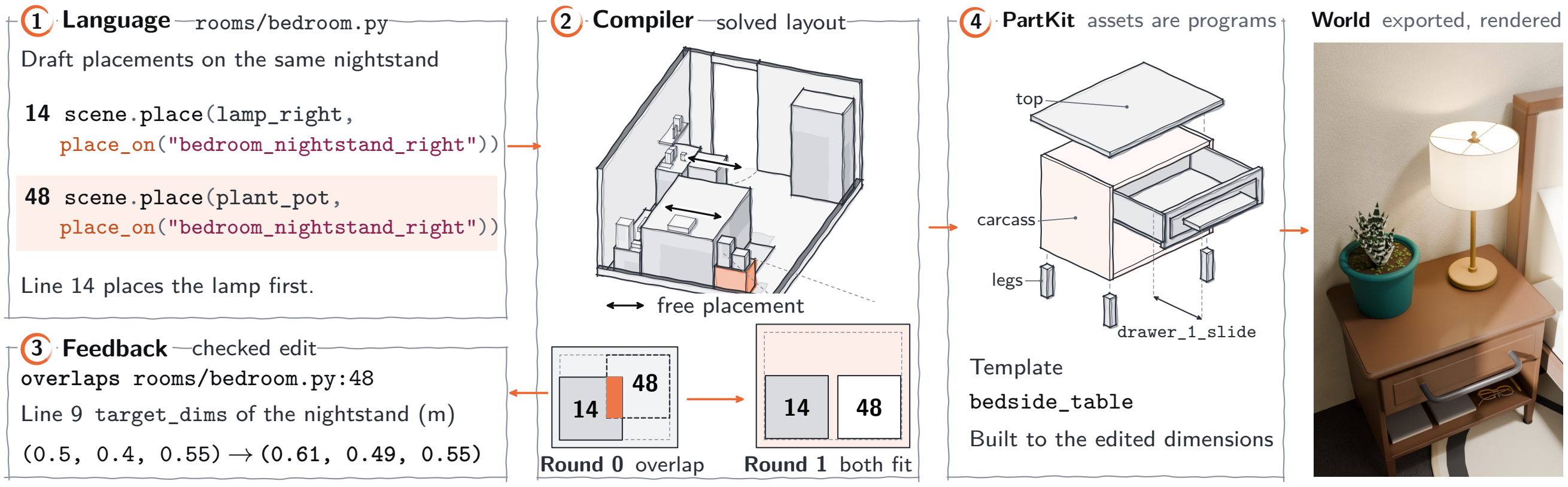}}%
  \caption{\textbf{One running example of \sys{}}. (1)~The author writes relation statements, each
  checked at its line. (2)~The compiler solves the layout (arrows mark free directions). The plant initially overlaps the
  bedside lamp. (3)~A record at line~\VRexLinePlant{} offers an edit; in round~1 both fit. (4)~\kit{} builds the edited nightstand.
  The final view shows the furnished bedroom after the edit.}
  \label{fig:overview}
\end{figure*}

Training and testing a robot to fetch groceries takes kitchens that vary in where food is stored, how doors open and what lies in the robot's path. The time and cost per world limit the variety we can afford. Procedural generators encode room conventions~\cite{deitke2022procthor,raistrick2024infinigenindoors}, and learned layouts capture distributions in scene datasets~\cite{paschalidou2021atiss,tang2024diffuscene}. Language models let users request new combinations in everyday language~\cite{feng2023layoutgpt,yang2024holodeck,celen2024idesign,sun2025layoutvlm,aguinakang2024openuniverse}. Several systems use a large language or vision-language model to inspect and revise the scene~\cite{hu2024scenecraft,yang2025sceneweaver,wang2026scenecode,xiao2026roomwright,scenesmith2026}. On our household prompts, SceneSmith takes a median of 212 minutes and averages \$11.75 per metered scene (Table~\ref{tab:main}). Lightweight authors such as Claude Haiku and GPT-6 Luna keep per-call fees low. With open-weight models such as \mbox{Qwen3.8-27B} and \mbox{DeepSeek-V4.1-Flash}, users can choose the hardware and set an inference budget.

What should a scene author decide? A request for a quiet study leaves it free to choose a chair for the desk. The chair's exact pose depends on the desktop height, the drawer's travel and nearby furniture. A harness defines the tools and feedback available to the author. Among scene-generation harnesses, SceneSmith offers pose edits and collision checks~\cite{scenesmith2026}, and EmbodiedGen~V2 routes room requests to a procedural solver~\cite{wang2026embodiedgenv2}. General-purpose coding harnesses let the author write its own checks. In our bedroom runs, Codex queried door clearance in MuJoCo and Claude Code inspected simulated contacts. On seven household prompts, the same lightweight model earned mean scene-quality scores of 3.36/10 writing MuJoCo scenes in Claude Code and 7.27/10 using the \sys{} harness (Sec.~\ref{sec:exp-authors}). The two frontier coding agents took median times of 20 and 62 minutes per scene. This motivates giving the author direct control over furnishings and their relations.

A second choice concerns the representation of an asset. SAM~3D Objects~\cite{sam3d2025} recovers shape, texture and pose from an image, and TRELLIS~\cite{xiang2025trellis} generates textured 3D assets. To simulate a refrigerator, we also need the door's hinge axis and travel, collision geometry around an empty interior, and shelves that support loose groceries. Widening the cabinet should also widen its shelves. Changing the door width calls for a new clearance check. A reusable asset program encodes these dependencies once for many scenes.

We present \sys{}, a scene-generation harness for lightweight LLMs (Fig.~\ref{fig:overview}). The author interprets a prompt, supplies plausible details and names spatial relations. The harness solves the geometry, builds the assets and returns enough information for the author to revise a decision. Consider a lamp and a plant that collide on a nightstand. The author can decide whether to enlarge the nightstand or move the plant if the compiler reports which placement failed and what surface it needs. The compiler checks the geometry after each revision.
\begin{itemize}
    \item \textbf{A High-Level Scene Language.} The author assigns a chair to a desk or a lamp to a nightstand. Naming the support preserves that intent when the furniture moves.
    \item \textbf{A Fast Layout Compiler.} Each relation fixes part of the pose. The compiler solves the remaining degrees of freedom and checks the layout before building the assets.
    \item \textbf{Line-Level Feedback.} The relation that guides placement also identifies where to revise it. Warnings and errors identify the failed check and its source when known. The author can apply a repair the compiler has verified.
    \item \textbf{\kit{} Asset Programs.} A lightweight model turns a description into a structured query, selects a program and sets dimensions, part counts and finishes. With these settings the program builds the parts and their connections.
\end{itemize}

Our examples include a 7\,m$^2$ bathroom, a 13-room penthouse covering 224\,m$^2$, a pharmacy and a robotics lab (Fig.~\ref{fig:teaser}). Across seven paired household prompts, \sys{} builds a scene in a median of 7.5 minutes at an average online cost of \$0.16. All seven builds finished before SceneSmith's fastest on these prompts. Our scenes also satisfy more of the pooled object-count and object-pair requirements across 28 detailed prompts. In the household scenes, we measured 20.7 articulated joints per scene on average, compared with 4.0 in SceneSmith's exports.

To test whether a robot can use a generated world, we ran model-written programs that call robot skills in the style of Code as Policies~\cite{liang2023codeaspolicies}. These programs transferred a spoon in MuJoCo and Isaac Sim. In separate MuJoCo trials, a Franka retrieved a lemon from a stocked refrigerator and slid a plate between dishwasher tines. The door closed with the plate upright in the rack.

\section{Related Work}
\label{sec:related}

Furniture layout draws on design guidelines~\cite{merrell2011furniture,yu2011makeithome} and rules for spatial language~\cite{coyne2001wordseye,chang2015lexical}. Indoor scenes for embodied AI draw on interactive libraries~\cite{kolve2017ai2thor,deitke2022procthor}, expert constraints~\cite{raistrick2024infinigenindoors}, curated simulators~\cite{szot2021habitat,li2023behavior1k,nasiriany2024robocasa}, language~\cite{wang2024robogen} and learned layouts~\cite{fu20213dfront,paschalidou2021atiss,tang2024diffuscene,lin2024instructscene,yang2024physcene,celen2024idesign,fu2024anyhome,wang2024architect}. Recent generators differ in their authoring interfaces, feedback and assets~\cite{chen2026scenefoundry,ran2026scenemosaic,tang2026text2villa,he2026sceneorchestra,feng2026funcroomagent}.

\paragraph{What the model writes.} Models can predict object dimensions and poses~\cite{feng2023layoutgpt}, refine poses~\cite{sun2025layoutvlm}, place supplied assets~\cite{wan2026nala}, fill grid cells~\cite{tang2026spatialgrammar} or call pose-editing tools~\cite{scenesmith2026,wang2026scenecode}. Holodeck scores spatial relations in its default search and enforces most as hard constraints in its mixed-integer solver~\cite{yang2024holodeck}. EmbodiedGen~V2's task composer samples poses on or inside parent geometry before settling the objects in simulation~\cite{wang2026embodiedgenv2}. SAGE searches over placements and uses rendered views and a physics critic to guide edits~\cite{xia2026sage}. Other systems optimize relations~\cite{aguinakang2024openuniverse}, call geometric routines~\cite{xiao2026roomwright,awomo2026simdataengine} or validate poses in simulation~\cite{wang2026physcensis}. Scene programs encode geometry and composition~\cite{jones2020shapeassembly,avetisyan2024scenescript,sun20233dgpt,zhang2025scenelanguage,tam2025scenemotifcoder}. Scenic samples constrained distributions~\cite{fremont2019scenic}. Infinigen Indoors combines hard constraints with annealing~\cite{raistrick2024infinigenindoors}. PSDL repairs relative placements by searching constants and facing directions~\cite{gumin2025psdl}. HDSL verifies subtrees in parent coordinates~\cite{li2026hdsl}. In \sys{}, one source statement serves placement, checking and repair. For example, \code{along\_wall} leaves a slide along the named wall. Moving the wall changes the admissible poses, and a failed clearance check points back to the same statement.

\paragraph{What the model is told.} SceneCraft, Scenethesis and SceneWeaver use rendered feedback for generation~\cite{hu2024scenecraft,ling2025scenethesis,yang2025sceneweaver}. LiteReality-Agent uses it to check edits to captured rooms~\cite{huang2026literealityagent}. SpatialGrammar combines messages with screenshots. HDSL fixes or returns rejected subtrees. In the write--run--inspect loop of program repair~\cite{yasunaga2020drrepair,chen2024selfdebug,olausson2024selfrepair} and coding agents~\cite{anthropic2025claudecode,openai2025codex}, \sys{} can return the originating line, the measured obstruction and a replacement tested on the room layout.

\paragraph{Where an articulated object comes from.} Assets come from datasets~\cite{xiang2020sapien}, learned recovery~\cite{chen2024urdformer,le2025articulateanything,mandi2024real2code,wu2026urdfanythingplus,cao2025physxanything,wang2026artllm}, procedural generators~\cite{joshi2025infinigensim,lian2025infinitemobility,sun2024artipg} and per-object code~\cite{zhou2026articraft,cai2026artisan,zhang2026usdcraft,wang2026adsl}. Image-to-3D models supply surfaces~\cite{li2025triposg}. SceneSmith and EnvDreamer retrieve articulated objects~\cite{swain2026envdreamer}, Awomo-SimDataEngine generates parts, and SceneCode and RoomWright write objects per scene. Like concurrent RFW-A~\cite{lyu2026rfwa}, \kit{} reuses code for each kind. A lightweight LLM selects a template and sets parameters within product-scale ranges. The CPU builds its geometry, mechanisms and grasp sites (Sec.~\ref{sec:artikit}).

\section{Method}
\label{sec:method}

\sys{} is a scene-generation harness for lightweight LLMs. The model interprets the prompt, chooses objects and specifies their relations (Sec.~\ref{sec:language}). The compiler resolves their poses (Sec.~\ref{sec:compile}) and returns localized feedback for revision (Sec.~\ref{sec:feedback}). \kit{} lets the model select the form and appearance of each asset and builds its geometry and mechanisms (Sec.~\ref{sec:artikit}).

\subsection{A High-Level Scene Language}
\label{sec:language}

\paragraph{Objects and supports.} With \code{scene.asset}, the author specifies an object's description, role and dimensions. With \code{scene.place}, it names the support (floor, wall, shelf bay or table seat) and relations such as \code{beside} or \code{facing}. Distances and angles use the host's frame. The interface rejects world poses, unknown relations and invalid dimensions. Execution resumes after each failed statement, preserving its source location for repair.

\paragraph{From words to free coordinates.} Each of \NRelKinds{} relation kinds behind \NConstructors{} constructors declares which degrees of freedom it fixes. \code{along\_wall} leaves one slide $s$ and \code{ring\_seat} a slot $k$ around its table. \code{place\_on} leaves $(u,v,\theta)$ on a support plate and \code{mounted} leaves height on the named wall. For object $o$ on support $\sigma$, let $F(\sigma)$ be its available coordinates, $C$ the accepted hard constraints, and $\mathrm{fix}(c)$ those set by constraint $c$. Then
\[ \mathrm{free}(o) = F(\sigma) \setminus \textstyle\bigcup_{c \in C} \mathrm{fix}(c). \]
A tabletop boundary takes precedence over a conflicting \code{beside} offset. Following Infinigen's \code{StableAgainst} reduction~\cite{raistrick2024infinigenindoors}, a new relation registers the coordinates it fixes and how to snap, test and score its candidate poses.

\paragraph{What survives a layout edit?} A seat names its table, so moving the table changes where the compiler looks for that seat. Holodeck scores spatial relations, and Open-Universe and LayoutVLM optimize layout objectives~\cite{yang2024holodeck,aguinakang2024openuniverse,sun2025layoutvlm}. Here the same source statement constructs candidate poses and identifies the requested relation during an audit. Of \CENRel{} authored relations, \CENRelHeldpct{} held as written. Of \CENRelChanged{} changed relations, \CENRelChangedRec{} had a logged object adjustment.

\paragraph{Room conventions.} From walls, openings and a seed, a recipe writes relation statements for a core group, such as ward beds along a wall. The author extends these statements. Recipes supplied core groups in \RSRecipeRooms{}/\RSRooms{} rooms. Of statements containing a number, \CENStNumRecipepct{} matched recipe lines verbatim.%
{} A
\emph{rule book} guides placement and auditing.

\subsection{A Fast Scene Compiler}
\label{sec:compile}
\begin{algorithm}[t]
\caption{\textsc{Place} searches relation-constrained poses in the preview and again with measured \kit{} assets.}
\label{alg:place-main}
\footnotesize
\begin{algorithmic}[1]\setlength{\itemsep}{0pt}
\REQUIRE room program $\pi$, models $M$; \textbf{returns} poses $x$, records $D$ at their lines
\FORALL{objects $o$ of $\pi$, parents first, large to small}
  \STATE $Q \gets$ up to \RTPCandCap{} regular candidates in $o$'s free coordinates
  \STATE drop each $q \in Q$ that overlaps or breaks a hard rule
  \STATE \textbf{if} $Q=\emptyset$ \textbf{then} rescan up to \RTPCandMax{} poses per strategy
  \STATE \textbf{if} still empty, try relocating up to two lower-priority blockers. Undo the moves if no pose survives
  \STATE \textbf{if} still empty \textbf{then} skip $o$ and record why at its line
  \STATE \textbf{else} put $o$ at the best-scoring $q$, in its parent's frame
\ENDFOR
\end{algorithmic}
\end{algorithm}%

\paragraph{Plan and preview.} One model call specifies room types, areas and adjacencies. A seeded solver partitions multi-room plans. The model then writes room programs in parallel. Each preview places and checks boxes with support surfaces, shelf tiers and collision volumes. Across 28 detailed rooms, the median first check took 7 seconds and the complete build 63 seconds.

\paragraph{Solving an authored relation.} Suppose the model places a TV on a console facing a sofa. The console determines its height and the sofa its orientation. The compiler can slide the TV along the console to clear an obstruction while preserving both choices. Algorithm~\ref{alg:place-main} samples wall runs every 10\,cm and support surfaces at 5--24 positions per axis. It ranks candidates by clearance, alignment and deviation from the request (weights 0.6, 0.8 and 1), then checks up to six against the full rule set. If none fits, the author can revise the relation at its source line.%
{}
The compiler repeats placement with measured \kit{} assets and dresses tables and shelves. It checks support, orientation, access and clearance, moving children with their host. Across \VBenchN{} runs, 8,374 of 8,816 tracked instances reached export, 12 merged and 430 were lost. The gate removed \VGateDropped{} instances, 85 of which had no mesh to export.

\paragraph{Simulation export.} The exporter places each MuJoCo model at its compiled pose~\cite{todorov2012mujoco}. Hand-scale objects and stored contents that settle at rest retain free joints. Others are welded to their support. The exporter attempts to separate penetrations over 1\,cm and sweeps doors, drawers and lids for obstructions.

{}

\subsection{Line-Level Feedback And Repair}
\label{sec:feedback}

\paragraph{Tracing a finding.} To guide the next model call, a source map links each object and relation to its statement and loop iteration. A warning or error identifies the failed rule, the object and the measured discrepancy, with its source location and a proposed edit when available.
\[ r = \langle \mathit{code}, \mathit{object}, \mathit{at}^{?}, \mathit{detail}, \mathit{fix}^{?} \rangle. \]
Severity, prior attempts and other affected objects accompany the finding when known. Across compilation, the gate, loss tracking and audits, \PTLTVDiagloc\,\% of findings identified a source line.

\paragraph{Testing a repair.} Hard errors trigger a repair round. The model can also address warnings within its time budget (default \VAuthorBudget\,s). The compiler marks a proposed resize or deletion as checked if replay clears the finding without introducing an error or losing another object. The author can use that edit or write its own patch. Recompilation checks its effect on the other relations (Sec.~\ref{sec:exp-contrib}).%
{}

In Fig.~\ref{fig:overview}, the plant placed on line~\VRexLinePlant{} exceeds its support. The diagnostic points to the nightstand on line~\VRexLineNs{}. One call enlarged the nightstand to hold the plant and lamp.

\subsection{\kit{} Asset Programs}
\label{sec:artikit}
\begin{figure*}[t]\centering
\includegraphics[width=\textwidth]{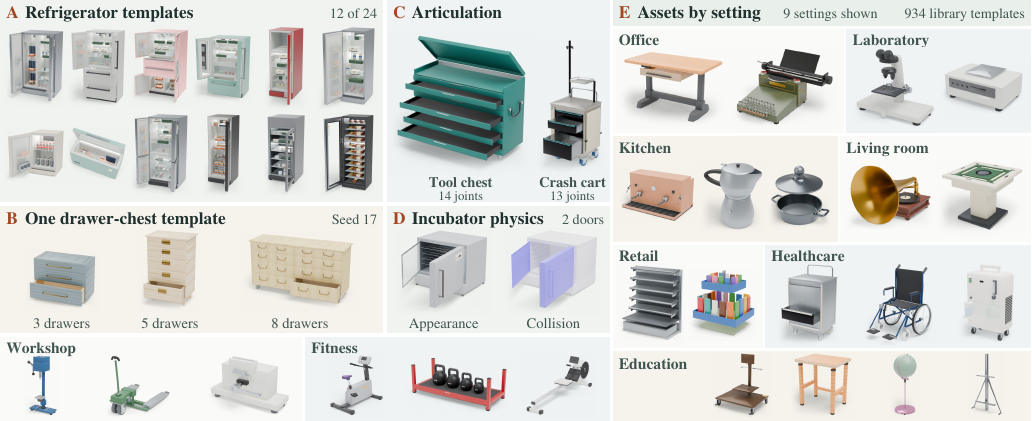}%
\caption{\textbf{How \kit{} varies an asset.} Refrigerator templates differ in how their contents can be reached (A). Changing the drawer count and cabinet dimensions within one template changes its working slides (B). Opening the joints reveals the interior (C). The same incubator pose shows surfaces and collision geometry, with moving parts in violet (D). Panel E groups examples from the 934-template library by setting. Across 60 evaluated worlds, 342 templates served 3,948 requests.}
\label{fig:akcover}
\end{figure*}%

\paragraph{From a description to an asset.} When rules leave a request unresolved, a lightweight LLM extracts the object name, aliases, dimensions, part counts and part-specific attributes. Names, proposed keys and rule matches yield up to six candidates. The model reads the candidates' parameter schemas, chooses a design and can set its width, finish or shelf count. This lets a request for more shelves change the interior while a request for a different finish changes the appearance. It can also decline the request. A seed fills unspecified parameters within their allowed ranges. On \ILRows{} requests covering 151 template keys and 26 cases without an exact template, accuracy rose from \ILRulesTopOne{} to \ILIntentTopOne\,\% over rules alone. Fully correct decisions, including parameters and delivery verdict, rose from \ILRulesFully{} to \ILIntentFully\,\%. Across two runs it declined 41 of 48 requests that required refusal.%

\paragraph{Reusable programs.} Mesh collections and image-based generators supply shape and appearance~\cite{deitke2023objaverse,li2025triposg,xiang2025trellis,sam3d2025}. \kit{} templates also specify internal support surfaces, joint axes and collision geometry. A frontier coding agent writes each template once (median \RCAkcMinMed{} minutes and \$\RCAkcUsdMed), amortizing the per-object coding used elsewhere~\cite{zhang2026usdcraft,cai2026artisan,wang2026scenecode,xiao2026roomwright}. Admission tests build the requested asset at four seeds. They check retrieval, requested attributes, physical validity, variation across seeds and exact replay at a fixed seed.%
{}

\paragraph{Building the asset.} Consider a request for a French-door refrigerator with three shelves. The door arrangement constrains which mechanism to retrieve. The shelf count is a parameter of that design. The program hinges the doors on opposite cabinet edges and fits the shelves inside. As the cabinet widens, the door leaves and shelf spans follow it. The same dimensions determine the collision surfaces that carry groceries as the doors swing. Material densities and part geometry determine mass and inertia. Reusing the settings and seed reproduces the entire assembly.

{}

\section{Experiments}
\label{sec:experiments}

{\begin{table}[tp]
\centering\footnotesize
\caption{\textbf{Five systems on \PTAN{} paired households} (seed~1). Visual quality averages realism, functionality and richness. Overall adds adherence. Infinigen and EG~V2 receive room types.}
\label{tab:main}
\setlength{\tabcolsep}{1.8pt}\setlength{\aboverulesep}{0pt}\setlength{\belowrulesep}{0pt}\setlength{\extrarowheight}{0.5pt}
\newcommand{\dimensionrow}[1]{%
  \rowcolor{black!7}\multicolumn{6}{@{\hspace{1.6pt}}l@{}}{\sffamily\bfseries #1}\\}
\begin{ptfit}\begin{tabular}{@{}>{\raggedright\arraybackslash}p{3.12cm}Trrrr@{}}
\toprule
 & Ours$^{a}$ & SceneSmith$^{b}$ & Infinigen$^{c}$ & EG~V2$^{d}$ & SAGE \\
Prompts & $n{=}\PTAN$ & $n{=}\PTAN$ & $n{=}\PTAIGN$ & $n{=}\PTAEGN$ & $n{=}\SGSoneN$ \\
\midrule
\dimensionrow{Time}
Minutes per scene$\downarrow$ & \best{\PTATVWallmedmin{}} & \PTASSWallmedmin{} & \PTAIGWallmedmin{} & \PTAEGWallmedmin{} & \SGSoneWallmedmin{} \\
\dimensionrow{Cost}
Dollars per scene$\downarrow$ & \EVCostTotalTV{} & \EVCostTotalSS{}$^{e}$ & \EVCostTotalIG{} & \EVCostTotalEG{} & \SGSoneTotal{} \\
GPU hours per scene$\downarrow$ & \EVCostGPUTV{} & \EVCostGPUSS{} & \EVCostGPUIG{}$^{f}$ & \EVCostGPUEG{} & \SGSoneGpuh{} \\
\dimensionrow{Quality}
Visual quality$\uparrow$ & 6.81 & 6.48 & 4.11 & 3.71 & 5.43 \\
Overall quality$\uparrow$ & \PTATVJudge{} & \PTASSJudge{} & --- & --- & \SGSoneJudge{} \\
Objects in collision (\%)$\downarrow$ & \HHCollOurs{}$^{g}$ & \HHCollSmith{}$^{g}$ & \PTAIGColl{} & \PTAEGColl{} & \SGSoneColl{} \\
Free bodies moving (\%)$\downarrow$ & \PTATVUnst{} & \PTASSUnst{} & \PTAIGUnst{} & {\scriptsize\PTAEGFree{} free} & \SGSoneUnst{} \\[-1pt]
Free bodies at rest (strict, \%)$\uparrow$ & \best{\PTEATVPOnestrict{}} & \PTEASSPOnestrict{} & \PTEAIGPOnestrict{} & {\scriptsize bodies} & \SGSoneErsPonestrict{} \\
\dimensionrow{Diversity}
Categories per scene$\uparrow$ & \EVDivCatsTV{} & \EVDivCatsSS{} & \EVDivCatsIG{} & \EVDivCatsEG{} & \SGSoneCatsFf{} \\
Distinct categories$\uparrow$ & \EVDivUnionTV{} & \EVDivUnionSS{} & \EVDivUnionIG{} & \EVDivUnionEG{} & \SGSoneUnion{} \\
\dimensionrow{Fidelity}
Area error (\%)$\downarrow$ & \EVFidAreaTV{} & \EVFidAreaSS{} & \EVFidAreaIG{} & \EVFidAreaEG{} & \SGSoneFidArea{} \\
Prompt match, Sonnet$^{g}\uparrow$ & \HHMatchSonnetOurs{} & \HHMatchSonnetSmith{} & --- & --- & \HHMatchSonnetSage{} \\
Prompt match, GPT$^{g}\uparrow$ & \HHMatchGPTOurs{} & \HHMatchGPTSmith{} & --- & --- & \HHMatchGPTSage{} \\
\dimensionrow{Simulation readiness}
Openable objects per scene$\uparrow$ & \best{\PTATVArt{}} & \PTASSArt{} & \PTAIGArt{} & \PTAEGArt{} & \SGSoneArt{} \\
Hinges/slides per scene$\uparrow$ & \best{\PTATVIntjoints{}} & \PTASSIntjoints{} & \PTAIGIntjoints{} & \PTAEGIntjoints{} & \SGSoneIntjoints{} \\
Native physics (\%)$\uparrow$ & \PTATVOwnphys{} & \PTASSOwnphys{} & \PTAIGOwnphys{} & \PTAEGOwnphys{} & \SGSoneOwnphys{} \\[-1pt]
 & {\scriptsize(\PTATVOwnphyskn{})} & {\scriptsize(\PTASSOwnphyskn{})} & {\scriptsize(\PTAIGOwnphyskn{})} & {\scriptsize(\PTAEGOwnphyskn{})} & {\scriptsize(\SGSoneOwnphyskn{})} \\
Joints that open cleanly (\%)$\uparrow$ & \PTATVPullclean{} & \PTASSPullclean{} & {\scriptsize\PTAIGIntjoints{} joints} & {\scriptsize\PTAEGIntjoints{} joints} & {\scriptsize\SGSoneIntjoints{} joints} \\[-1pt]
 & {\scriptsize(\PTATVPullkn{})} & {\scriptsize(\PTASSPullkn{})} & & & \\
Grasp sites per scene$\uparrow$ & \PTATVGrasp{} & \PTASSGrasp{} & \PTAIGGrasp{} & \PTAEGGrasp{} & \SGSoneGrasp{} \\
Items in closed storage$\uparrow$ & \PTATVRichbehind{} & \PTASSRichbehind{} & \PTAIGRichbehind{} & \PTAEGRichbehind{} & \SGSoneRichbehind{} \\
\bottomrule
\end{tabular}\end{ptfit}

\smallskip
\begin{minipage}{\columnwidth}\scriptsize\raggedright
Bold marks a paired sign test ($p{<}.05$) against the runner-up. Time and area error are medians. Motion exceeds 5\,cm or $10^\circ$ in 2\,s. Strict rest allows 1\,cm, $5^\circ$ and 1\,mm creep in 5\,s. Clean opening reaches 95\% travel without new contact. $^{a}$Includes storage contents. \RTCAFree{}/\RTCACand{} movable candidates exported free. $^{b}$Z-Image-Turbo and TRELLIS. $^{c}$Six room types, imported colliders. $^{d}$Static export. $^{e}$Complete costs on \EVCostNSS{} rooms. $^{f}$Assumed zero. $^{g}$Independent native-scene evaluation on the same seven prompts. Other rows use the shared-server runs.
\end{minipage}
\end{table}
}%
\subsection{Protocol}
\label{sec:exp-setup}

\paragraph{Inputs and completion.} We gave \sys{} and SceneSmith the same ten initial scene requests. All ten \sys{} exports loaded in MuJoCo. Three SceneSmith~\cite{scenesmith2026} requests ended without a scorable export under the completion rule, leaving seven paired households. \AuthorModel{} wrote our rooms and selected assets. SceneSmith, Holodeck~\cite{yang2024holodeck} and EmbodiedGen~V2~\cite{wang2026embodiedgenv2} used GPT-5.6-Sol. EmbodiedGen and Infinigen~\cite{raistrick2024infinigenindoors} received room types. SAGE used its published pipeline~\cite{xia2026sage}.%

\paragraph{Visual and physical measures.} On the seven household pairs, \JudgeModel{} and \JTwoModel{} scored eight views for realism, functionality, prompt match (adherence to the full request) and richness on a 1--10 scale. All systems shared a MuJoCo evaluator. Diversity covers nine residential types and scale covers \VBenchTypes{} types at three seeds. For 28 detailed prompts we compiled fixed room programs at seed 1 and scored five matched views per system.
\subsection{Time And Cost}
\label{sec:exp-speed}
\label{sec:exp-scenesmith}
\label{sec:exp-system}
\begin{figure*}[t]
  \centering
  \includegraphics[width=\textwidth]{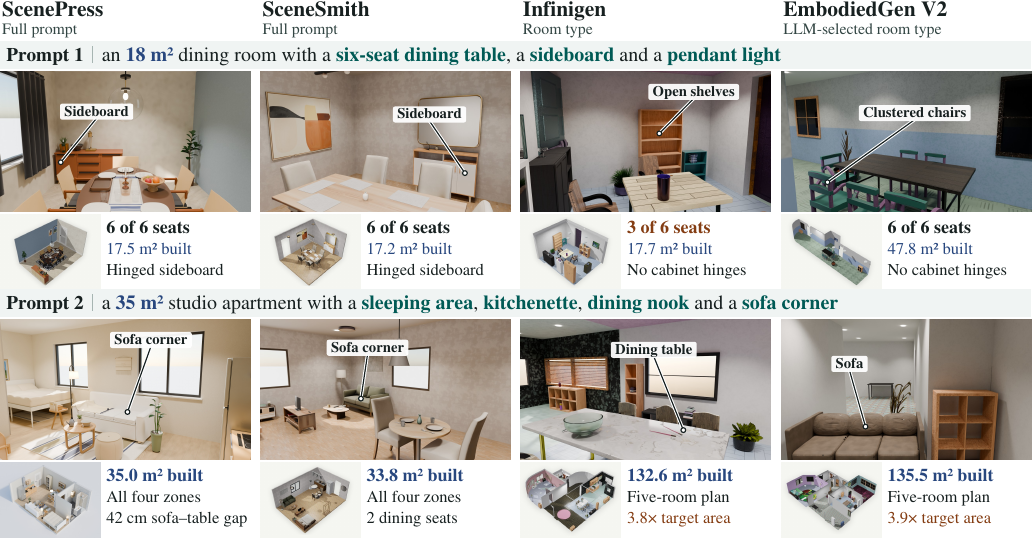}
  \caption{\textbf{Two household prompts across four systems.} Eye-level views use $72^\circ$ cameras and cutaways a $45^\circ$ bearing. The first two systems received the prompt, the others its room type. Counts and areas come from the exports. The illustrated \sys{} studio is a separate generation at the same prompt and seed. Table~\ref{tab:main} uses the seven evaluation exports.}
  \label{fig:grid4}
\end{figure*}%

\paragraph{Time.} Median build time was \PTATVWallmedmin{} minutes on a shared \VCores{}-core server with an A100, versus \QMSPHaikuMinutes{} in the serial evaluation (Table~\ref{tab:agents}). Median per-prompt time ratios relative to \sys{} were \PTARatioWallSSoverTV$\times$ for SceneSmith, \PTARatioWallEGoverTV$\times$ for EmbodiedGen~V2 and \PTBRatioWallMed$\times$ for residential Infinigen.%
{}

\paragraph{Cost.} \sys{} averaged \$\EVCostTotalTV{} per room, SceneSmith \$\EVCostTotalSS{} on \EVCostNSS{} metered rooms. Including retries on all ten requests, model fees totaled \$1.67 versus \$89.32. \sys{} used 1.28 process-hours and SceneSmith at least 50.53 (19/22 attempts timed). With the same author in both harnesses, \sys{} took \RVSolSevenWallmeanmin{} minutes and \$\RVSolSevenUsd{} per scene, with quality 6.61 versus 6.89 for SceneSmith. The projected \$\RCAkcLibUsdK{}k in first-pass template fees amortizes after \RCAkcBreakEvenSS{} rooms at these rates, excluding retries and labor.%
{}

\subsection{Quality, Diversity And Fidelity}
\label{sec:exp-quality}
\label{sec:exp-infinigen}
\label{sec:exp-divfid}
\label{sec:exp-gallery}

\paragraph{Household ratings.} Overall quality (three visual criteria plus adherence) was \PTATVJudge{} for \sys{} and \PTASSJudge{} for SceneSmith%
\ (difference $\PTAPairTVSSMean$, 95\% CI $[\PTAPairTVSSLo,\PTAPairTVSSHi]$). A second judge~\cite{panickssery2024selfpreference} gave \JTwoATvGpt{}/\JTwoASsGpt{} ($p=\JTwoATvssGptP$). For prompt match, eight anonymous views from independent household builds gave \sys{}/SceneSmith scores of \HHMatchSonnetOurs{}/\HHMatchSonnetSmith{} (Sonnet) and \HHMatchGPTOurs{}/\HHMatchGPTSmith{} (GPT). Five pairs tied for Sonnet and six for GPT (both $p=1$, paired sign test).%

\paragraph{Diversity.} Excluding automatic contents, scenes averaged \EVDivCatsTV{} distinct category head nouns (SceneSmith \EVDivCatsSS{}). Across \EVDivSeedTypes{} residential types, category dissimilarity between seeds was \EVDivSeedjacTV{} versus Infinigen's \EVDivSeedjacIG{} (one minus Jaccard).%
{}
Median floor-area error was \EVFidAreaTV\,\% (SceneSmith \EVFidAreaSS\,\%). After freezing the system, we elicited 40 prompts in one model call without project access. All 40 worlds stepped in MuJoCo and 28 passed both compiler and physical checks. Of 68 planned rooms, 65 used a known recipe. The asset builder reported no template for 37 of 3,162 requests. In 31 cases a custom asset with the requested ID reached export.%

\begin{figure}[tb]
\centering
\includegraphics[width=\columnwidth]{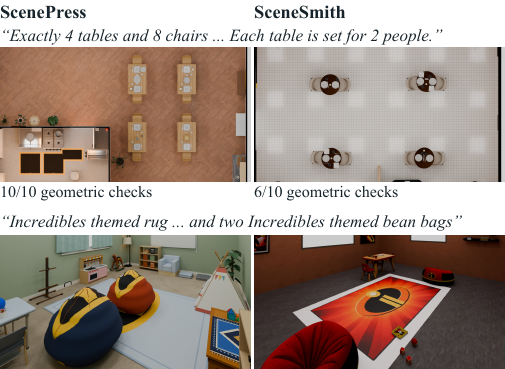}
\caption{\textbf{Which instructions survive generation?} Both restaurants have four tables and eight chairs. The ten checks also test the counts and placement of tableware. The playroom asks for matching prints on its rug and beanbags. Crops from the judged views show where each print appears.}
\label{fig:public-prompt-pair}
\end{figure}

\paragraph{Detailed-room fidelity.} Both judges scored SceneSmith higher on visual adherence across 28 pairs (paired signed-rank $p=.058,.035$). In 13 rooms a judge reported a missing or unrecognizable requested item, and in 13 a misplaced item. Figure~\ref{fig:public-prompt-pair} shows the fabric and tableware requirements.
\par\smallskip\noindent{\footnotesize
\begin{tabular*}{\columnwidth}{@{}l@{\extracolsep{\fill}}rr@{}}\toprule
Visual score (\sys{} / SceneSmith) & GPT & Sonnet\\\midrule
Prompt adherence & 7.29 / 7.89 & 5.54 / 6.07\\
Realism & 7.68 / 7.07 & 5.64 / 5.79\\
Functionality & 7.46 / 7.43 & 5.71 / 6.07\\
Richness & 7.86 / 7.32 & 5.93 / 5.86\\
\midrule
Geometric requirement & \sys{} & SceneSmith\\\midrule
Object counts & 92/123 & 84/123\\
Relations between objects & 29/58 & 19/58\\
Relations to the room & 19/33 & 26/33\\
All requirements & 140/214 & 129/214\\
Mean fraction per room & 0.642 & 0.615\\\bottomrule
\end{tabular*}}\par
For 20 object-pair requirements where both worlds contained enough of the requested objects, \sys{} satisfied 18 and SceneSmith 15. On all 214 checks, the per-room comparison yielded 12 wins, four ties and 12 losses ($p=.679$).

\begin{figure*}[t]
\centering
\includegraphics[width=\textwidth]{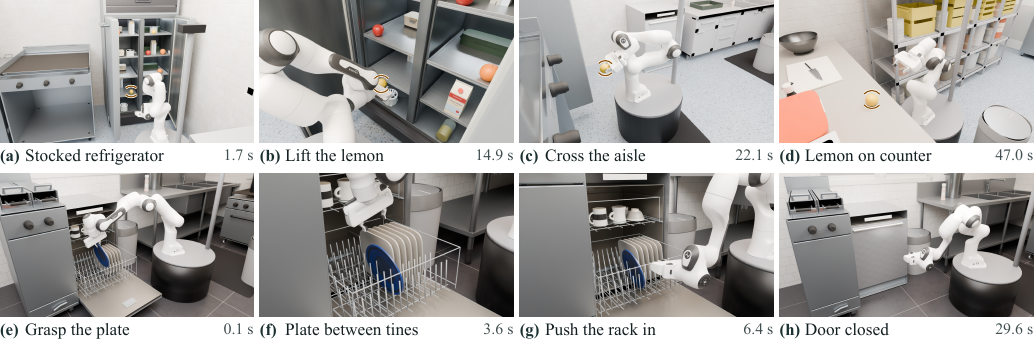}
\caption{\textbf{Franka manipulation in furnished kitchens.} The refrigerator doors start open with the interior lit. The robot lifts a lemon and carries it to the counter (a--d). In a second trial it seats a plate between the tines, pushes the rack in and closes the dishwasher (e--h). Both rows replay MuJoCo trajectories in Blender Cycles at the indicated simulation times.}
\label{fig:kitchen-cycles}
\end{figure*}

\subsection{Simulation Readiness}
\label{sec:exp-embodied}

\paragraph{Articulation.} SceneSmith generates rigid meshes. Its library joints have closing springs and lack grasp sites~\cite{jin2025artvip}.%
{}

\sys{} exported colliders, mass and inertia for \PTATVOwnphys\,\% of objects. \PTATVPullkn{} opening joints reached 95\,\% travel without new disallowed contact. The evaluated Infinigen and EmbodiedGen exports had no joints. Under \SimAHingeNm\,N\,m hinge torque or \SimASlideN\,N slider force for \SimAPushS\,s, \PullXTVmjExpHalfK{}/\PullXTVmjExpHalfN{} joints reached half travel in MuJoCo and \PullXTVisExpHalfK{}/\PullXTVmjExpHalfN{} in Isaac Sim. Removing SceneSmith's springs raised its count from \PullXSSmjExpHalfK{}/\PullXSSmjExpHalfN{} to \PullXSSmjZeroHalfK{}/\PullXSSmjExpHalfN{} in both%
.%
{}

\paragraph{Stability.} On the seven prompt-matched builds, no counted object penetrated another by over 1\,cm at initialization (\sys{} $0/\HHEvaluatedOurs$, SceneSmith $0/\HHEvaluatedSmith$). The check excludes declared support pairs. For dynamic stability, we tested the \RTCAFree{}/\RTCACand{} pieces exported free in the shared-server study. It fixed \RTCAPre{} initially and welded \RTCAFailed{} after the rollout.%
{}

Without storage contents, \EXPhysATVStb\,\% and \EXPhysATVSage\,\% passed the SceneSmith~\cite{scenesmith2026} and SAGE~\cite{xia2026sage} stability tests (SceneSmith \EXPhysASSStb\,\%, \EXPhysASSSage\,\%). With contents, at most \EXPortTVIsMoved{}/\EXPortTVFree{} free bodies moved over 2\,cm in 5\,s in any of the three simulators.%
{}

\paragraph{Robot interaction.} Direct MuJoCo actuation opened all \SimAOpenN{} joints. To test the exports with a robot, Haiku programs called fixed skills on a mobile Franka in Isaac Sim. The robot opened \SimAOpenK{}/\SimAOpenN{} joints and placed \SimAPlaceK{}/\SimAPlaceN{} objects. Five openings failed at inverse kinematics. A kinematic search found Franka approaches to 9/21 sampled handles in seven unmodified households. Opus programs transferred a spoon in 5/5 MuJoCo and 3/3 Isaac Sim trials, and in 4/8 trials with the lab workstations and goals shifted $\pm10$\,cm.

\paragraph{Appliance tasks.} A Franka retrieved a lemon from 21 groceries and carried it 4.32\,m (Fig.~\ref{fig:kitchen-cycles}). Two of three initial grasps succeeded and a retry recovered the third. The fixed policy passed two of three further grasp offsets. In a 60\,cm dishwasher, the robot loaded a plate beside six standing plates at all three offsets ($0,\pm25$\,mm). The tines supported the plate and the door stayed within $0.01^\circ$ of closed for 2\,s. Of four further widths, only 55\,cm succeeded.

\subsection{Lightweight Authors And Coding Harnesses}
\label{sec:exp-authors}
\label{sec:exp-harness}

\begin{table}[t]
\centering\footnotesize
\caption{\textbf{\sys{} and two general coding harnesses} on the main set, run serially. Table~\ref{tab:main} uses a shared server.}
\label{tab:agents}
\setlength{\tabcolsep}{2.6pt}
\begin{ptfit}\begin{tabular}{@{}lrrrrrr@{}}
\toprule
 & Min.$\downarrow$ & \$$\downarrow$ & Judge$\uparrow$ & Obj.$\uparrow$ & Open$\uparrow$ & Rest$\uparrow$ \\
\midrule
\rowcolor{tkTVRow}\sys{} + Claude Haiku~4.5 & \QMSPHaikuMinutes{} & \QMSPHaikuUsd{} & \QMSPHaikuJudge{} & \QMSPHaikuObjects{} & \QMSPHaikuArt{} & \QMSPHaikuRest{} \\
\rowcolor{tkTVRow}\sys{} + Qwen3.8-27B & \QMSPQwenMinutes{} & \QMSPQwenUsd{} & \QMSPQwenJudge{} & \QMSPQwenObjects{} & \QMSPQwenArt{} & \QMSPQwenRest{} \\
\rowcolor{tkTVRow}\sys{} + GPT-6 Luna & \QMSPLunaMinutes{} & \QMSPLunaUsd{} & \QMSPLunaJudge{} & \QMSPLunaObjects{} & \QMSPLunaArt{} & \QMSPLunaRest{} \\
\rowcolor{tkTVRow}\sys{} + DeepSeek-V4.1-Flash & \QMSPDeepSeekMinutes{} & \QMSPDeepSeekUsd{} & \QMSPDeepSeekJudge{} & \QMSPDeepSeekObjects{} & \QMSPDeepSeekArt{} & \QMSPDeepSeekRest{} \\
\midrule
Claude Code (Opus~5.5) & \QMOpusMaxMinutes{} & \QMOpusMaxUsd{} & \QMOpusMaxJudge{} & \QMOpusMaxObjects{} & \QMOpusMaxArt{} & \QMOpusMaxRest{} \\
Codex (GPT-6.1-Sol) & \QMSolMaxMinutes{} & \QMSolMaxUsd{} & \QMSolMaxJudge{} & \QMSolMaxObjects{} & \QMSolMaxArt{} & \QMSolMaxRest{} \\
\bottomrule
\end{tabular}\end{ptfit}
\par\smallskip\parbox{\columnwidth}{
Judge averages four visual criteria (1--10). Open counts articulated objects. Rest is the percentage of free bodies passing the strict stability test.}
\vspace{-3mm}
\end{table}

\paragraph{Author choice.} With \AuthorModel{} selecting assets, three other lightweight authors scored \BMAHaikuFiveJudge{}--\BMAQwenJudge{} (\$\BMALunaTotal--\$\BMAQwenTotal{} per room).%
{}

\paragraph{Same author, two harnesses.} On seven prompts, the same Haiku model scored \HXSPHaikuFourJudgeMtwo{}/10 with \sys{} and \HXCCHaikuJudge{}/10 writing MuJoCo directly in Claude Code with Bash and a renderer (400 shell calls and 84 renderer calls across 14 sessions). The comparison includes the planner, layout compiler and asset library in the \sys{} harness.

\paragraph{Isolating host assignment.} With the same furnished scene, meshes, Bash and preview, Haiku retained 1/9 seats at fixed coordinates, 9/9 with Python pose queries and 9/9 with named hosts. Under $\pm20$\,cm host shifts, coordinates retained 42/60 assignments and relations 48/60. Both passed 6/10 room checks. Qwen had five minutes per furnished room. At 3,072 tokens per reply, relations produced four executable programs in five rooms and coordinates one. At 8,192 tokens both passed every check in 3/5 rooms, with median times of 102\,s and 270\,s, respectively.

\paragraph{What a relation preserves.} We gave Qwen identical \kit{} geometry, dimensions, Python and one preview revision on four professional-room briefs. Relations met 7/12 placement requirements and free-coordinate code met 9/12. Requiring the correct asset as well gave 4/12 and 3/12. Each arm exported three nonempty rooms that stepped in MuJoCo. Both placed two puppets on a worktable. Moving it 75\,cm east or west carried both puppets in the relation program. The coordinate program left them behind.

\paragraph{Isolating feedback.} On six physical edits requiring both objects, the anchor pose and their relation to survive, adding the source line alone left success unchanged. Supplying a tested edit raised Haiku from 4/6 to 6/6 and Qwen from 2/6 to 4/6. On eight seating and support edits, Qwen showed no consistent gain. Accepting a duplicate command gave 5/8 with either encoding, with or without the offered edit.

\paragraph{Frontier agents.} Across the seven requests, Codex issued 227 shell commands and called the renderer 31 times. Claude Code made 389 shell calls and 436 renderer calls. Both used Python to check their rooms. Claude Code scored highest on its six completions. Codex and all lightweight authors completed seven. The faster frontier agent took \QMTimeRatioMaxEffort{} times as long as the slowest lightweight author and cost over \QMCostRatioMaxEffort{} times as much per scene as the most expensive lightweight configuration (Table~\ref{tab:agents}).%
{}

\subsection{Component Ablations}
\label{sec:exp-contrib}
\label{sec:exp-thesis}
\label{sec:exp-ablation}

\begin{table}[t]
\centering\footnotesize
\caption{\textbf{Placement and asset controls.} Row one replaces the full placement pipeline. Row two changes only the floor solver. The last row measures asset construction time.}
\label{tab:parts-buy}
\setlength{\tabcolsep}{3pt}
\begin{tabular}{@{}>{\raggedright\arraybackslash}p{0.32\columnwidth}r@{\hspace{7pt}}>{\raggedright\arraybackslash}p{0.37\columnwidth}r@{}}
\toprule
Measure (sample) & \sys{} & Alternative & \\
\midrule
Defects per scene (\RVTwoN{} scene types) & \RVTwoRnDef & coordinate drafts without plan, recipes or compiler & \RVTwoCnDef \\
Floor relations met, \% (\SoftHDRelations) & \SoftHDHMetPct & adapted Holodeck DFS & \SoftHDHDMetPct \\
Objects in collision, \% (\VAblN{} scene types) & \VAblCtrlColl & no contact or opening pass & \VAblNoPassesColl \\
Objects per scene (same types) & \VAblCtrlObj & no repair loop or extend pass & \VAblNoCompileObj \\
Free floor reachable, \% & \VAblCtrlReach & (same arm) & \VAblNoCompileReach \\
Seconds per asset request (main set) & \PTATVAkobjmed & one TRELLIS mesh on a GPU & \PTASSTrellismed \\
\bottomrule
\vspace{-3mm}
\end{tabular}
\end{table}

With author and exporter fixed, changing the full placement pipeline won/tied/lost \RVTwoThreeDefRncnWtl{} on defects across \RVTwoThreeN{} prompt-seeds. Both solvers received identical pieces and relations. The adapted Holodeck DFS scored each relation on its pose grid and used 8.6 CPU-hours over 107 rooms. It placed \SoftHDHDPlacedPct\,\% of the pieces to our \SoftHDHPlacedPct\,\%. Even on the \SoftHDRealizable{} grid-realizable relations, our solver met \SoftHDRealHPct\,\% and DFS \SoftHDRealHDPct\,\% (paired gain per run 22.5 points, 95\% CI 15.9--29.0). Of \CENRel{} authored relations, \CENRelDroppedpct{} lost their objects. Across 60 rooms, \VFixResolved{}/\VFixApplied{} edits cleared their finding. Of 86 cleared placement fixes, 18 lost an original relation. All 14 household builds exported with and without recipes (seven prompts, two seeds). The two conditions had zero and one layout defect and scored 8.04 and 8.00 on adherence. Authored modules gained \BAJudgeLRMean{} points over rules with plans and assets fixed.

\paragraph{Unfamiliar room requests.} With layout examples, Qwen met 12/12 source-level requirements in animation, weaving, Foley recording and cartography. Removing the examples yielded 9/12. The cartography response lacked an executable entry point. These checks score the compiled layout before asset construction.
{}
{}
{}
{}

\section{Conclusion}
\label{sec:conclusion}

In the \sys{} harness, a lightweight model specifies what belongs in a scene and how objects relate. The compiler resolves those commitments into a layout and identifies the source of a conflict. \kit{} carries the resulting layout into simulation through articulated assets. In the dishwasher trial, the rack held the plate upright after release and left the door room to close. Shared parameters defined the visible tines and their collision surfaces. We provide the harness, \kit{} and the evaluation tools.

\paragraph{Limitations.} Geometric checks can locate a chair beside a desk but cannot recognize its upholstery. Both judges preferred SceneSmith on visual adherence across the 28 detailed rooms. Most evaluated rooms used a known layout recipe, leaving less evidence for unfamiliar layouts.%
{}
{}

\section*{LLM Usage Statement}
We used LLMs to assist with coding, debugging, and drafting and polishing text. The authors take full responsibility for the manuscript and its results.

\section*{Acknowledgements}
\sys{}'s scene solver contains code derived from the constraint solver of Infinigen~\cite{raistrick2024infinigenindoors}
(BSD-3-Clause, \copyright{}~2023 Princeton University): its simulated-annealing core, its room segmentation and its
degrees-of-freedom reasoning for relations. The file \texttt{THIRD\_PARTY\_NOTICES.md} of our repository lists the derived
files and the license. We thank the authors of SceneSmith, Infinigen and EmbodiedGen for releasing their code.

\onecolumn
\appendix
\phantomsection
\addcontentsline{toc}{part}{Supplementary Material}
\begin{center}
  {\LARGE\bfseries Supplementary Material\par}
\end{center}
\setcounter{figure}{0}
\setcounter{table}{0}
\setcounter{equation}{0}
\setcounter{algorithm}{0}
\setcounter{lstlisting}{0}
\renewcommand{\thefigure}{S\arabic{figure}}
\renewcommand{\thetable}{S\arabic{table}}
\renewcommand{\theequation}{S\arabic{equation}}
\renewcommand{\thealgorithm}{S\arabic{algorithm}}
\renewcommand{\thelstlisting}{S\arabic{lstlisting}}
\renewcommand{\theHfigure}{appendix.\arabic{figure}}
\renewcommand{\theHtable}{appendix.\arabic{table}}
\renewcommand{\theHequation}{appendix.\arabic{equation}}
\providecommand{\theHalgorithm}{}
\renewcommand{\theHalgorithm}{appendix.\arabic{algorithm}}
\providecommand{\theHlstlisting}{}
\renewcommand{\theHlstlisting}{appendix.\arabic{lstlisting}}
\providecommand{\mref}[1]{\ref{#1}}
\newenvironment{exhibit}{\par\medskip\noindent\begin{minipage}{\linewidth}\centering}{\end{minipage}\par\medskip}
\newcommand{\excap}[2]{\captionof{figure}{#1}\label{#2}}
\newcommand{\tabcap}[2]{\captionof{table}{#1}\label{#2}}
\newcommand{\pairtext}[2]{\par\smallskip\noindent\begin{minipage}[t]{.482\linewidth}\raggedright #1\end{minipage}\hfill\begin{minipage}[t]{.482\linewidth}\raggedright #2\end{minipage}\par\smallskip}
\lstdefinestyle{atlas}{language=Python, basicstyle=\ttfamily\fontsize{4.6}{5.5}\selectfont, backgroundcolor=\color{codebg},
  frame=none, xleftmargin=1.5pt, xrightmargin=1pt, breaklines=true, breakindent=10pt, columns=fullflexible, keepspaces=true,
  showstringspaces=false, upquote=true, stringstyle=\color{tkCodeStr}, keywordstyle=\color{kw}\bfseries,
  emph={on,place_on,on_floor,on_top_of,mounted,on_wall,hanging,hung_on,inside,in_array,in_arc,upright_in,embedded,
    recessed_into,along_wall,back_against_wall,companion_of,facing_each_other,ring_seat,overhead_of,at_head_side,surrounds,
    settled_on,against,against_wall,flush_wall,front_against,at_table,side_against,co_supported,beside,facing,aligned,
    centered_on,near,clear_of,under,between,above,centered_over},
  emphstyle=\color{tkCodeRel}\bfseries, moredelim=[is][\color{tkFaint}\mdseries]{|}{|}, aboveskip=0pt, belowskip=0pt}
\noindent\textbf{From a scene request to a robot task.} Four questions guide the evaluation.\par
\noindent\hyperref[sec:s-method]{\textbf{\ref*{sec:s-method}. Scene construction}} (p.~\pageref{sec:s-method}). How do a model's instructions determine where objects go and which parts move?\par
\noindent\hyperref[sec:s-contrib]{\textbf{\ref*{sec:s-contrib}. Contribution of the harness}} (p.~\pageref{sec:s-contrib}). With the same model, which design choices help it place and edit objects?\par
\noindent\hyperref[sec:s-compare]{\textbf{\ref*{sec:s-compare}. Cost and fidelity}} (p.~\pageref{sec:s-compare}). How much time and money does it take to build a room that matches its brief?\par
\noindent\hyperref[sec:s-robots]{\textbf{\ref*{sec:s-robots}. Simulation readiness}} (p.~\pageref{sec:s-robots}). Can a robot move through a furnished scene and use its objects to complete a task?

\section{Scene Programs And Asset Generation}\label{sec:s-method}\label{sec:s-language}
We examine how a lightweight model can specify a room through objects and relationships. Naming the nightstand that supports a plant lets the compiler keep the plant on it when the stand widens (Fig.~\ref{fig:s-running}). Selecting a refrigerator program in PartKit determines which bins swing with the doors and which shelves stay in the cabinet.

\begin{exhibit}
\resizebox{.97\linewidth}{!}{\tvfigfonts\begingroup
\definecolor{sourceink}{HTML}{20332F}
\definecolor{sourceaccent}{HTML}{246B5E}
\definecolor{sourcegray}{HTML}{50615D}
\definecolor{sourceband}{HTML}{EEF4F1}
\begin{tikzpicture}[x=1pt,y=1pt,inner sep=0pt,outer sep=0pt,
  head/.style={anchor=base west,font=\bfseries\fontsize{10}{11}\selectfont,text=sourceink},
  note/.style={anchor=base west,font=\fontsize{8.5}{10}\selectfont,text=sourcegray},
  row/.style={anchor=base east,font=\ttfamily\fontsize{8}{10}\selectfont,text=sourceaccent},
  code/.style={anchor=base west,font=\ttfamily\fontsize{8.15}{10}\selectfont,text=sourceink}]
\useasboundingbox (0,0) rectangle (495,198);
\node[head] at (2,187) {Source in \texttt{rooms/bedroom.py}};
\node[note] at (2,173) {The lamp and plant name the same support.};
\node[row] at (17,156) {14};
\node[code] at (25,156) {scene.place(lamp\_right,};
\node[code] at (43,145) {place\_on("bedroom\_nightstand\_right"))};
\node[row] at (17,128) {48};
\node[code] at (25,128) {scene.place(plant\_pot,};
\node[code] at (43,117) {place\_on("bedroom\_nightstand\_right"))};
\draw[sourcegray!37,line width=.45pt] (2,106)--(234,106);
\node[head] at (2,92) {Diagnostic on line 48};
\node[code,text=sourceaccent] at (2,78) {overlaps};
\node[note] at (48,78) {Lamp and pot each need $25 \times 25$\,cm.};
\node[note] at (2,65) {The compiler keeps a 3.2\,cm margin at the edge.};
\fill[sourceband,rounded corners=2pt] (0,0) rectangle (235,53);
\node[head] at (6,38) {Checked edit to the nightstand};
\node[row] at (17,22) {9};
\node[code] at (24,22) {target\_dims=(0.61, 0.49, 0.55)};
\node[note] at (6,7) {The plant keeps its original support.};
\node[head] at (245,187) {The two programs rendered from one camera};
\node[anchor=south west] at (245,22) {\includegraphics[width=250pt]{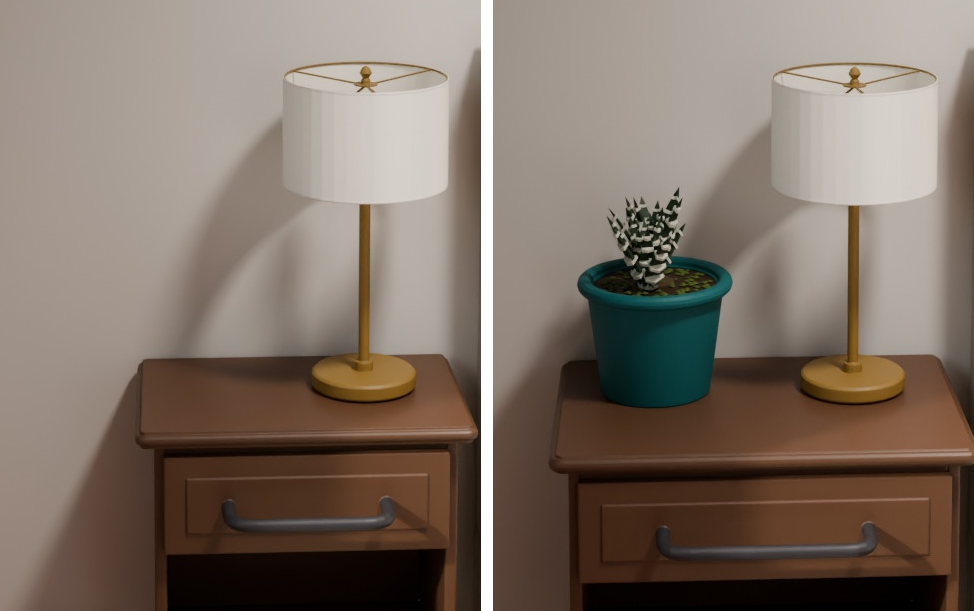}};
\node[note,text=sourceink] at (245,8) {Initial top \; $50 \times 40$\,cm};
\node[note,text=sourceink] at (372,8) {Edited top \; $61 \times 49$\,cm};
\end{tikzpicture}
\endgroup
}
\excap{\textbf{How a geometric failure becomes an editable line.} The compiler flags the plant placement on line~48 and checks a larger support before either mesh is built. The author edits the nightstand declaration on line~9. The revised program still places the plant on that nightstand, now on line~46. Both rendered views use the same camera.}{fig:s-running}
\end{exhibit}

\pairtext{\textbf{What the author chooses.} The author selects objects, sizes and supports. A wall run slides along the wall. A ring seat occupies one slot around its table. The compiler rejects world poses and reports invalid arguments at their source lines. Of \CENRel{} authored relations, \CENRelHeldpct{} held as written. Of the \CENRelChanged{} that changed, \CENRelChangedRec{} had a change recorded~for~the~object.}
{\textbf{What the compiler searches.} Wall runs are sampled every \RTPWallStepCm{}\,cm and surfaces at \RTPSurfaceGrid{}--\RTPSurfaceGridMax{} points per axis. Clearance, alignment and pose distance carry weights \RTPWClear{}, \RTPWAlign{} and \RTPWIdeal{}.
Up to \RTPRuleTopK{} feasible candidates receive full evaluation. Of 20 detailed rooms that passed the preview, three had penetrations over 1\,cm at export.
}

\begin{exhibit}
\includegraphics[width=.319\linewidth]{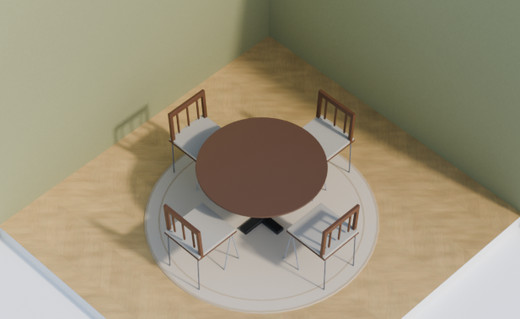}\hfill
\includegraphics[width=.319\linewidth]{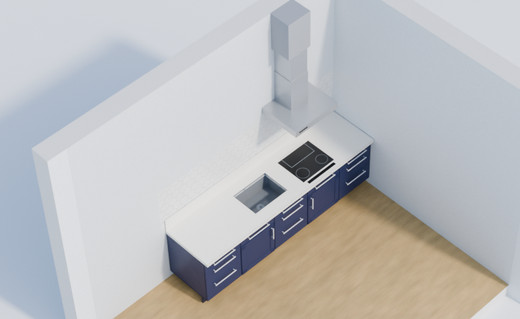}\hfill
\includegraphics[width=.319\linewidth]{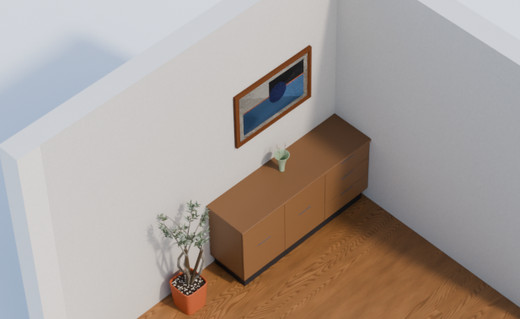}
\excap{\textbf{Three compiled relationships.} From left, chairs take slots around a dining table, a basin sits in its countertop, and a wall supplies both position and orientation for a mounted picture.}{fig:s-relations}
\end{exhibit}

\clearpage
\subsection{How Placement Relations Shape A Layout}
A prompt may specify which side of a bed a nightstand belongs on without giving a coordinate. Figure~\ref{fig:s-rel-examples} pairs six layouts with the lines that tell the compiler which side, support or distance to preserve.
\newenvironment{relationtile}[2]{%
  \begin{minipage}[t]{.484\linewidth}\vspace{0pt}\centering
  #1\par
  \vspace{1.5pt}{\small\bfseries #2\par}\raggedright
}{\end{minipage}}
\lstdefinestyle{relationexample}{style=atlas,basicstyle=\ttfamily\fontsize{8.6}{9.6}\selectfont,
  backgroundcolor={},emphstyle=\color{tkCodeRel!60!black}\bfseries,stringstyle=\color{tkMuted!70!black},breaklines=false,xleftmargin=1pt,xrightmargin=0pt,
  aboveskip=2pt,belowskip=0pt}
\begin{exhibit}
\begin{relationtile}{\includegraphics[width=\linewidth,height=120pt,keepaspectratio]{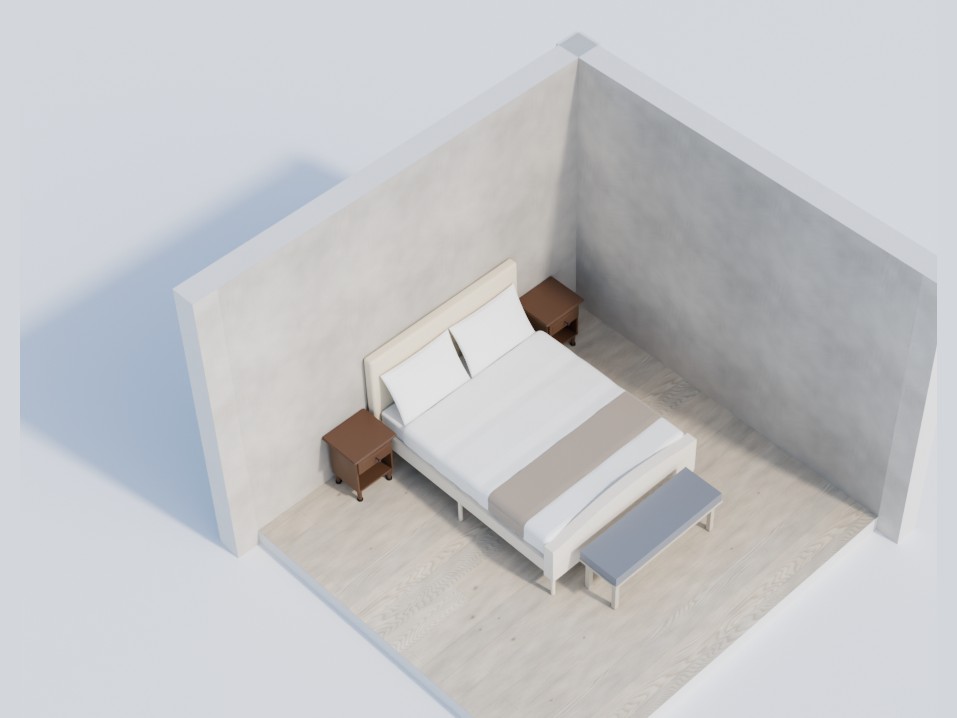}}{Bedside tables}
\begin{lstlisting}[style=relationexample]
scene.place(ns_l,
  at_head_side("bedroom_bed", side="left"))
\end{lstlisting}
\end{relationtile}\hfill
\begin{relationtile}{\includegraphics[width=\linewidth,height=120pt,keepaspectratio]{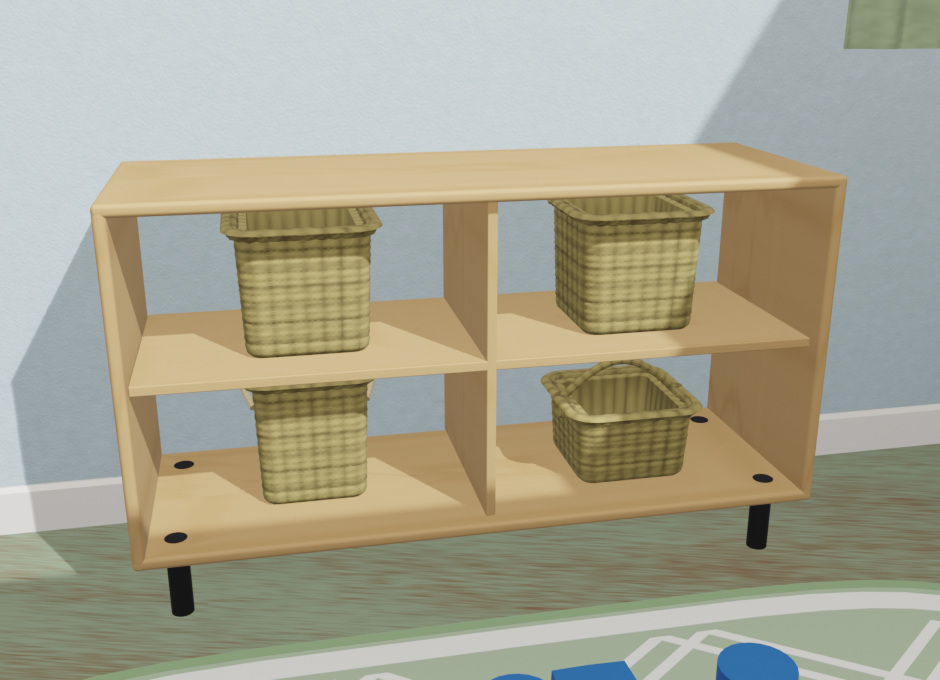}}{One basket per bay}
\begin{lstlisting}[style=relationexample]
scene.place(basket_1,
  inside("kids_bedroom_toy_storage", bay=0))
\end{lstlisting}
\end{relationtile}\\[5pt]
\begin{relationtile}{\includegraphics[width=\linewidth,height=120pt,keepaspectratio]{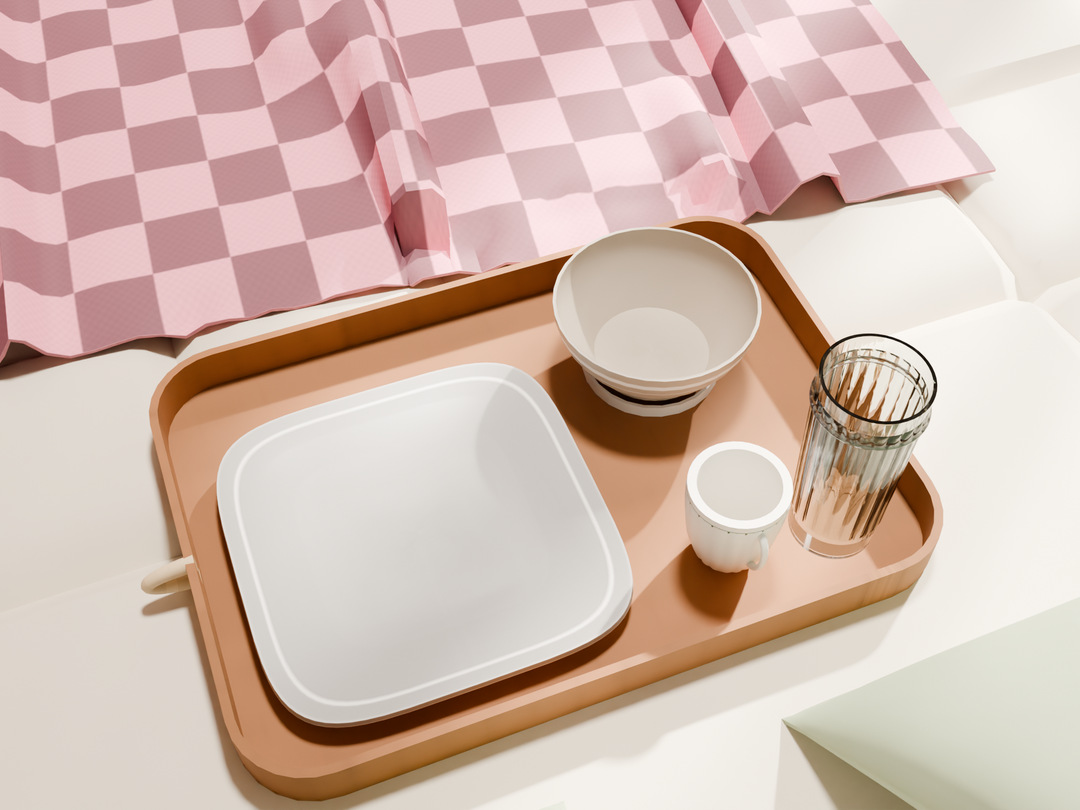}}{Breakfast on a bed}
\begin{lstlisting}[style=relationexample]
scene.place(breakfast_tray,
  place_on("bedroom_bed"))
scene.place(plate, place_on("bedroom_tray"))
\end{lstlisting}
\end{relationtile}\hfill
\begin{relationtile}{\includegraphics[width=\linewidth,height=120pt,keepaspectratio]{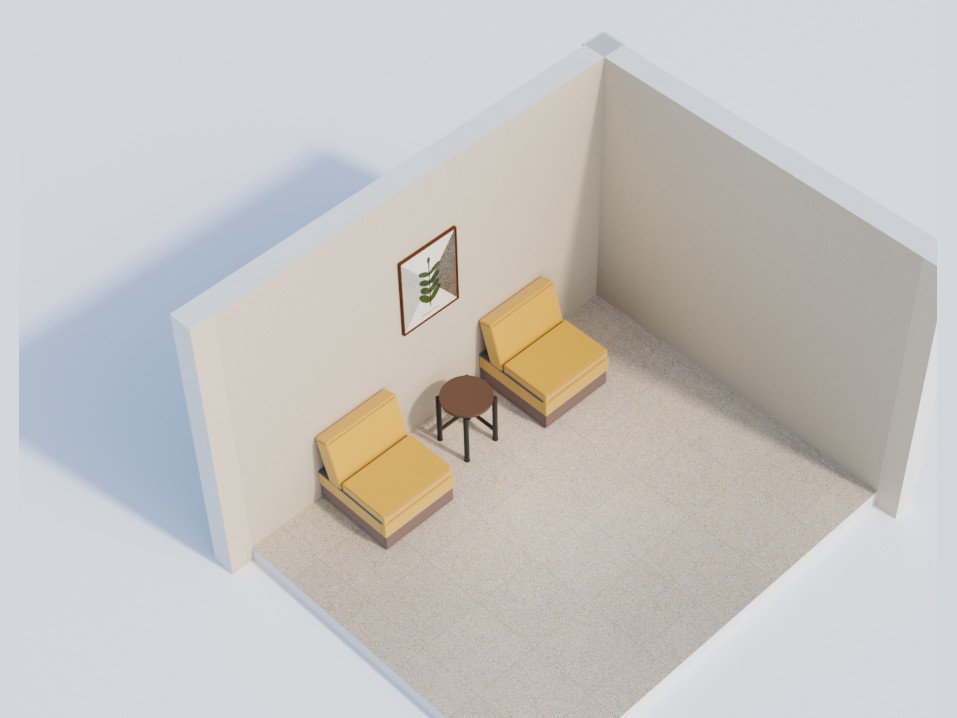}}{Table between two armchairs}
\begin{lstlisting}[style=relationexample]
scene.place(t, on_floor(room),
  between("den_armchair_0",
    "den_armchair_1", fraction=0.5))
\end{lstlisting}
\end{relationtile}\\[5pt]
\begin{relationtile}{\includegraphics[width=\linewidth,height=120pt,keepaspectratio]{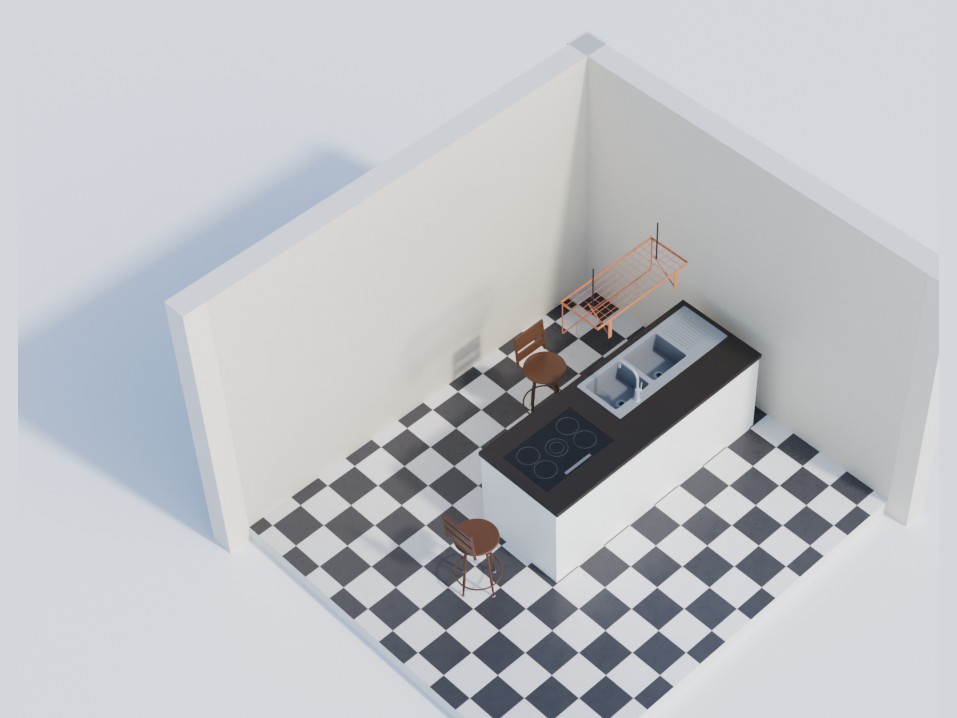}}{Rack above the island}
\begin{lstlisting}[style=relationexample]
scene.place(rack,
  overhead_of("kitchen_island", clearance=0.9))
\end{lstlisting}
\end{relationtile}\hfill
\begin{relationtile}{\includegraphics[width=\linewidth,height=120pt,keepaspectratio]{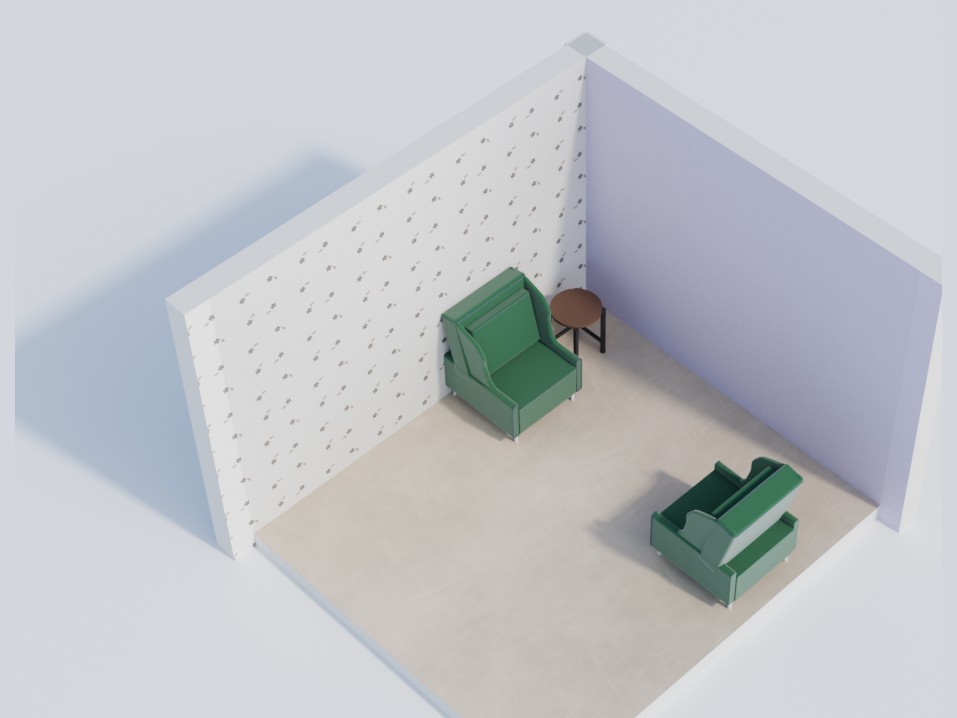}}{Facing armchairs}
\begin{lstlisting}[style=relationexample]
scene.place(chair2,
  facing_each_other("nook_armchair",
    dist=(2.0, 2.4), wall_snap=False))
\end{lstlisting}
\end{relationtile}
\excap{\textbf{From placement code to layout.} The two nightstands name opposite sides of the bed. Each basket names a different bay, numbered 0 through 3. In the breakfast scene, the bed supports the tray and the tray supports the dishes. After two seconds under gravity, all four items rested on the tray alone.}{fig:s-rel-examples}
\end{exhibit}

\pairtext{\textbf{What does the author specify?} The table sits at the chairs' midpoint. The rack clears the island by 0.9\,m. The facing chairs can be 2.0--2.4\,m apart.}
{\textbf{How does the compiler choose a pose?} For the plate, it searches the tray surface. The plate must stay supported even if another request would move it past the rim. If no candidate fits, the diagnostic points to the placement line.}

\clearpage
\subsection{Template Retrieval And Parameter Selection}\label{sec:s-artikit}
Both methods share one procedural content generation (PCG) library. \emph{Rule-based lookup} matches prompt words to keywords and aliases and maps recognized attributes to parameters. \emph{LLM-guided lookup} keeps clear matches. Otherwise, a lightweight LLM forms a structured query naming the object and its part-specific attributes. PartKit retrieves candidates from this query. The model chooses one and sets its parameters. A seed fills unspecified values. For a $1.0\times0.8\times2.0$\,m commercial fridge, the model chose a reach-in from four candidates. The $1.000\times0.802\times2.000$\,m export has two stainless-steel door frames.

\begin{exhibit}
\includegraphics[width=.70\linewidth]{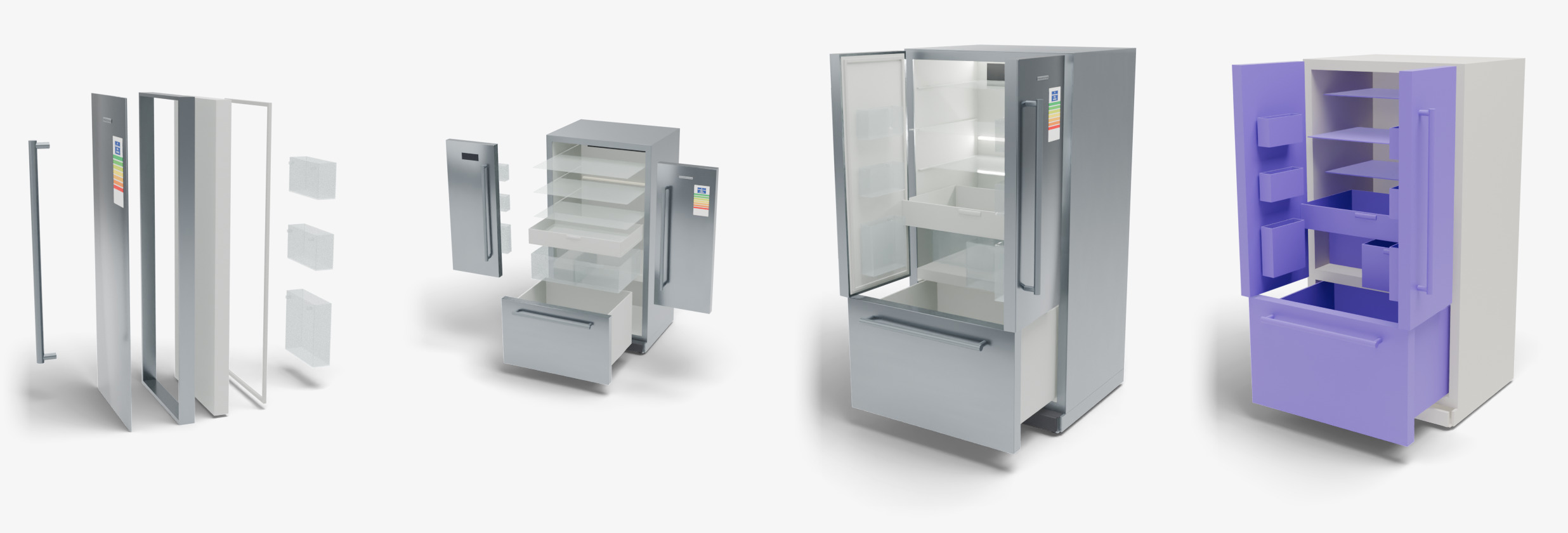}\\[2pt]
{\small\makebox[.195\linewidth]{Door and bins}\makebox[.195\linewidth]{Parts}\makebox[.195\linewidth]{Joints}\makebox[.195\linewidth]{Collision geometry}}
\excap{\textbf{What a French-door refrigerator carries into simulation.} The bins move with the doors and the shelves stay with the cabinet. The same build supplies support surfaces, joint axes and limits, and collision geometry.}{fig:s-fridge}
\end{exhibit}

\noindent\begin{minipage}[t]{.482\linewidth}\vspace{0pt}\raggedright
\textbf{Which object does the user want?} On \ILRows{} single-asset requests, LLM guidance raised first-choice accuracy from \ILRulesTopOne\% to \ILIntentTopOne\%, averaged across two cold runs. A correct choice returns an accepted template or declines a request that has no suitable match. In 39 requests, the wording suggested a second object. For a lemon from a porcelain fruit bowl, rule-based lookup returned the bowl. The model identified the lemon as the target. The model resolved 35 of these 39 requests, up from 22.

\smallskip\textbf{Which parts take the requested attributes?} Across 631 requested parameter values, accuracy rose from \ILRulesParams\% to \ILIntentParams\%. Both routes selected the same foosball table with wooden grips and chrome rods. The model also assigned black to all 11 players on one team and orange to all 11 on the other.
\end{minipage}\hfill
\begin{minipage}[t]{.482\linewidth}\vspace{0pt}\centering\small
\begin{ptfit}\begin{tabular}{@{}lrr@{}}
\toprule
 & Rule-based & LLM-guided \\
\midrule
Correct first choice (\%) & \ILRulesTopOne & \best{\ILIntentTopOne} \\
\quad Ambiguous wording (\%) & \ILRulesTopOneConf & \best{\ILIntentTopOneConf} \\
Correct refusal (\%) & \ILRulesRefuse & \best{\ILIntentRefuse} \\
Requested values correct (\%) & \ILRulesParams & \best{\ILIntentParams} \\
Complete response correct (\%) & \ILRulesFully & \best{\ILIntentFully} \\
Model calls / 100 requests & \ILRulesCalls & \ILIntentCalls \\
\$ / 1{,}000 requests & \ILRulesUsd & \ILIntentUsd \\
Median seconds / request & \ILRulesLat & \ILIntentLat \\
\bottomrule
\end{tabular}
\end{ptfit}\par\smallskip
\includegraphics[width=.493\linewidth]{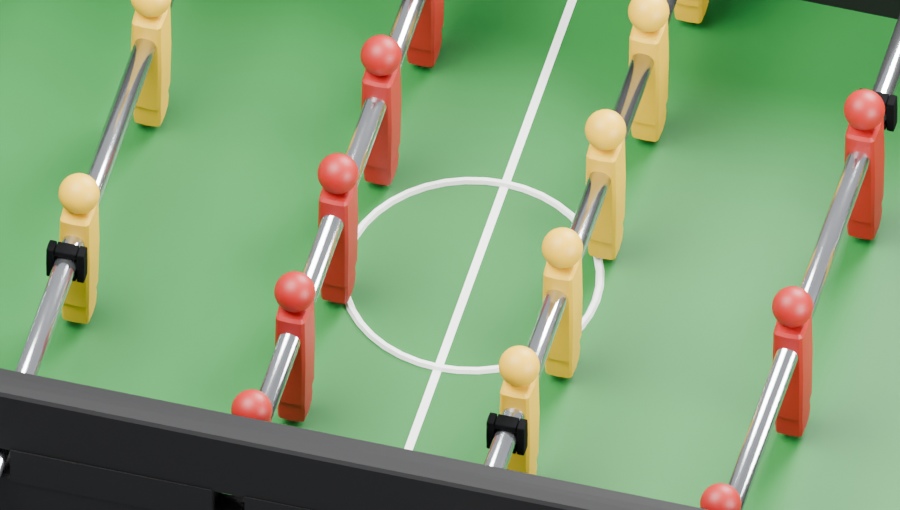}\hfill
\includegraphics[width=.493\linewidth]{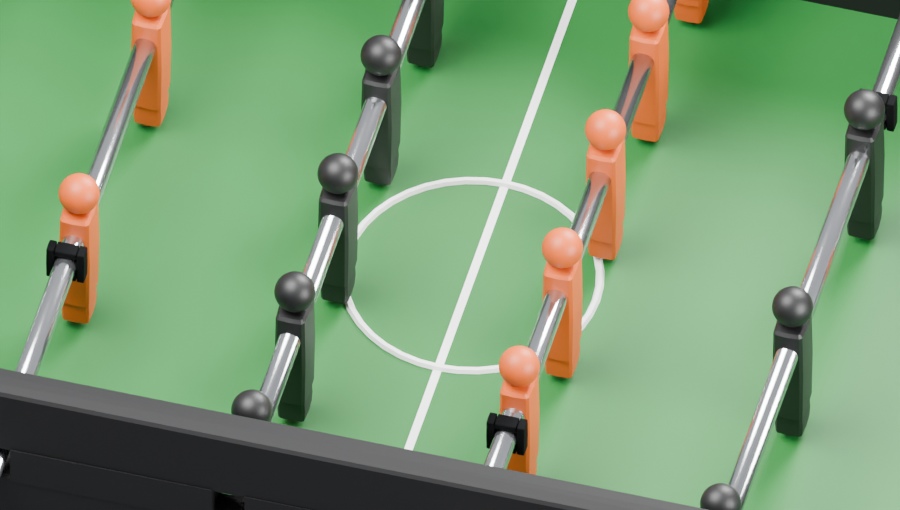}\\[-1pt]
\makebox[.49\linewidth]{Rule-based lookup}\hfill\makebox[.49\linewidth]{LLM-guided lookup}
\end{minipage}

\subsection{Which Requested Properties Survive Export?}
\begin{exhibit}
\begin{minipage}[t]{.322\linewidth}\vspace{0pt}
\includegraphics[width=\linewidth,height=100pt,keepaspectratio]{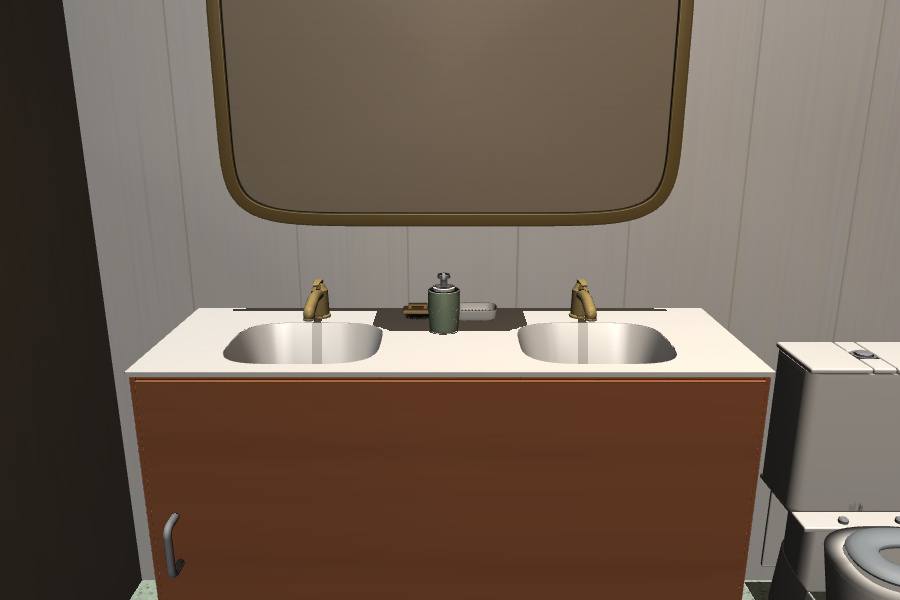}\par\smallskip
\raggedright\textbf{Washroom.} Both basin recesses measured 134\,mm deep. The taps had independent hinges, and the mirror and cherry finish met the brief (4/4 checks).
\end{minipage}\hfill
\begin{minipage}[t]{.322\linewidth}\vspace{0pt}
\includegraphics[width=\linewidth,height=100pt,keepaspectratio]{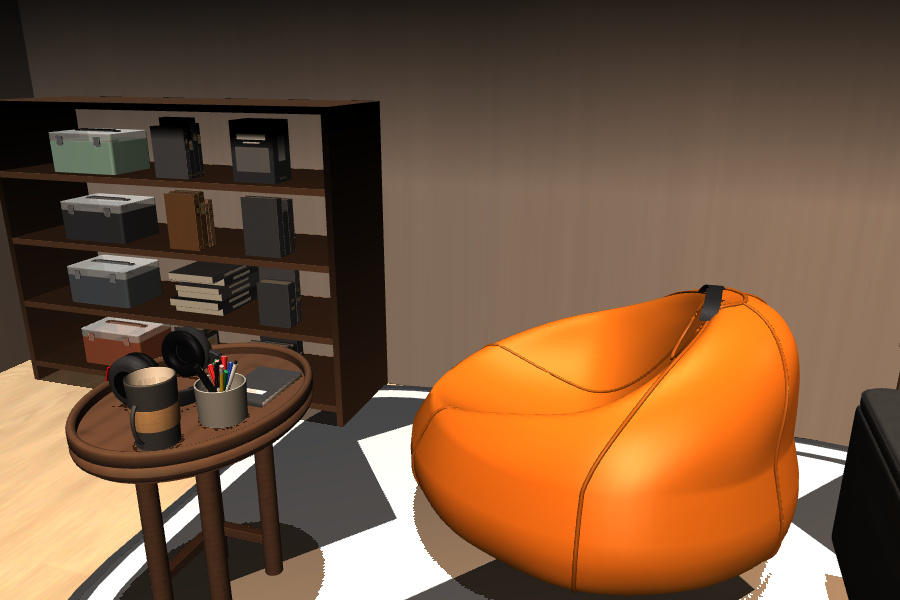}\par\smallskip
\raggedright\textbf{Listening room.} The chair lay 0.32\,m from the bookcase and kept the aisle open. Orange seams missed the requested charcoal piping (3/4 checks).
\end{minipage}\hfill
\begin{minipage}[t]{.322\linewidth}\vspace{0pt}
\centering\includegraphics[height=100pt,width=\linewidth,keepaspectratio]{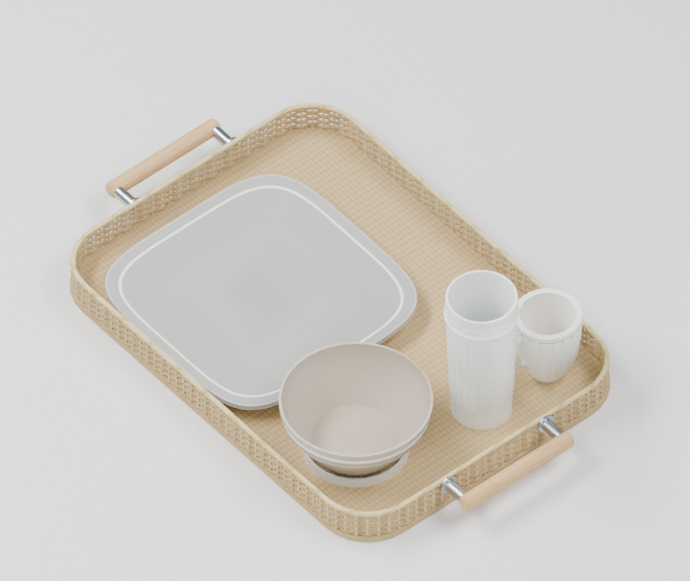}\par\smallskip
\raggedright\textbf{Breakfast tray.} The wicker tray holds four separate objects. During the final 500 steps of a 3\,s gravity test, each touched only the tray.
\end{minipage}
\excap{\textbf{Checking depth, clearance and support in the export.} The MuJoCo views show the first two room builds (Haiku~4.5, seed~29). Checks were fixed before generation.}{fig:s-local-builds}
\end{exhibit}

\clearpage
\subsection{Asset Families And Moving Parts}
Which features can vary across builds, and which parts must move together? Figure~\ref{fig:s-variants} varies one refrigerator program across seeds. Figure~\ref{fig:s-seat-replay} checks how the dishwasher door and racks move and what supports the autoclave trays.

\begin{exhibit}
\includegraphics[width=.88\linewidth]{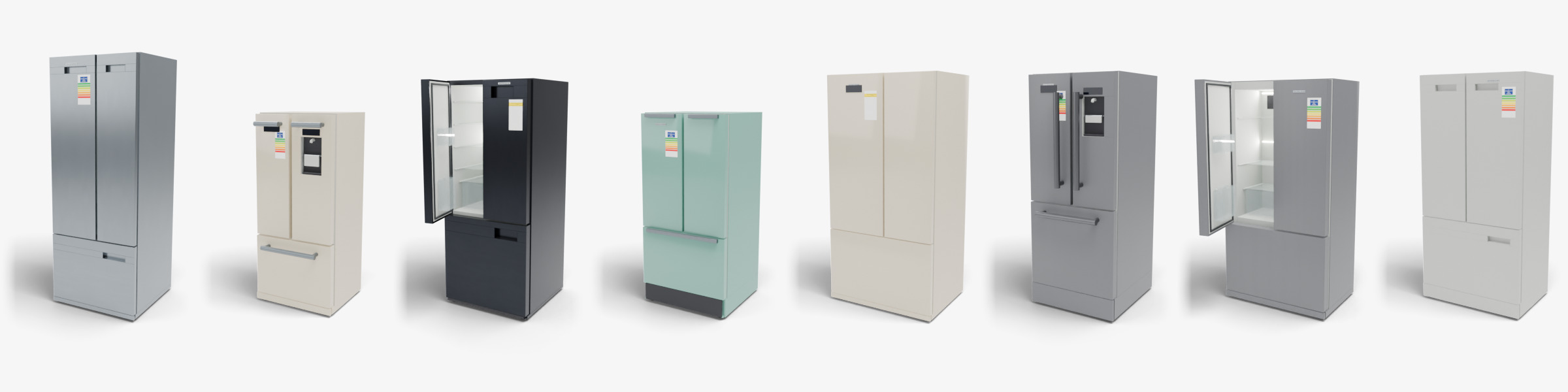}
\excap{\textbf{One refrigerator family, eight consecutive seeds.} At the same scale, the eight builds show differences in handles, finish, shelf spacing, crisper count and freezer height.}{fig:s-variants}
\end{exhibit}

\noindent Across \PTAKTemplates{} templates, default parameters and two random legal settings yielded \PartKitNBuilds{} assets. \PTAKBenchclean\,\% passed validation. In \PTAKBencharticfrac\,\% at least one build contained a moving joint. All 934 current templates exported at their default settings and 933 passed full native validation. The remaining turntable button travels 2.5\,mm, below the validator's 5\,mm motion threshold. Across 30 sampled categories, 38/60 dimensional endpoints passed at the requested value and 22 conflicted with another default.

\begin{exhibit}
\includegraphics[width=.96\linewidth]{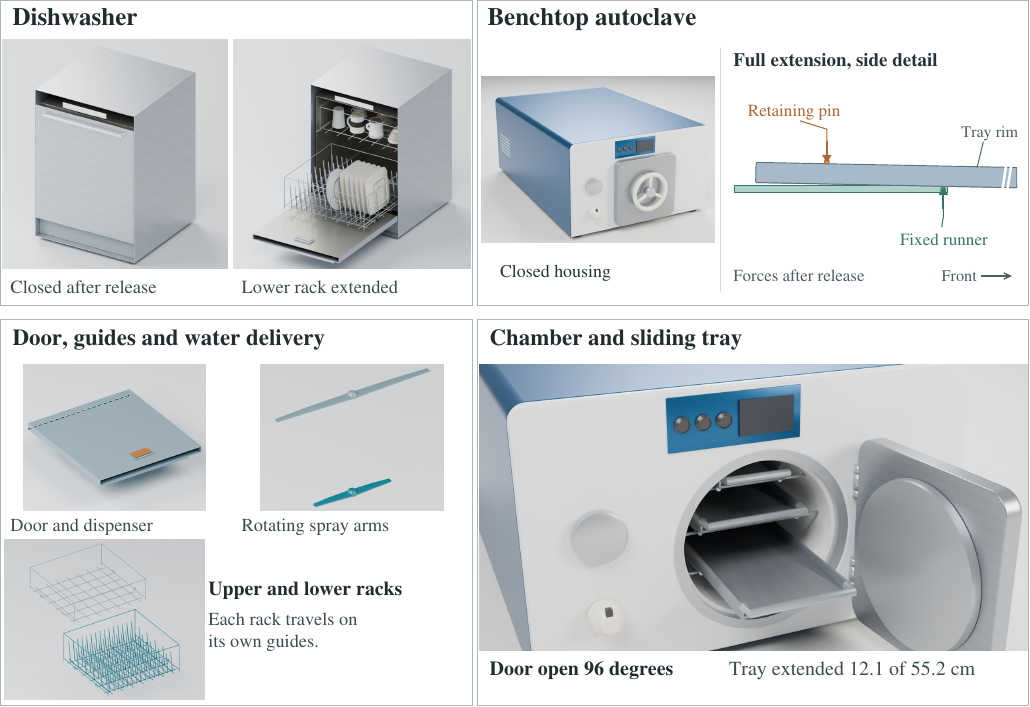}
\excap{\textbf{Articulated mechanisms and their internal supports.} The dishwasher door rotates $89.7^\circ$. Its lower rack extends 39.5\,cm and holds the released plate upright. The chamber view shows the tray 12.1\,cm into its 55.2\,cm travel. At full extension the front tends to tip down over the runner ends. Retaining pins press down on the rising rear rim. With their slide joints removed, all three trays contacted both runners after 1.5\,s under gravity from closed, half-open and fully extended starting positions.}{fig:s-seat-replay}
\end{exhibit}

\clearpage
\subsection*{Inside Five Articulated Assets}
To see which parts follow a moving joint, trace the connection to its parent. The typewriter's platen turns on a carriage that slides along the frame. On a football table, sliding or rotating one rod moves all its~players~together.
\begin{exhibit}
\includegraphics[width=\linewidth]{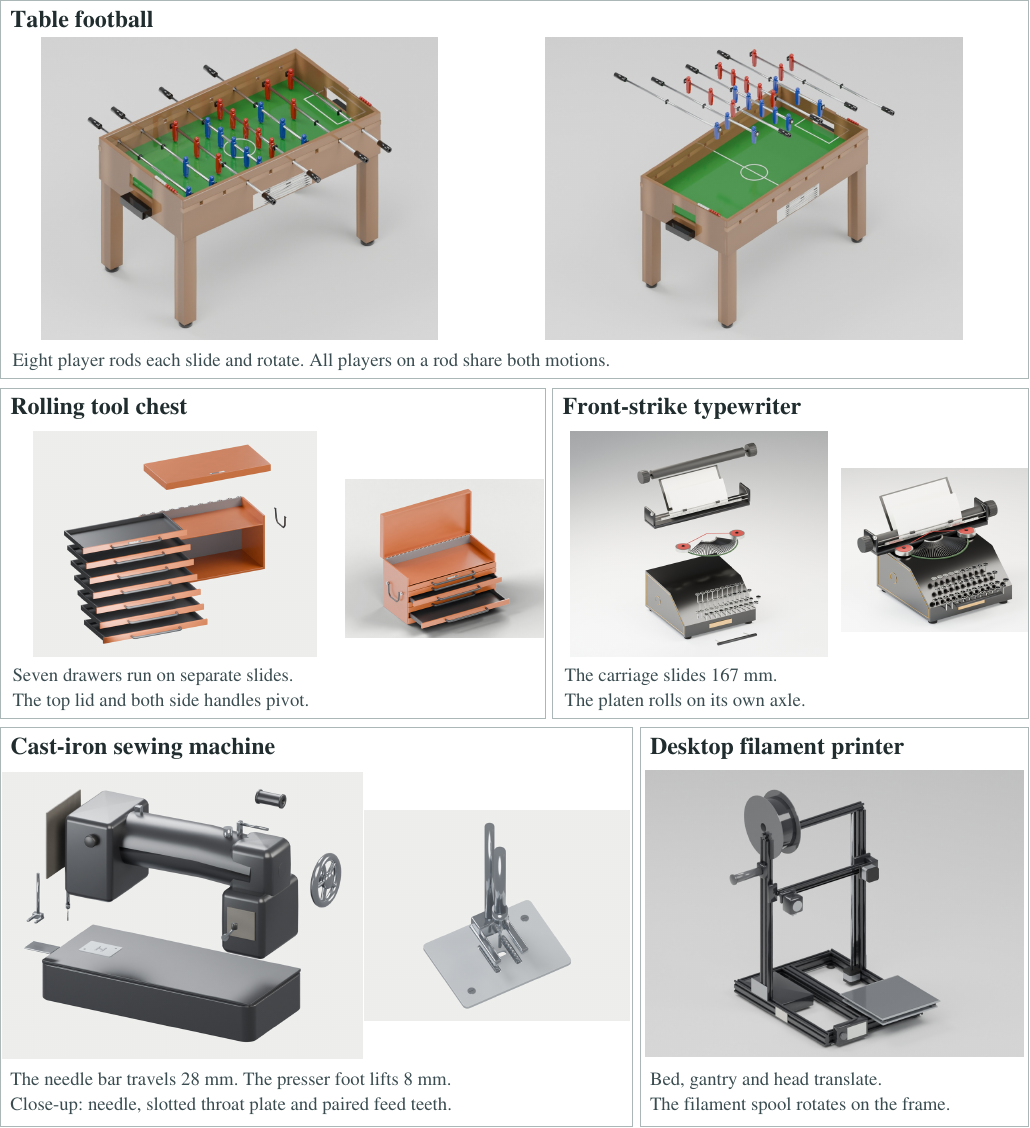}
\par\smallskip\small\raggedright\textbf{Figure~\ref{fig:s-seat-replay} (continued).} The assembled and exploded views share the native geometry. In the exploded diagrams, groups are separated for inspection. The travel distances are measured in the assembled MuJoCo models. On the typewriter, the four rows of keys belong to the frame. The space bar has its own slide.
\end{exhibit}

\clearpage
\section{Controlled Comparisons Of Authoring And Repair}\label{sec:s-contrib}\label{sec:s-harness}
What does the harness add for a fixed authoring model? Matched tasks isolate how the model assigns seats and what feedback it receives for a repair. A separate comparison measures the benefit of the full harness.

\subsection{Should The Author Assign Seats Or Write Coordinates?}
For a restaurant brief calling for two seats per table, Haiku~4.5 wrote eight positions or assigned each chair a table and slot. Both Claude Code sessions had the same table survey, Bash, compiler previews and five minutes.

\begin{exhibit}
\includegraphics[width=.83\linewidth]{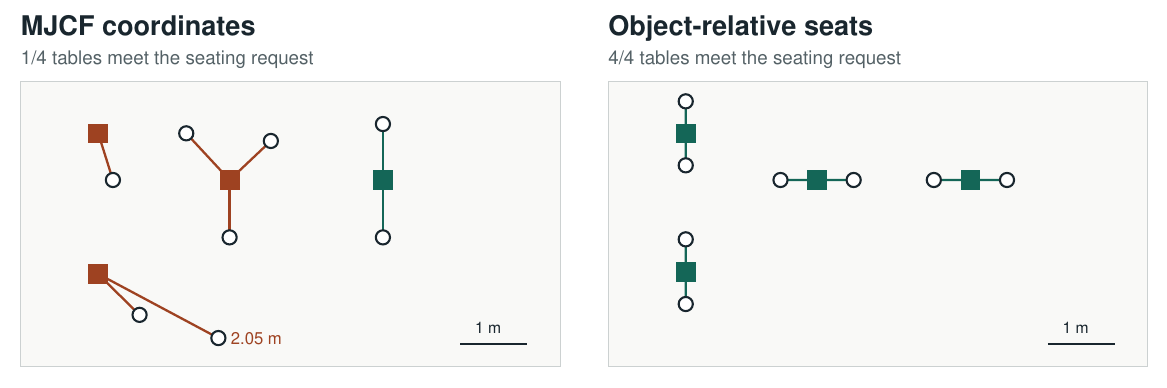}
\excap{\textbf{Which tables actually seat two?} Each circle is a chair, linked to its nearest table (square) in the MuJoCo export. Green marks a table with exactly two chairs within 1.0\,m of its center and at least 0.40\,m apart. Both plans use the same scale.}{fig:s-dining-control}
\end{exhibit}

\pairtext{\textbf{Writing coordinates.} An adapter converted eight world positions to room offsets. One table had three chairs, another one. A chair lay 2.05\,m from its nearest table. At timeout, after three previews, one of four tables passed.}
{\textbf{Assigning seats.} Naming a table and slot for each chair gave all four tables two seats. The furthest chair was 0.55\,m from its table. The session took 195\,s, used one preview and billed an auxiliary model.}

Both 265-object exports used identical table and chair meshes, passed the same checks and ran for 60 finite steps in MuJoCo.

\subsection{Does The Gap Survive When Furniture Changes Size?}
When a sofa narrows, should its side table follow the edge? From matched poses in three rooms, we narrowed one object by 0.60\,m and recompiled without the author. We measured the gap for a named relation, a fixed coordinate and a coordinate shifted by 0.30\,m.

\begin{exhibit}\small
\tabcap{\textbf{Change in surface gap after resizing.} The named relation preserved all three starting gaps to within 1\,mm. The original sofa--table gap measured 0.645\,m for an authored target of 0.18\,m.}{tab:s-gap}
\begin{tabular}{lrrr}\toprule
Adjacent objects & Object relation & Fixed coordinate & Compensated coordinate\\\midrule
Sofa and side table & $<$1\,mm & 0.300\,m & recovered\\
Bed and nightstand & $<$1\,mm & 0.599\,m & missed\\
Worktable and tool cabinet & $<$1\,mm & 0.300\,m & recovered\\\bottomrule
\end{tabular}
\end{exhibit}
When the author also had to center the first object and place its neighbor, both interfaces passed in two of three rooms. In the living room the first object missed the 0.20\,m center tolerance (offsets 0.350 and 0.671\,m). All six layouts ran in MuJoCo.

\paragraph{Keeping a prop on its support.} Qwen3.8-27B placed a spool, jar or headset on its host before and after an edit. Both interfaces provided final geometry, Bash and two 8,192-token replies in five minutes. Coordinates passed both contact checks in 2/3 rooms and named supports in 0/3. Showing the geometry files exactly as Bash read them gave 2/3 for both.

\paragraph{Keeping seats with their tables.} Qwen assigned 30 seats to 15 tables in five rooms with final geometry, Bash, one preview and five minutes. With 3,072 tokens per reply, relations produced four executable programs and 18 correct seats (one clean room), coordinates one program and 11 correct seats (no clean rooms). At 8,192 tokens, each produced four programs and three clean rooms. Median times were 102\,s for relations and 270\,s for coordinates. Two coordinate sessions timed out, one with a usable draft. We shifted tables and contents 20\,cm left or right, updated Bash geometry and replayed the programs. Relations retained 48/60 seats and coordinates 42/60. Each passed 6/10 seating checks. On the five shifts without new overlaps or boundary violations, both passed 3/5. Relations retained 37/37 seats and coordinates 27/37.

\clearpage
\subsection{Do Seats Stay With Their Tables After Compilation?}
The office requires one chair at each of four desks, the kitchen four at one table. Do chairs stay with their hosts when compilation moves furniture? We chose these rooms in advance from 28 specifications and edited only chair placements.

\begin{exhibit}
\includegraphics[width=.70\linewidth]{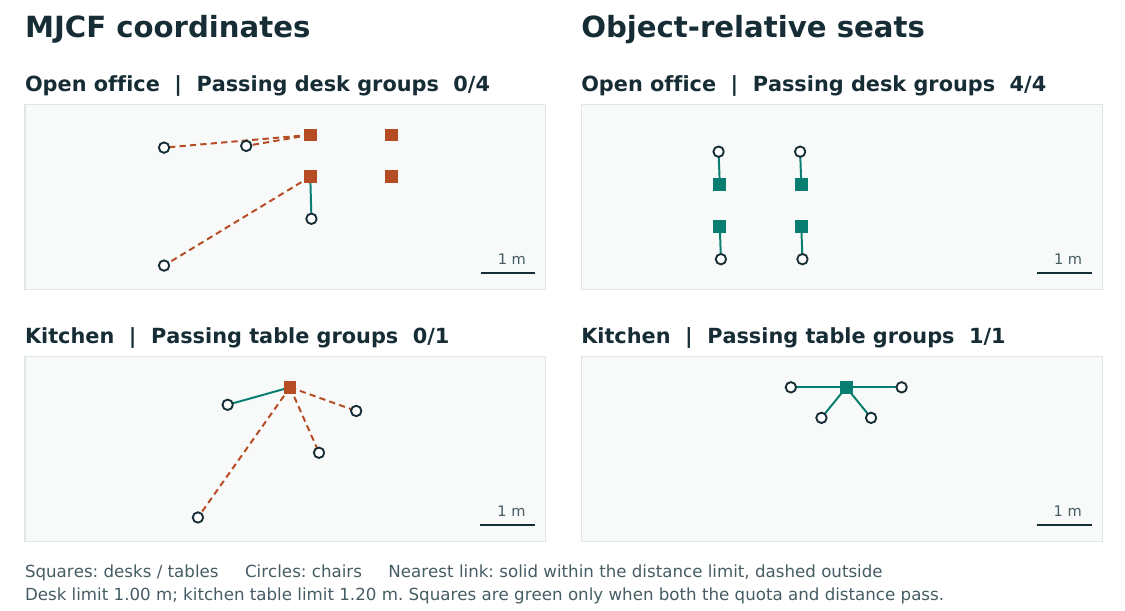}
\excap{\textbf{Seat assignments in the final MuJoCo layout.} Each row shares a scale. Before authoring, we required chairs within 1.00\,m of a desk or 1.20\,m of the 1.80\,m kitchen table center, with at least 0.40\,m between chairs.}{fig:s-multiroom-seats}
\end{exhibit}

\paragraph{Do chairs follow a desk that moves?} All four desks shifted 2.85\,m in the coordinate build. One chair remained in range. Named seats stayed 0.604\,m from their desks. In the kitchen, four table-relative chairs and one fixed-coordinate chair met the distance limit. Both exports retained a counter--towel collision. With Bash, a preview and five minutes, querying final poses recovered all nine groups across the three rooms. A 21.8\,cm kitchen overlap remained. Applying the named offsets to those worlds also passed 2/3 rooms. Building tables and seats together passed all three.

\begin{exhibit}\small
\tabcap{\textbf{Does a tested edit help repair a missed placement?} Qwen3.8-27B used Bash and Python on five seating and three support tasks, all feasible under both interfaces. Two revisions of each draft received the measured errors. One also received the affected placement row and a tested edit when available.}{tab:s-factorial-edits}
\setlength{\tabcolsep}{5pt}\begin{tabular}{@{}llrrrr@{}}
\toprule
Placement & Revision feedback & Initial & Final & Seating & Support \\
\midrule
Coordinates & Measured & 4/8 & 4/8 & 1/5 & 3/3 \\
Coordinates & Measured + row edits & 4/8 & 4/8 & 1/5 & 3/3 \\
Relations & Measured & 3/8 & 4/8 & 2/5 & 2/3 \\
Relations & Measured + row edits & 3/8 & 3/8 & 1/5 & 2/3 \\
\bottomrule
\end{tabular}

\end{exhibit}

\paragraph{Which revisions helped?} A strict parser rejected a repeated command to keep a passing draft. Accepting such commands yielded 5/8 in all four conditions. Qwen returned 45/48 calls. Three timeouts counted as failures, including one coordinate draft whose two final programs passed on replay. We replayed every executable submission in MuJoCo. A checked edit improved 3/16 drafts and solved one task, which diagnosis alone also solved.

\paragraph{Can the author arrange a complete inventory?} Each room had two stations, six meshes and the same shell across interfaces. Qwen returned all 16 drafts and revisions. Coordinate Python passed the florist. Relations passed the reading room and recording studio.

\paragraph{Does the right pose hold the right object?} Both authors had the same catalogue, 13 prebuilt asset types and one revision after preview. Each exported 3/4 rooms. Relations and coordinates met 7/12 and 9/12 layout requests, or 4/12 and 3/12 when exact asset identity was required. A flat desk and navigation compass passed placement checks for drafting equipment. Only the animation worktable qualified for the edit test. Both puppets followed both 75\,cm table shifts under named support. Coordinates kept 2/4 contacts and no relative poses.

\clearpage
\subsection{What Does The Harness Contribute With The Author Fixed?}
Haiku~4.5 built the same seven households in Claude Code (Bash, numerical libraries, MuJoCo, renderer) and in \sys{} (scene compiler, \kit{}). Tables~\ref{tab:s-haiku} and~\ref{tab:basemodel} vary the harness and the author in turn.

\begin{exhibit}\small
\begin{minipage}[t]{.475\linewidth}\vspace{0pt}\begin{center}
\small
\begin{tabular}{@{}lrrr@{}}
\toprule
 & \multicolumn{2}{c}{Overall quality} & Adherence \\
\cmidrule(lr){2-3}
Room prompt & Sonnet & GPT & Sonnet \\
\midrule
Bathroom & +3.19 & +4.25 & +3.25 \\
Bedroom & +4.00 & +4.38 & +3.50 \\
Dining room & +4.38 & +4.75 & +4.75 \\
Home office & +3.44 & +4.13 & +3.00 \\
Children's room & +3.81 & +4.13 & +3.25 \\
Living room & +5.25 & +4.25 & +5.75 \\
Studio apartment & +3.31 & +4.75 & +3.25 \\
\bottomrule
\end{tabular}
\end{center}

\end{minipage}\hfill
\begin{minipage}[t]{.47\linewidth}\vspace{0pt}\raggedright
\textbf{Seven paired comparisons.} Each entry subtracts the mean of two direct builds from one \sys{} build of the same prompt. Both harnesses finished all seven. The direct agent ran at maximum effort and could write checks. It used 400 Bash calls and 84 renderer calls across 14 builds, with no asset or scene libraries, downloads or evaluation checker. Sonnet rated Claude Code and \sys{} at \HXCCHaikuJudge{} and \HXSPHaikuFourJudgeMtwo{}, and GPT at \HXCCHaikuGpt{} and \BMAHaikuFourGptJudge{}. The better direct build per prompt averaged 3.75 and 3.96.
\end{minipage}
\tabcap{\textbf{Two authoring harnesses with Haiku 4.5 fixed.} Overall averages realism, functionality, adherence and richness (1--10). The third column reports adherence alone.}{tab:s-haiku}
\end{exhibit}

\begin{exhibit}\small
\tabcap{\textbf{Changing the author while holding the harness fixed.} All five completed seven households with Haiku~4.5 selecting assets. On the same Haiku scenes, Sonnet's first ratings average 7.36 here and two ratings per scene average 7.27 in Table~\ref{tab:s-haiku}. Costs include compute (p.~\pageref{sec:s-runs}).}{tab:basemodel}
\begin{tabular}{lrrrrr}\toprule
Author & Minutes (median) & USD/scene & Sonnet overall & GPT overall & Sonnet adherence\\\midrule
Haiku 4.5 & 4.2 & 0.164 & 7.36 & 7.89 & 8.43\\
Haiku 5.5 & 4.7 & 0.109 & 6.89 & 7.89 & 8.00\\
GPT-6 Luna & 4.4 & 0.098 & 7.00 & 7.86 & 7.71\\
Qwen3.8-27B & 5.5 & 0.116 & 7.11 & 7.96 & 7.86\\
Sonnet 5.5 & 4.5 & 0.267 & 7.29 & 8.18 & 8.43\\\bottomrule
\end{tabular}\par
\end{exhibit}

\begin{exhibit}\small
\tabcap{\textbf{How much does a repair pass change each pipeline's draft?} Within each half, compare Haiku before and after repair (\RVTwoN{} scene types, seed~1). Quality averages four ratings. Defects count collisions, wall or room violations, floating or unstable objects, and blocked doors.}{tab:thesis}
\begin{tabular}{lllrr|lllrr}\toprule
Draft & Loop & Author & Quality & Defects & Draft & Loop & Author & Quality & Defects\\\midrule
Poses & None & Haiku & \RVTwoCnJudge & \RVTwoCnDef & Relations & None & Haiku & \RVTwoRnJudge & \RVTwoRnDef\\
Poses & Render & Haiku & \RVTwoClJudge & \RVTwoClDef & Relations & Compiler & Haiku & \RVTwoRlJudge & \RVTwoRlDef\\
Poses & Render & Sonnet & \RVTwoCsJudge & \RVTwoCsDef & Relations & Compiler & Sonnet & \RVTwoRsJudge & \RVTwoRsDef\\
 & & & & & Relations & Compiler & Opus & \RVTwoRoJudge & \RVTwoRoDef\\\bottomrule
\end{tabular}
\end{exhibit}

Both pipelines share an exporter. Coordinate drafts omit the floor plan, recipes, compiler and gate. The relation loop also extends drafts. Across 30 separate prompt--seed pairs, render repair changed quality from 5.57 to 5.43 and defects from 6.43 to 6.13. Compiler repair changed quality from 6.59 to 6.64 and defects from 0.37 to 0.40 (three decreases, 22 ties, five increases, $p=.727$).

\paragraph{How much do room recipes contribute?} Holding rules, compiler and assets fixed, all 14 plans built with and without recipes. Adherence averaged 8.04 and 8.00, with zero and one defect. Authored modules gained \BAJudgeLRMean{} points over rule expansion. All build-time models together gained \BAJudgeFRzMean{} over the model-free build.

\paragraph{Matched frontier author.} With GPT-5.6-Sol authoring, all seven \sys{} rooms exported. Sonnet scored \sys{}/SceneSmith 6.43/6.43 on realism, 6.29/6.57 on function, 7.29/8.14 on adherence and 6.43/6.43 on richness (two wins, one tie and four losses overall, $p=.688$).

\paragraph{Changing the floor solver.} Holodeck DFS treated the same 2,423 relations as soft constraints at matched tolerances. All 107 rooms yielded placements. DFS stopped early in seven on an unplaceable object.

\paragraph{Household reproducibility.} In a separate generation, each judge gave \sys{} two wins and five ties ($+0.29$, $p=.50$). Two of seven builds stopped before final QA and 2/345 objects penetrated. With revised floor support, seven uninterrupted programs yielded 0/325 penetrations. Adherence for \sys{}/SceneSmith was 7.71/8.00 (Sonnet) and 8.86/9.00 (GPT). One toy's eye material differed.

\clearpage
\subsection{Which Information Helps A Repair?}
Which edit will let an object fit or a drawer open? Figure~\ref{fig:s-records-detail} follows two line-specific diagnostics from the proposed change to a physical check in the exported room.

\begin{exhibit}
\begingroup
\setlength{\tabcolsep}{0pt}
\begin{tabular*}{.96\linewidth}{@{\extracolsep{\fill}}ccc@{}}
\makebox[.305\linewidth]{\small\bfseries Original room} &
\makebox[.305\linewidth]{\small\bfseries Recompiled room} &
\makebox[.305\linewidth]{\small\bfseries Recompiled detail in MuJoCo}\\
\end{tabular*}\\[1.5pt]
\includegraphics[width=.96\linewidth]{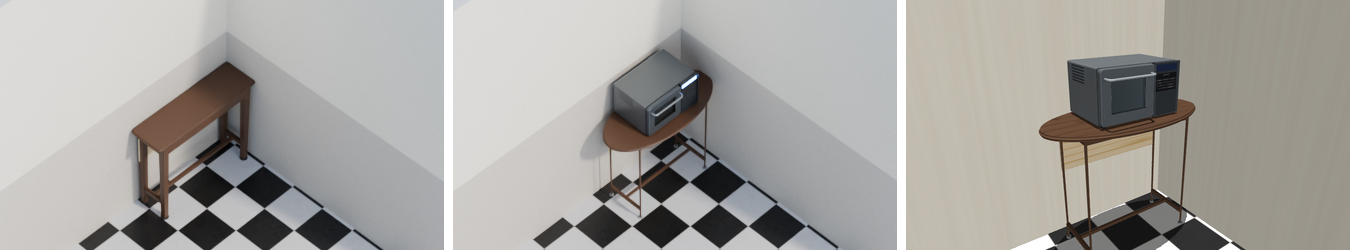}\\[-1pt]
{\small\textbf{Microwave.} The console depth increases from 30 to 50 cm. The same 40 cm-deep appliance now fits.}\\[3pt]
\includegraphics[width=.96\linewidth]{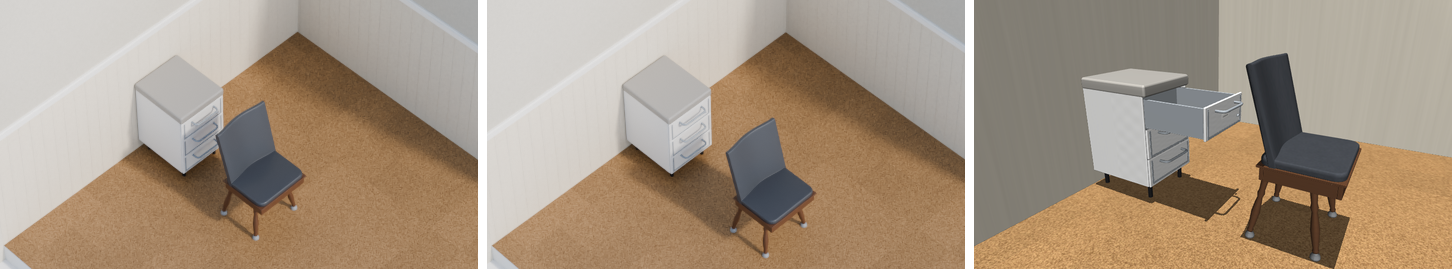}\\[-1pt]
{\small\textbf{Drawers.} Moving the chair increases the gap between the exported footprints from 28 to 50 cm.}
\endgroup
\excap{\textbf{What a source edit changes in the exported room.} Both diagnostics locate a placement on line~8. Deepening the hall console on line~5 lets it carry the microwave's full weight (138\,N after two seconds). Moving the office chair on line~8 lets all three drawers clear it through their 37.4\,cm strokes, up from one of three. We swept each drawer separately in steps of at most 0.5\,mm. At right, the upper drawer is fully extended.}{fig:s-records-detail}
\end{exhibit}

\paragraph{Which reported conflicts cleared?} Of \VFixExec{} executable edits, \VFixApplied{} ran across 60 rooms. They changed 172 asset parameters and 95 placements and added 22 lights and three relations. \VFixResolved{} findings cleared, \VFixClean{} without a new error or nearby loss. The target appeared in both exports for 258 cleared findings and in neither for 15.

\paragraph{Did the original relation survive?} Of 92 placement edits that cleared a finding, 86 rewrote a relation. Eighteen satisfied clauses then failed, one remained satisfied and 48 failed in both exports. Geometry did not resolve 19 slot or shelf assignments. Two baskets requested 10\,cm apart measured 12\,cm apart before editing and 4.24\,m afterward (2\,cm tolerance). Each room combined all its edits.

\begin{exhibit}\small
\tabcap{\textbf{What information helps a one-call repair?} All three conditions received the same source, geometry and budget. The second adds the diagnostic's location and the third also supplies its proposed edit. Haiku~4.5 authored the first three blocks.}{tab:s-feedback-levels}
\begin{minipage}[c]{.62\linewidth}\centering
\setlength{\tabcolsep}{3pt}
\begin{tabular}{@{}lrrr@{}}\toprule
Endpoint & Diagnosis & + Location & + Edit\\\midrule
All three on target support, no hard errors & 1/3 & 1/3 & 0/3\\
Requested support links retained & 5/9 & 4/9 & 4/9\\\midrule
Relation met with both objects & 3/4 & 2/4 & 3/4\\
Relation met regardless of object loss & 4/4 & 3/4 & 4/4\\\midrule
Export without the source prompt & 0/6 & --- & 3/6\\
Export with the source prompt & 3/6 & --- & 6/6\\\midrule
Haiku~4.5, fresh calls & 4/6 & 4/6 & 6/6\\
Qwen3.8-27B, thinking off & 2/6 & 2/6 & 4/6\\\bottomrule
\end{tabular}
\end{minipage}\hfill
\begin{minipage}[c]{.353\linewidth}\raggedright
\textbf{Six-layout test.} Success requires both objects, export agreement within 1\,mm, anchor drift within 5\,cm, the relation after 2\,s and no hard error. Each ordering ran once. Four layouts offered tested edits.\par\smallskip
With full reports, Haiku gained two layouts ($p=.50$). Qwen gained three and lost one ($p=.625$). Counting duplicate JSON answers once gave Qwen 2/6, 2/6 and 6/6. With default reasoning, 7/18 requests returned, all passing.
\end{minipage}
\end{exhibit}

\paragraph{Can a repair preserve the requested relation?} Four workstations required a clear 12\,cm service zone while keeping two objects in their original relation. Both selectors saw two compiled candidates per scene. Taking the first to clear the zone solved 2/4 tasks and accepted two invalid layouts. Rechecking the relation solved 2/4 and rejected both invalid layouts. It moved a packing cart with its table and declined a feasible textile layout whose facing direction it could not verify.

\clearpage
\section{Benchmark Protocols And Prompt Fidelity}\label{sec:s-compare}
What does it cost to build a room that matches its brief? We measure time and cost per build, judge appearance from matched views, and check requested objects and spatial relations in the exports.

\subsection{Evaluated Systems And Completion}\label{sec:s-baselines}
On ten household requests (seed~1), all ten \sys{} scenes loaded in MuJoCo and seven requests also had a SceneSmith export eligible for scoring. Across all ten requests, recorded model fees totaled \$1.67 for \sys{} and \$89.32 for 22 SceneSmith attempts including retries. The ten \sys{} runs took 1.28 summed process-hours. Nineteen timed SceneSmith attempts accounted for 50.53 hours.

\begin{exhibit}\small
\tabcap{\textbf{Seven household pairs.} Each cell gives \sys{}/SceneSmith on a ten-point scale. Overall quality averages four criteria on the shared-server exports. Adherence uses independently generated rooms.}{tab:household-outcomes}
\renewcommand{\arraystretch}{.92}\begin{tabular}{@{}lrrr@{}}\toprule
Room & Overall quality (Sonnet) & Adherence (Sonnet) & Adherence (GPT)\\\midrule
Bathroom & \PTPABathroomSoneTVJudge{}/\PTPABathroomSoneSSJudge{} & 8/8 & 9/9\\
Bedroom & \PTPABedroomSoneTVJudge{}/\PTPABedroomSoneSSJudge{} & 8/8 & 9/9\\
Dining room & \PTPADiningRoomSoneTVJudge{}/\PTPADiningRoomSoneSSJudge{} & 8/8 & 9/9\\
Home office & \PTPAHomeOfficeSoneTVJudge{}/\PTPAHomeOfficeSoneSSJudge{} & 7/8 & 9/9\\
Children's room & \PTPAKidsRoomSoneTVJudge{}/\PTPAKidsRoomSoneSSJudge{} & 8/8 & 8/9\\
Living room & \PTPALivingRoomSoneTVJudge{}/\PTPALivingRoomSoneSSJudge{} & 8/7 & 9/9\\
Studio apartment & \PTPAStudioApartmentSoneTVJudge{}/\PTPAStudioApartmentSoneSSJudge{} & 8/8 & 9/9\\
\bottomrule\end{tabular}
\par\smallskip\raggedright\footnotesize
The first kitchen generation failed. External interruptions ended the three-bedroom apartment and hotel-suite attempts. A later kitchen export fell outside the first-outcome rule.
\end{exhibit}

\pairtext{\textbf{Baseline settings.} SceneSmith used Z-Image-Turbo and TRELLIS. Infinigen used its quick-start solver with imported convex hulls and density. EmbodiedGen V2 exported static assets. SAGE used eight A100s and received no Isaac Sim feedback. SceneSmith, EmbodiedGen and Holodeck used GPT-5.6-Sol.}
{\textbf{Holodeck.} Default retrieval completed \HDN{}/\HDAttempted{} requests in a median \HDWallmedmin{} minutes, with mean model fees of \$\HDUsd{}. The four-criterion mean was \HDJudge{} and Sonnet prompt match was \HDJudgeAdh{}. On average, \HDColl{}\% of objects penetrated by over 1\,cm. All five exports had zero openable objects and zero joints.}

\paragraph{Full-prompt evaluation.} A lightweight model authored each household from an empty workspace. Both judges scored all fourteen anonymous eight-view sheets independently, in randomized order. SAGE was scored separately. All seven \sys{} rooms passed native QA. Sonnet's paired adherence difference was $0.00$ (95\% paired bootstrap interval $[-0.43,0.43]$) and GPT's was $-0.14$ ($[-0.43,0.00]$).

\subsection{Compute, Lighting And Physical Checks}\label{sec:s-runs}
Model fees and compute both contribute to the cost of scaling generation (Table~\ref{tab:cost-parts}). Table~\mref{tab:main} uses \$1.75/0.175/14 per million uncached input, cached input and output tokens for GPT-5.6-Sol across systems. The serial coding-agent comparison uses maximum effort, all seven sessions, and \$4/0.20/20 for the recorded Codex GPT-6.1-Sol Fast tier (\href{https://help.openai.com/en/articles/20001415-chatgpt-rate-card-enterprise-token-based-pricing}{OpenAI rate card}).

\begin{exhibit}\small
\tabcap{\textbf{Compute from the main-set runs.} Means over fully metered runs. CPU costs \$0.05 per core-hour and GPU \$3 per GPU-hour. SceneSmith's bedroom lacked a CPU sample. Holodeck's time excludes downloads and its fees cover only~model~calls.}{tab:cost-parts}
\renewcommand{\arraystretch}{.92}\begin{tabular}{lrrrrr}\toprule
System & Metered scenes & LLM (USD) & CPU core-hours & GPU hours & Total (USD)\\\midrule
\sys{} & \EVCostNTV & \EVCostLLMTV & \EVCostCPUTV & \EVCostGPUTV & \EVCostTotalTV\\
SceneSmith & \EVCostNSS & \EVCostLLMSS & \EVCostCPUSS & \EVCostGPUSS & \EVCostTotalSS\\
Infinigen & \EVCostNIG & \EVCostLLMIG & \EVCostCPUIG & \EVCostGPUIG & \EVCostTotalIG\\
EmbodiedGen V2 & \EVCostNEG & \EVCostLLMEG & \EVCostCPUEG & \EVCostGPUEG & \EVCostTotalEG\\\bottomrule
\end{tabular}
\end{exhibit}

\paragraph{Matched lighting.}\label{sec:s-light}
To check whether lighting affects the comparison, we verified transforms and lights in \LCRebuilt{} reconstructed worlds and used the baseline rig for blinded scoring with SceneSmith. Sonnet gave \LCPrimSonA{}/\LCPrimSonB{} (paired difference \LCPrimSonDiff{}, 95\% CI [\LCPrimSonLo, \LCPrimSonHi], $p=\LCPrimSonP$). GPT gave \LCPrimGptA{}/\LCPrimGptB{} ($p=\LCPrimGptP$).

\paragraph{Physical measures.} Unstable objects move over 5\,cm or tilt over $10^\circ$ in 2\,s under gravity. Strict rest includes drawer and shelf contents and allows 1\,cm drift, $5^\circ$ tilt and 1\,mm creep in 5\,s. A clean opening reaches 95\% travel without new disallowed contact. Section~\ref{sec:s-robots} tests whether a robot can use the grasp sites.

Among the detailed-room exports, out-of-bounds and penetrating objects accounted for 0.03\% and 0.57\% for \sys{} versus 1.45\% and 1.72\% for SceneSmith (paired 95\% intervals $[-3.83,-0.10]$ and $[-3.87,0.68]$ percentage points).

\clearpage
\subsection{Visual Adherence In 28 Paired Rooms}\label{sec:s-released-rooms}
Can a viewer recognize the requested counts, finishes and motifs in the furnished room? After excluding 55 requests used elsewhere, we sampled 30 of 124 eligible specifications across groups. Haiku~4.5 built all 30 at seed~1. Two SceneSmith store conversions failed, leaving 28 pairs for scoring from five anonymous views per room.

\begin{exhibit}
\begingroup\setlength{\tabcolsep}{2pt}
\begin{tabular}{@{}ccp{.323\linewidth}@{}}
\textbf{\sys{}} & \textbf{SceneSmith} & \\
\raisebox{-.45\height}{\includegraphics[width=.317\linewidth]{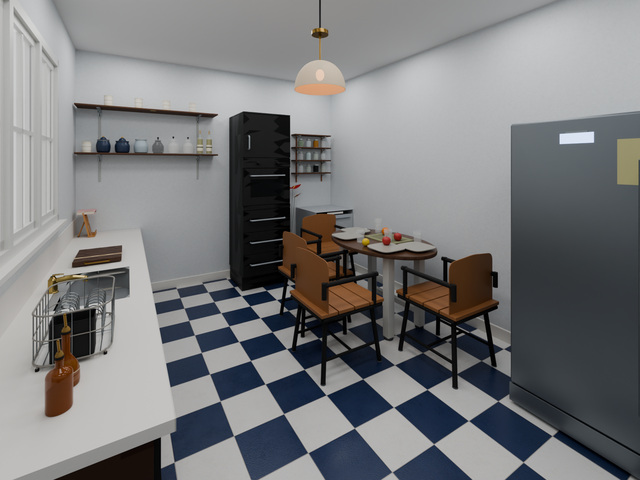}}&
\raisebox{-.45\height}{\includegraphics[width=.317\linewidth]{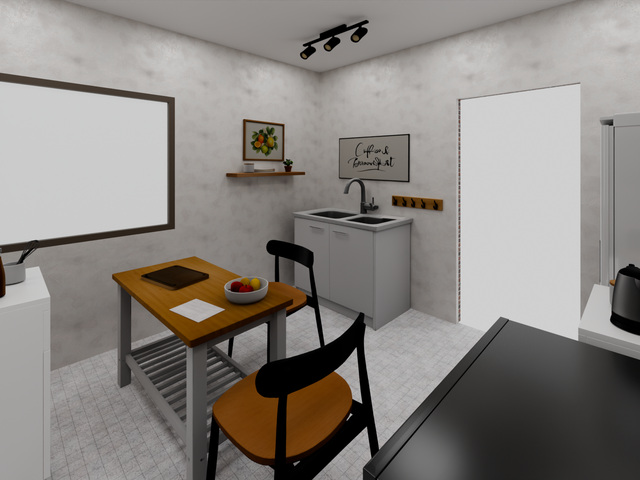}}&
\raisebox{-.45\height}{\parbox{\linewidth}{\raggedright\textbf{Wall-mounted spice rack.} The prompt requests at least ten jars. The exported rack holds twelve named jars. The category matcher recognizes none as spice jars.\par\smallskip\includegraphics[height=47pt]{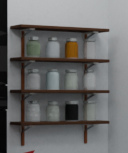}}}\\[4pt]
\end{tabular}\endgroup
\smallskip

\begin{minipage}[c]{.68\linewidth}
\includegraphics[width=\linewidth]{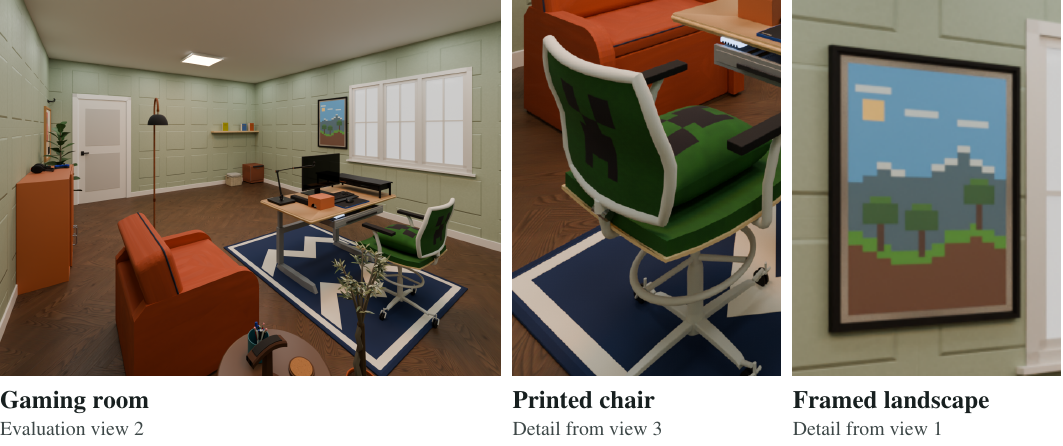}
\end{minipage}\hfill
\begin{minipage}[c]{.295\linewidth}\raggedright
\textbf{Themed gaming room.} The prompt asks for a green gaming chair with a pixelated face and a poster of a block landscape. Insets crop two of the five judged views.
\end{minipage}
\excap{\textbf{Appearance requirements at two scales.} The kitchen uses the 28-room evaluation export. The gaming-room close-ups show the requested pixelated face and block landscape. In a separate appearance control with the same five views, GPT and Sonnet rated this room 8 and 7 for adherence and the paired SceneSmith room 10 and 7.}{fig:s-released-rooms}
\end{exhibit}

\begin{exhibit}\small
\tabcap{\textbf{Visual ratings under matched cameras, lighting and prompts.} Each judge scored five views per room for each system on all 28 prompts (1--10).}{tab:s-released-rooms}
\setlength{\tabcolsep}{9pt}\begin{tabular}{@{}lrr@{\hspace{18pt}}rr@{}}\toprule
 & \multicolumn{2}{c}{GPT-6.1-Sol} & \multicolumn{2}{c}{Sonnet 5.5}\\
\cmidrule(lr){2-3}\cmidrule(lr){4-5}
Criterion & \sys{} & SceneSmith & \sys{} & SceneSmith\\\midrule
Prompt adherence & 7.29 & 7.89 & 5.54 & 6.07\\
Realism & 7.68 & 7.07 & 5.64 & 5.79\\
Functionality & 7.46 & 7.43 & 5.71 & 6.07\\
Richness & 7.86 & 7.32 & 5.93 & 5.86\\
Mean of four & 7.57 & 7.43 & 5.71 & 5.95\\
\bottomrule\end{tabular}
\end{exhibit}

\paragraph{Paired adherence.} Against SceneSmith, the mean GPT/Sonnet differences were $-0.61/-0.54$ (95\% paired bootstrap intervals $[-1.39,0.25]$ and $[-0.96,-0.11]$). On the same 28 SceneSmith image sheets, repeat GPT ratings were identical in 18 cases and within one point in all 28 (mean absolute change 0.36).

\paragraph{Appearance requirements.} On eleven appearance-specific prompts, GPT rated \sys{}/SceneSmith 7.82/8.55 and Sonnet 6.09/6.73. Both preferred SceneSmith on 4 prompts. Across all 28 rooms, visual adherence and geometric compliance differences had Spearman correlations of $0.19$ (95\% interval $[-0.18,0.51]$) and $0.12$ ($[-0.23,0.44]$), respectively.

An AI assistant coded all 56 judge comments under fixed, overlapping categories. At least one judge questioned a count in nine rooms, a spatial relation in 13 and an appearance attribute in ten. In 22 rooms a judge explicitly found a requirement hard to verify from the views. For example, neither recognized the garage tire stack, although it was present in the export.

\clearpage
\subsection{Geometric Requirements And Visible Appearance}\label{sec:s-develop-pairs}
Room views can hide a requested finish. In the playroom (main Fig.~\mref{fig:public-prompt-pair}), seats partly cover the rug, and the judges disagreed about its logo. We examine individual assets in isolation, then use the full exports to test counts, placement and support.

\begin{exhibit}
\includegraphics[width=.79\linewidth]{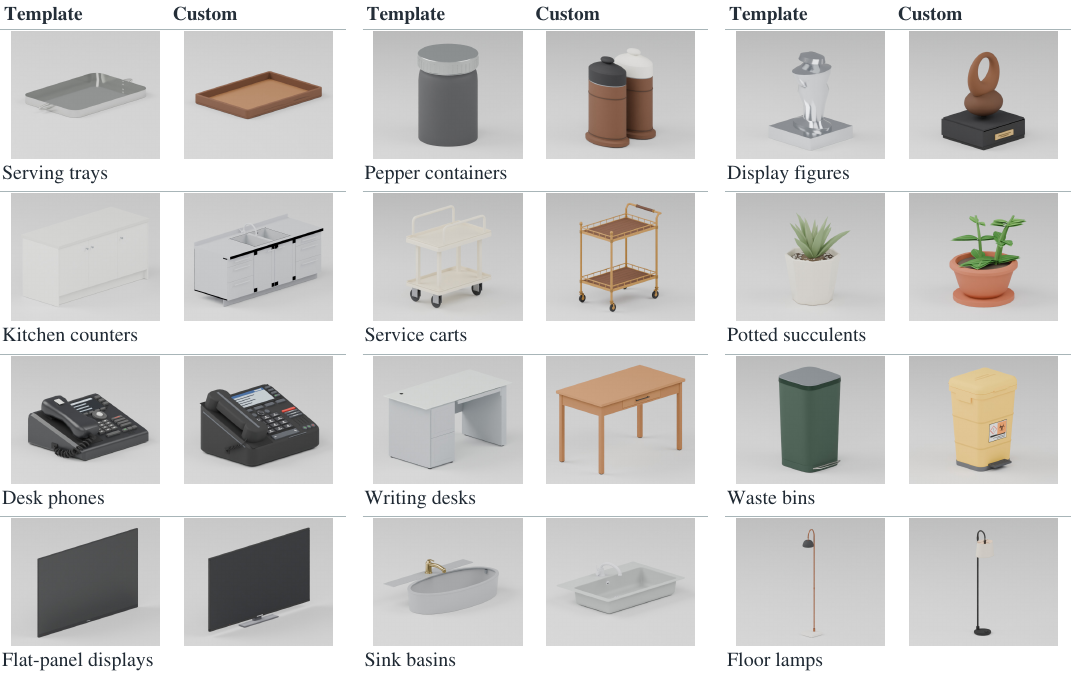}
\excap{\textbf{Template and custom assets as they appear in the assembled rooms.} Each pair shares a category and similar requested dimensions. For the trays, one brief requested polished brass with a geometric border and the other wicker with wood handles. Both have the requested silhouette, but the surfaces miss those details. The panels retain the exported meshes, vertex colors and materials. Judges saw two views of each object.}{fig:s-dev-pairs}
\end{exhibit}

\paragraph{How well does each object match its description?} From 28 room exports, a fixed hash selected 12 categories. Each pair consists of a template and a custom asset with similar descriptions and dimensions (within a factor of 1.7 per axis). The hash randomized display order. Judges scored each object against its own request.

\begin{exhibit}\small
\tabcap{\textbf{Blind ratings of 24 objects from 12 categories.} Each score is out of ten. W/T/L counts wins, ties and losses for the template asset against the paired custom asset.}{tab:s-asset-appearance}
\setlength{\tabcolsep}{4pt}
\begin{tabular}{lrrcrrc}\toprule
&\multicolumn{3}{c}{Match to description}&\multicolumn{3}{c}{Visual realism}\\
Judge&Template&Custom&W/T/L&Template&Custom&W/T/L\\\midrule
GPT-6.1-Sol&5.58&4.58&7/2/3&6.67&6.58&3/5/4\\
Claude Opus 4.6&4.67&4.08&6/3/3&5.75&5.42&6/3/3\\\bottomrule
\end{tabular}
\end{exhibit}

\paragraph{Was the object missing or misplaced?} Testing a relation requires enough objects of the requested kinds in an export. Of 58 object-to-object requests, 39 were testable in \sys{} and 26 in SceneSmith, with 20 in common. On those 20, \sys{} led by 15 percentage points (room-bootstrap 95\% interval 0--33).

\noindent\begin{minipage}[t]{.51\linewidth}\vspace{0pt}\small
\centering\begin{tabular}{@{}lrr@{}}\toprule
Relations satisfied & \sys{} & SceneSmith\\\midrule
Object to object, all requests & 29/58 & 19/58\\
Object to object, testable in both & 18/20 & 15/20\\
Object to room, testable in both & 18/25 & 25/25\\\bottomrule
\end{tabular}
\end{minipage}\hfill\begin{minipage}[t]{.47\linewidth}\vspace{0pt}\small\raggedright
\textbf{Which part of the wall matters?} Six differences involved mounting. At the wall centerline, \sys{} passed 0/9 and SceneSmith 6/9. Within 10\,mm of the interior face, they passed 8/9 and 6/9, including all six jointly testable mounts. A floor-supported shelf also passed this distance check.
\end{minipage}

\paragraph{Geometric requirements across 28 rooms.} All fixed programs used empty caches and the same 313 custom asset cards. We checked exported categories, extents and support labels. All 28 MuJoCo rollouts stayed finite for two seconds. The mean fraction satisfied per room was 0.642 for \sys{} and 0.615 for SceneSmith (difference $+0.027$, 95\% bootstrap interval $[-0.072,0.131]$, signed-rank $p=.679$).

\clearpage
\subsection{Worktable Access And Shelf Assignments}\label{sec:s-replay-gallery}
Qwen's glazing studio calls for a mug and a bowl on separate worktables. We check the vessels at their assigned tables and whether a 60\,cm footprint fits the routes from the entrance. The export uses updated asset selection and materials with the original seed and recorded model responses.

\begin{exhibit}
\begin{minipage}[c]{.38\linewidth}\centering
\includegraphics[width=\linewidth]{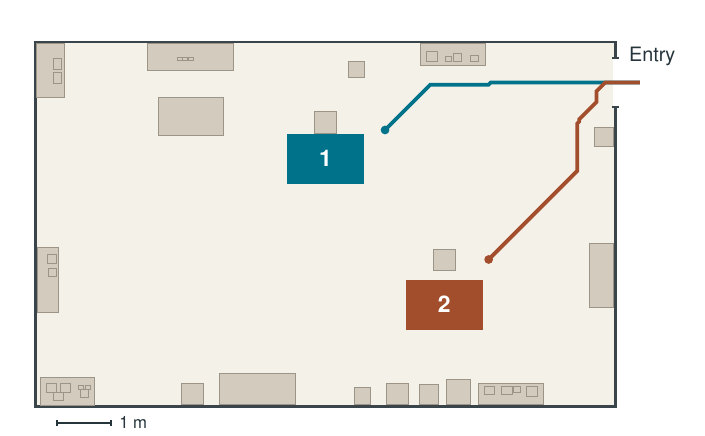}
\end{minipage}\hfill
\begin{minipage}[c]{.288\linewidth}\includegraphics[width=\linewidth]{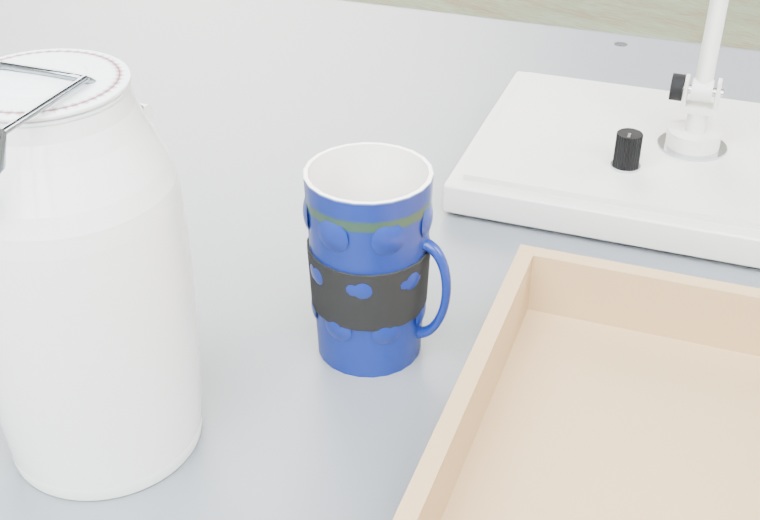}\end{minipage}\hfill
\begin{minipage}[c]{.288\linewidth}\includegraphics[width=\linewidth]{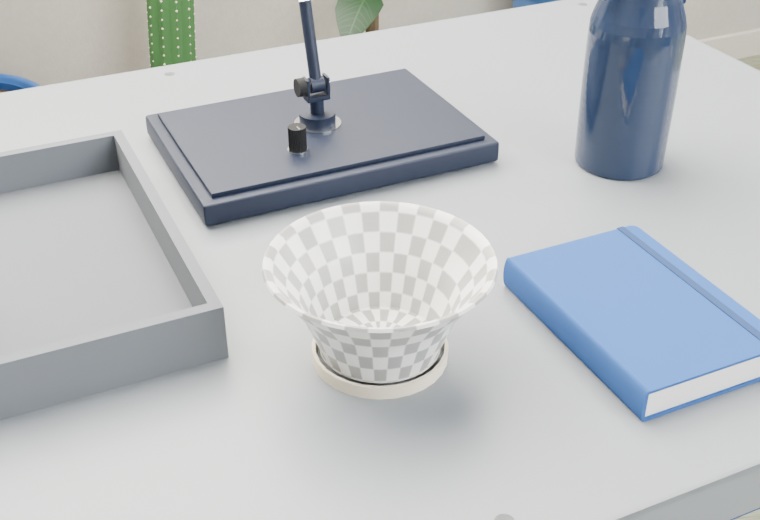}\end{minipage}
\excap{\textbf{Two named worktables in a furnished studio.} The routes begin outside the 0.90\,m doorway. The close-ups show the requested mug and bowl at their respective tables. The bowl is 18.0\,cm across and its interior reaches 7.74\,cm below the rim.}{fig:s-replay-gallery}
\end{exhibit}
\begin{exhibit}\small
\tabcap{\textbf{Which routes fit a 60\,cm footprint?} We project obstacle bounds 0.05--1.75\,m above the floor onto a 4\,cm grid. Edge clearance is the distance from the path centerline to the nearest projected obstacle, less the 30\,cm base radius.}{tab:s-replay-gallery}
\setlength{\tabcolsep}{7pt}
\begin{tabular}{lcrr}\toprule
Target & Vessel supported & Route length (m) & Min. edge clearance (cm)\\\midrule
Worktable 1 & Mug & 5.09 & 3.5\\
Worktable 2 & Bowl & 4.82 & 3.4\\\bottomrule
\end{tabular}
\end{exhibit}

\begin{exhibit}
\begin{minipage}[t]{.43\linewidth}\vspace{0pt}\centering
\includegraphics[width=\linewidth]{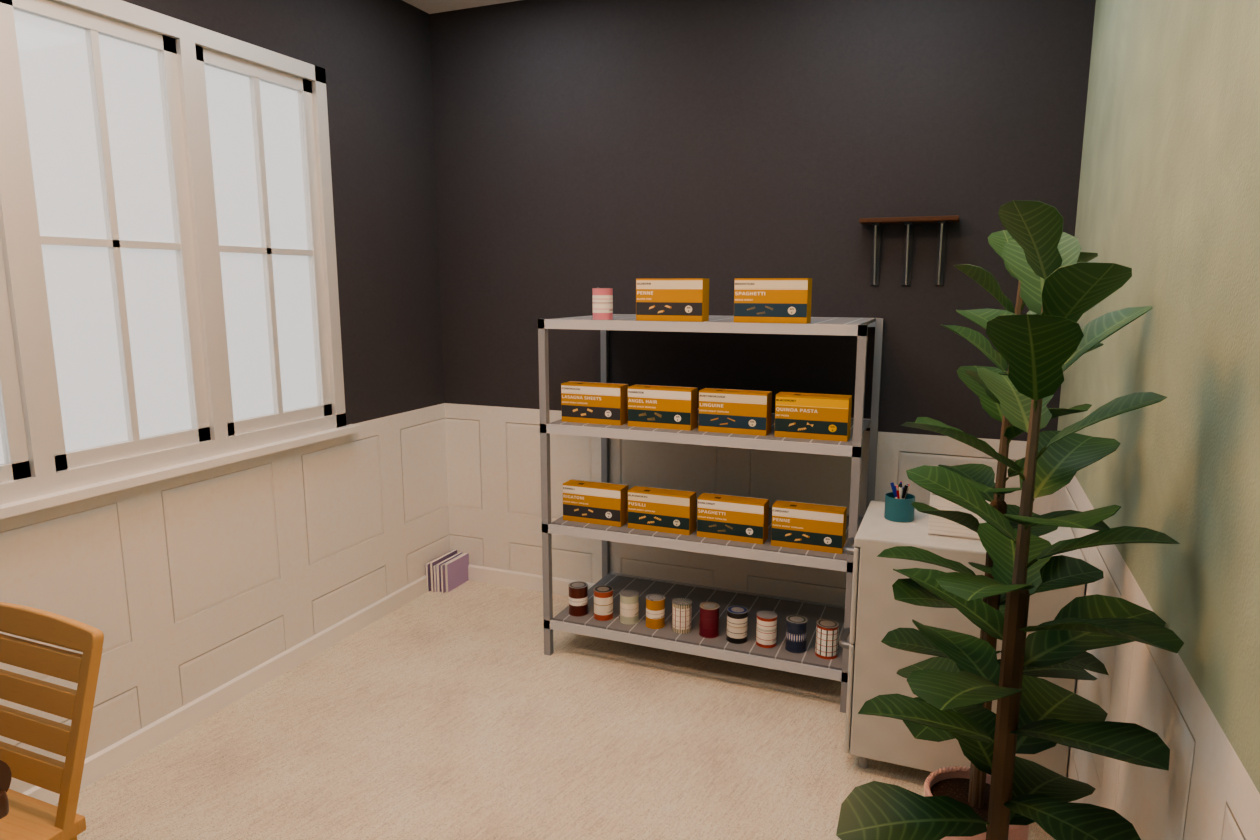}\\[2pt]
\includegraphics[width=\linewidth]{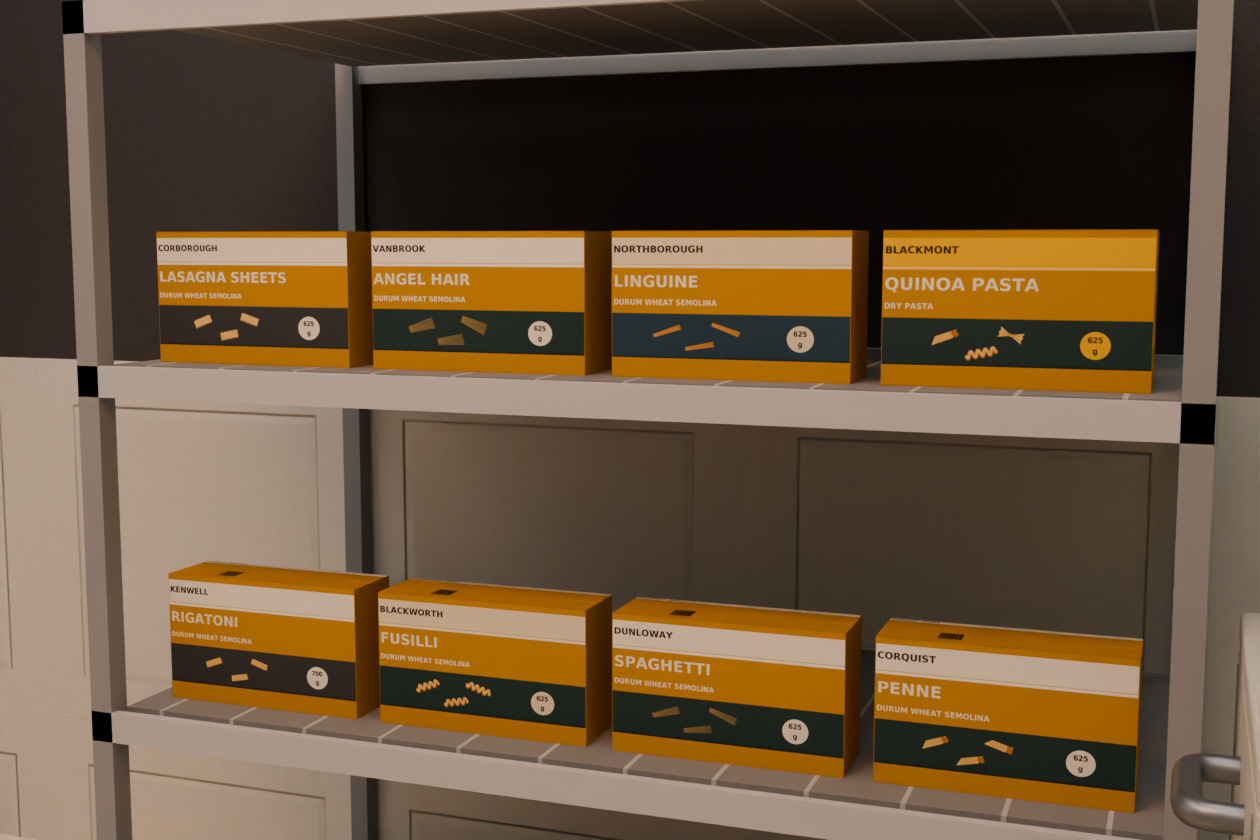}
\end{minipage}\hspace{.013\linewidth}
\begin{minipage}[t]{.485\linewidth}\vspace{0pt}\centering
\includegraphics[width=\linewidth]{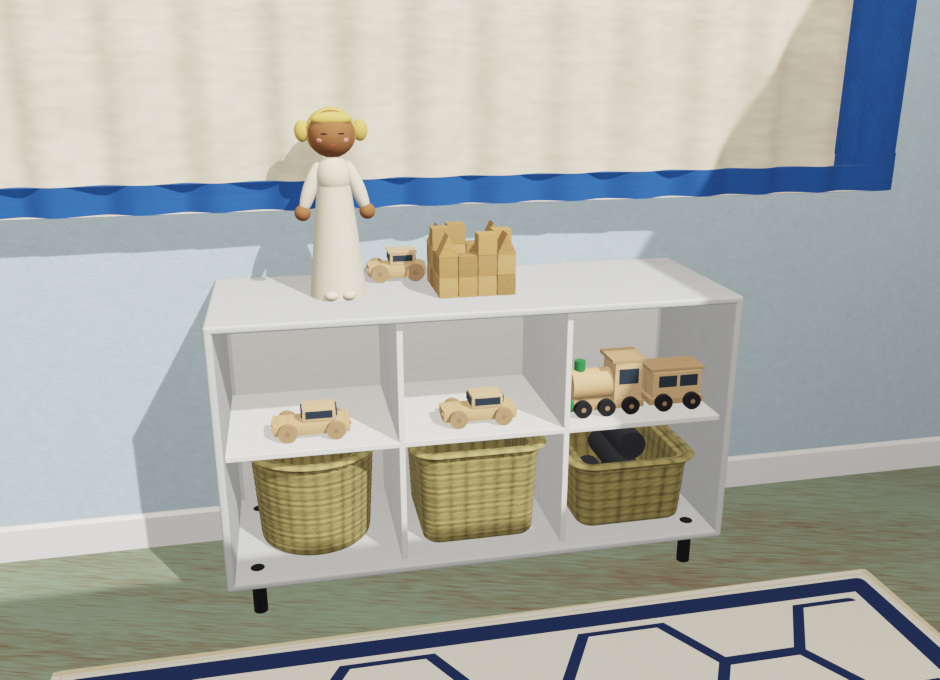}\\[2pt]
\includegraphics[width=.49\linewidth]{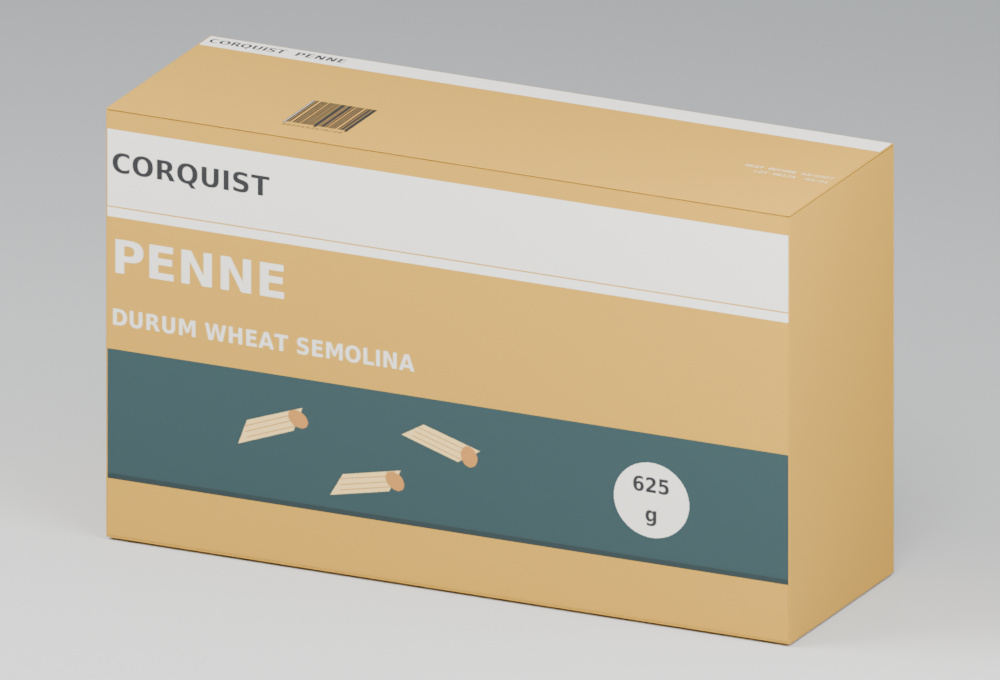}\hfill
\includegraphics[width=.49\linewidth]{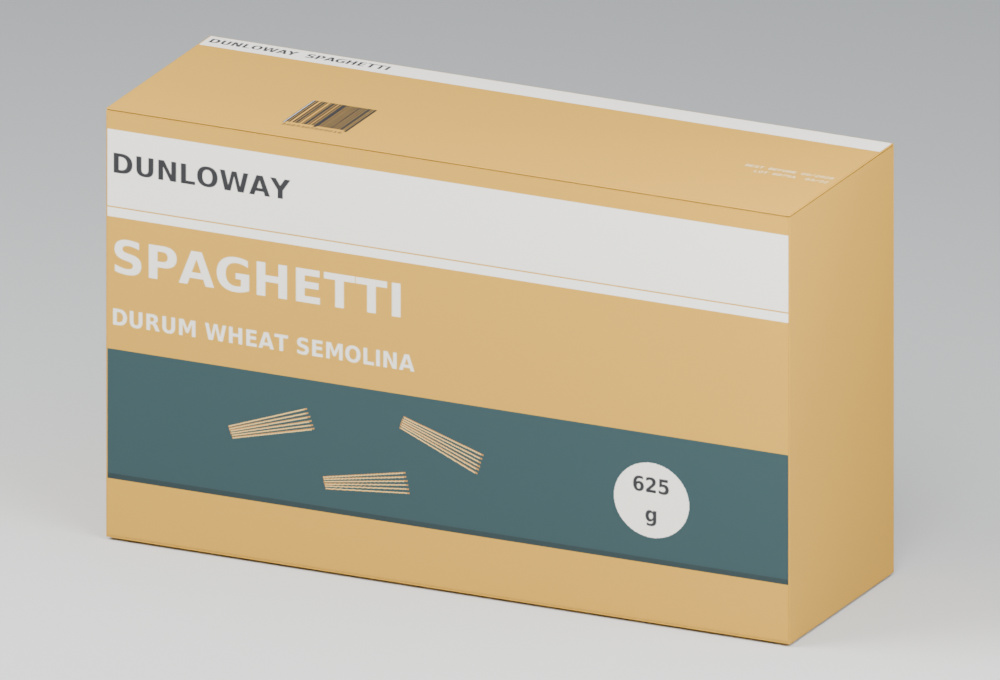}
\end{minipage}
\excap{\textbf{Do the requested objects share the intended shelf?} At left, a pantry program names ten dry pasta products. The 40-object export contains all ten, spread across several levels despite the request for a single pasta shelf. Individual penne and spaghetti cartons appear at lower right. Upper right, a children's-room program places three 28\,cm-wide baskets into separate bays of a six-compartment shelf. A doll, car and blocks rest on the same unit.}{fig:s-pantry-products}
\end{exhibit}

\clearpage
\subsection{Asset Coverage Across 20 Scene Types}\label{sec:s-prompts}
How much of one procedural library do diverse interiors draw on? Across 20 scene types and three seeds per type (Table~\ref{tab:prompts}), 342 of 903 available templates served requests, 70 only once. The top 50 covered 64\% of 3,948 matches and 93 covered 80\%. Of 555 requests outside template coverage, 483 used custom assets, 56 matched the wrong template, 11 missed and five failed size checks. The exported worlds retained 454 custom IDs and two~wrong-template~IDs.
\begin{exhibit}\small
\tabcap{\textbf{All benchmark prompts.} Each fraction counts template-served requests across three seeds, including flagged matches. Custom cards count only in the denominator. Separate default-fill batches served 1,620/1,684.}{tab:prompts}
\setlength{\tabcolsep}{3pt}\begin{ptfit}\def\prompttextwidth{.695\linewidth}\begin{tabular}{@{}lrr p{\prompttextwidth}@{}}
\toprule
Scene & m$^2$ & Served & Prompt \\
\midrule
bedroom & 14 & 80/83 & a 14 m$^2$ bedroom with a double bed, two nightstands, a wardrobe and a small desk \\
living room & 28 & 190/201 & a 28 m$^2$ living room with a sofa, armchairs, a coffee table, a TV wall and bookshelves \\
kitchen & 12 & 100/115 & a 12 m$^2$ kitchen with an L-shaped counter, fridge, hob, sink and a small breakfast table \\
bathroom & 7 & 49/55 & a 7 m$^2$ bathroom with a bathtub, toilet, vanity basin and towel rail \\
dining room & 18 & 66/78 & an 18 m$^2$ dining room with a six-seat dining table, a sideboard and a pendant light \\
home office & 10 & 93/99 & a 10 m$^2$ home office with a desk, an ergonomic chair, bookshelves and a reading chair \\
kids room & 12 & 70/83 & a 12 m$^2$ kids' bedroom with a single bed, toy storage, a play rug and a study desk \\
studio apartment & 35 & 208/250 & a 35 m$^2$ studio apartment with a sleeping area, kitchenette, dining nook and a sofa corner \\
apartment 3bed & 110 & 619/715 & a 110 m$^2$ three-bedroom apartment with an entrance hall, an open kitchen and living area, a master bedroom, two kids' bedrooms and two bathrooms \\
hotel room & 28 & 147/168 & a 28 m$^2$ hotel room with a king bed, a work desk, a lounge chair, a minibar and an en-suite bathroom \\
office open plan & 320 & 522/570 & a 320 m$^2$ open-plan office with 40 workstations, two meeting rooms, a pantry and a lounge area \\
meeting room & 30 & 54/56 & a 30 m$^2$ meeting room with a 12-seat conference table, a display screen and a credenza \\
classroom & 65 & 143/157 & a 65 m$^2$ primary-school classroom for 24 pupils with a teacher's desk, whiteboard and reading corner \\
library & 180 & 185/195 & a 180 m$^2$ public library reading room with bookshelf stacks, reading tables, lounge chairs and a circulation desk \\
restaurant & 200 & 419/458 & a 200 m$^2$ restaurant with a dining hall of 16 tables, a bar counter and a commercial kitchen \\
coffee shop & 80 & 178/225 & an 80 m$^2$ coffee shop with an espresso counter, pastry display, 10 small tables and a window bar \\
retail store & 120 & 259/370 & a 120 m$^2$ clothing boutique with garment racks, display tables, fitting rooms and a checkout counter \\
supermarket & 350 & 280/290 & a 350 m$^2$ supermarket with grocery aisles of shelving gondolas, refrigerated coolers, a produce section and four checkout lanes \\
hospital ward & 60 & 141/171 & a 60 m$^2$ four-bed hospital ward with bedside cabinets, curtains, visitor chairs and a nurse's station \\
gym & 250 & 145/164 & a 250 m$^2$ fitness centre with treadmills, exercise bikes, a free-weights area with racks and benches, and a stretching zone \\
\bottomrule
\end{tabular}
\end{ptfit}
\end{exhibit}
\begin{exhibit}
\includegraphics[width=.77\linewidth]{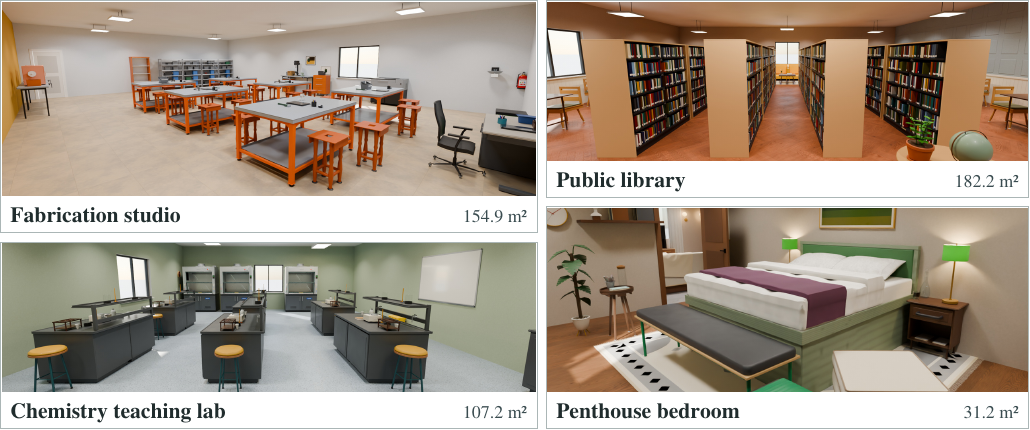}
\excap{\textbf{Eye-level views of four generated interiors.} Islands divide the fabrication floor into work areas. Shelves form the library aisles, and stools face the service benches in the teaching lab. The bedroom shows the bed, layered linens and storage inside the penthouse. Labels give the floor area of each space.}{fig:s-gallery}
\end{exhibit}

\clearpage
\subsection{Independent Scene Requests With A Fixed Library}\label{sec:s-independent}
Can a fixed library serve new combinations of objects, quantities and materials? A model without project context proposed 20 residential and 20 other indoor requests. We fixed the interface, library and protocol and ran each once at seed 1. Seven household controls shared the machine, settings and eight-view scoring procedure.

\begin{exhibit}\small
\tabcap{\textbf{From an authored request to a world that runs in MuJoCo.} Entries average over prompts. Brackets give 95\% intervals from 10,000 bootstrap samples of whole prompts. The last column subtracts the household mean, in percentage points for rates. The seven comparison prompts are all residential.}{tab:frozen40-outcomes}
\setlength{\tabcolsep}{4pt}\renewcommand{\arraystretch}{.96}
\begin{tabular}{@{}lrrr@{}}
\toprule
Endpoint & Independent ($n=40$) & Household ($n=7$) & Difference \\
\midrule
Export loads and steps (\%) & 100.0\enspace[100.0, 100.0] & 100.0\enspace[100.0, 100.0] & 0.0\enspace[0.0, 0.0] \\
Physical test passes (\%) & 75.0\enspace[60.0, 87.5] & 85.7\enspace[57.1, 100.0] & -10.7\enspace[-35.0, 22.9] \\
Final compiler check accepts (\%) & 72.5\enspace[57.5, 85.0] & 85.7\enspace[57.1, 100.0] & -13.2\enspace[-37.5, 20.4] \\
\addlinespace[2pt]
Asset requests & 79.0\enspace[65.4, 93.8] & 45.3\enspace[31.4, 60.6] & 33.8\enspace[12.8, 54.0] \\
PartKit template (\%) & 86.9\enspace[84.0, 89.3] & 87.5\enspace[81.6, 92.6] & -0.6\enspace[-6.5, 5.8] \\
Custom card (\%) & 11.9\enspace[9.7, 14.6] & 12.5\enspace[7.4, 18.4] & -0.6\enspace[-6.9, 5.2] \\
Procedural fallback (\%) & 0.40\enspace[0.16, 0.66] & 0.00\enspace[0.00, 0.00] & 0.40\enspace[0.16, 0.66] \\
No asset returned (\%) & 0.79\enspace[0.48, 1.14] & 0.00\enspace[0.00, 0.00] & 0.79\enspace[0.48, 1.14] \\
\addlinespace[2pt]
Authored objects & 113.3\enspace[90.6, 138.0] & 51.0\enspace[34.0, 70.1] & 62.3\enspace[32.6, 92.3] \\
Exported authored objects & 105.5\enspace[84.3, 129.1] & 48.4\enspace[31.9, 66.4] & 57.0\enspace[28.9, 85.5] \\
Authored objects exported (\%) & 92.6\enspace[90.2, 94.8] & 94.6\enspace[90.8, 97.9] & -1.9\enspace[-6.1, 2.5] \\
Lost authored objects & 7.8\enspace[4.7, 11.6] & 2.6\enspace[1.0, 4.4] & 5.2\enspace[1.6, 9.4] \\
Articulated objects & 20.8\enspace[15.8, 26.6] & 5.4\enspace[2.7, 9.0] & 15.3\enspace[9.2, 21.8] \\
Hinges & 50.8\enspace[35.0, 69.7] & 6.9\enspace[2.9, 11.4] & 43.9\enspace[27.2, 63.4] \\
Slides & 30.7\enspace[23.3, 38.9] & 8.3\enspace[3.3, 16.9] & 22.4\enspace[11.2, 32.8] \\
\addlinespace[2pt]
Objects in collision & 0.42\enspace[0.17, 0.70] & 0.29\enspace[0.00, 0.86] & 0.14\enspace[-0.52, 0.62] \\
Objects in collision (\%) & 0.43\enspace[0.14, 0.82] & 1.43\enspace[0.00, 4.29] & -0.99\enspace[-3.97, 0.70] \\
Unstable free bodies & 0.35\enspace[0.07, 0.72] & 0.00\enspace[0.00, 0.00] & 0.35\enspace[0.07, 0.72] \\
Unstable free bodies (\%) & 0.45\enspace[0.08, 1.04] & 0.00\enspace[0.00, 0.00] & 0.45\enspace[0.08, 1.04] \\
Physical defects & 0.80\enspace[0.40, 1.27] & 0.29\enspace[0.00, 0.86] & 0.51\enspace[-0.21, 1.15] \\
\addlinespace[2pt]
Named checklist rows satisfied (\%) & 63.2\enspace[53.8, 72.0] & 100.0\enspace[100.0, 100.0] & -36.8\enspace[-46.2, -28.0] \\
\addlinespace[2pt]
\multicolumn{4}{@{}l}{\textit{Eight-view visual scores (Sonnet 4.6, 1--10)}}\\ Realism & 6.30\enspace[6.08, 6.53] & 7.00\enspace[7.00, 7.00] & -0.70\enspace[-0.93, -0.47] \\
Functionality & 6.33\enspace[6.05, 6.58] & 6.57\enspace[6.14, 6.86] & -0.25\enspace[-0.71, 0.21] \\
Prompt adherence & 6.25\enspace[5.83, 6.67] & 7.29\enspace[6.57, 7.86] & -1.04\enspace[-1.78, -0.23] \\
Richness & 6.22\enspace[5.92, 6.53] & 6.43\enspace[5.86, 6.86] & -0.20\enspace[-0.79, 0.44] \\
Mean of four visual scores & 6.28\enspace[6.02, 6.51] & 6.82\enspace[6.46, 7.14] & -0.55\enspace[-0.97, -0.10] \\
\addlinespace[2pt]
\multicolumn{4}{@{}l}{\textit{Generation on the same machine}}\\ Elapsed time (s) & 296.6\enspace[258.4, 338.5] & 220.1\enspace[165.9, 283.3] & 76.5\enspace[0.6, 145.5] \\
Generation cost (US\$) & 0.57\enspace[0.46, 0.68] & 0.37\enspace[0.27, 0.51] & 0.20\enspace[0.02, 0.35] \\
\addlinespace[2pt]
\multicolumn{4}{@{}l}{\textit{Eight-view visual scores (Sonnet 5.5, 1--10)}}\\
Realism & 5.38\enspace[5.15, 5.60] & 6.00\enspace[6.00, 6.00] & -0.62\enspace[-0.85, -0.40]\\
Functionality & 5.33\enspace[5.10, 5.55] & 5.71\enspace[5.43, 6.00] & -0.39\enspace[-0.78, 0.02]\\
Prompt adherence & 5.47\enspace[5.08, 5.88] & 7.43\enspace[7.14, 7.86] & -1.95\enspace[-2.49, -1.42]\\
Richness & 5.90\enspace[5.65, 6.12] & 6.14\enspace[6.00, 6.43] & -0.24\enspace[-0.61, 0.07]\\
Mean of four visual scores & 5.52\enspace[5.28, 5.74] & 6.32\enspace[6.18, 6.50] & -0.80\enspace[-1.09, -0.53]\\\bottomrule\end{tabular}

\end{exhibit}

\paragraph{Where do objects go?} Templates served 2,792 of 3,162 asset requests, including 111 flagged matches. Custom cards served 331, procedural geometry supplied 12 and 27 returned no asset. The builder reported no template 37 times. Of these, 32 received custom cards and 31 retained their ID at export. Of 4,532 authored objects, 4,218 kept their identity, three merged and 311 were lost.

\paragraph{Which exports pass which checks?} All 40 worlds stepped in MuJoCo. The compiler accepted 29, the physical test passed 30 and 28 passed both. The 28 retained 2,460 of 2,583 authored IDs (95.2\%). Seven satisfied every compiler-enumerated item check. Of 158 listed items, 95 were marked satisfied and 23 were unchecked. Among the 11 compiler rejections, eight had object collisions. The others had an unsupported bar, a blocked entrance or stock intersecting shelves. A warehouse passed the compiler, but its roller joint drifted during the two-second hold.

\clearpage
\subsection*{How Does Performance Vary With The Request?}
Table~\ref{tab:frozen40-strata} groups the same 40 requests by domain, length and room count. Two of six explicit multi-room requests passed the physical test. In nine other requests the author chose a multi-room plan without an explicit room count.

\begin{exhibit}
\includegraphics[width=\linewidth]{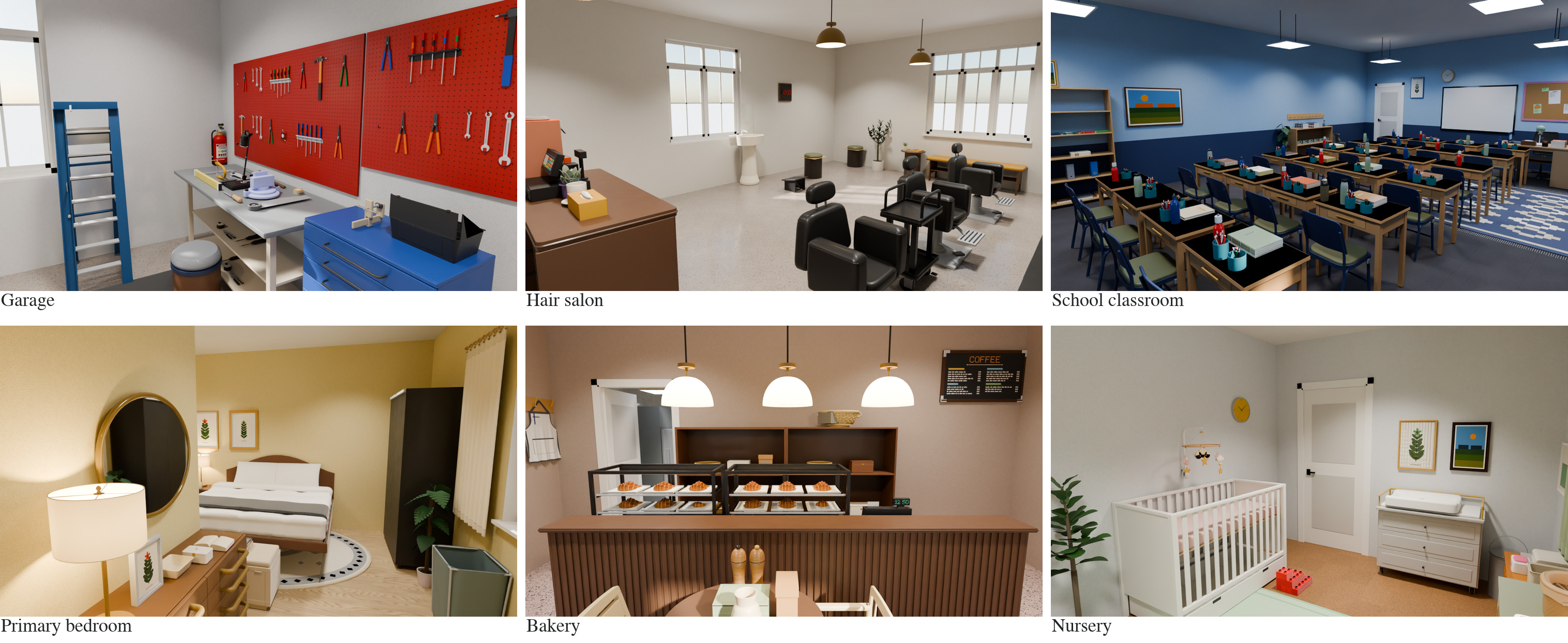}
\excap{\textbf{Six interiors from the independent requests.} The garage and school organize equipment around work surfaces. The salon and bakery must also provide public circulation. The bedroom and nursery illustrate residential prompts from the same set. Table~\ref{tab:frozen40-outcomes} uses the original eight-view images.}{fig:s-independent-rooms}
\end{exhibit}

\begin{exhibit}\small
\tabcap{\textbf{What changes across the 40 independent prompts?} Counts refer to distinct prompts. The same prompt appears once within each grouping. Template and fallback are shares of asset requests. The visual mean averages four Sonnet~4.6 scores. The last row gives the seven household prompts for reference.}{tab:frozen40-strata}
\setlength{\tabcolsep}{4pt}\begin{tabular}{@{}lrrrrrr@{}}\toprule
Group & $n$ & Physics pass (\%) & Template (\%) & Fallback (\%) & Checklist (\%) & Visual mean \\
\midrule

Short & 13 & 77 & 83.7 & 0.34 & 71.8 & 6.40 \\
Medium & 13 & 85 & 87.8 & 0.58 & 72.0 & 6.08 \\
Long & 14 & 64 & 89.0 & 0.28 & 47.1 & 6.34 \\
\addlinespace[2pt]
Residential & 20 & 75 & 85.8 & 0.53 & 62.8 & 6.21 \\
Other indoor & 20 & 75 & 88.0 & 0.26 & 63.7 & 6.34 \\
\addlinespace[2pt]
One requested room & 34 & 82 & 86.4 & 0.41 & 62.2 & 6.23 \\
Several requested rooms & 6 & 33 & 89.5 & 0.33 & 69.1 & 6.54 \\
\addlinespace[2pt]
One planned room & 25 & 88 & 86.4 & 0.44 & 58.6 & 6.28 \\
Several planned rooms & 15 & 53 & 87.8 & 0.33 & 70.9 & 6.27 \\
\addlinespace[2pt]
All rooms with recipes & 37 & 76 & 87.1 & 0.33 & 62.9 & 6.30 \\
Mixed recipe coverage & 3 & 67 & 84.5 & 1.25 & 67.5 & 5.92 \\
Household comparison & 7 & 86 & 87.5 & 0.00 & 100.0 & 6.82 \\
\bottomrule\end{tabular}

\end{exhibit}

\paragraph{How much of the vocabulary is new?} Of the 68 generated rooms, 65 used an existing recipe. The three exceptions were circulation spaces in otherwise covered scenes. The requests therefore probe new combinations, quantities and materials within familiar room types. We grouped requests of $<15$, 15--35 and $>35$ words as short, medium~and~long.

\paragraph{Eight collision cases.} In the hotel a bed intersected a wardrobe. In the library two coats overlapped. The apartment placed a chair inside its kitchen table, and the farmhouse placed a range hood through a shelf. The bedroom suite and the one-floor house each had a towel intersect a vanity item. In the startup office a curtain intersected a flip chart, and in the townhouse a book intersected a plate. The apartment also had a blocked entrance.

\paragraph{When the model selects no key.} Of 178 such requests, 78 received a rule-selected template in the export, 73 a custom asset and two procedural geometry. The other 25 were absent.

\clearpage
\section{Articulated Mechanisms And Robot Tasks}\label{sec:s-robots}
We test whether \sys{} exports are simulation-ready by running robot tasks in furnished rooms. A mobile arm carries a candlestick across a living room in MuJoCo. In Isaac Sim, a robot moves a spoon from a sideboard to the dining table. Two kitchen trials check what supports a released lemon and whether a plate stays upright after the dishwasher closes.

\subsection{Joint Motion And Support After Release}\label{sec:s-visual-joint}
\begin{exhibit}
\begingroup
\setlength{\tabcolsep}{1.5pt}%
\begin{tabular}{@{}lccc@{}}
 & At rest & Held open & Five seconds later\\[2pt]
\sys{} & \raisebox{-.46\height}{\includegraphics[width=.165\linewidth]{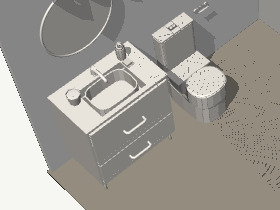}} & \raisebox{-.46\height}{\includegraphics[width=.165\linewidth]{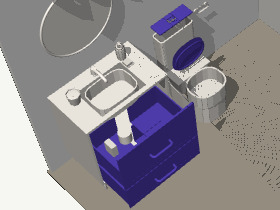}} & \raisebox{-.46\height}{\includegraphics[width=.165\linewidth]{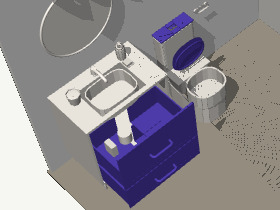}}\\
SceneSmith & \raisebox{-.46\height}{\includegraphics[width=.165\linewidth]{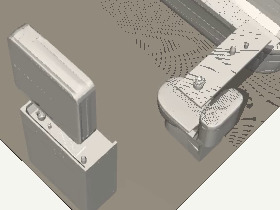}} & \raisebox{-.46\height}{\includegraphics[width=.165\linewidth]{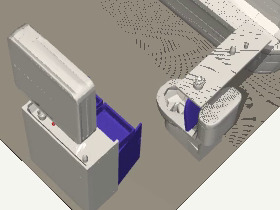}} & \raisebox{-.46\height}{\includegraphics[width=.165\linewidth]{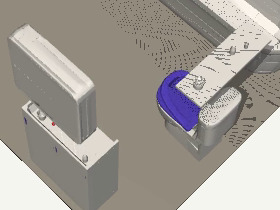}}
\end{tabular}
\endgroup
\excap{\textbf{Two benchmark vanities after release in MuJoCo.} Both systems received the same bathroom prompt. Violet marks the parts pulled together and held open for one second. Five seconds after release, the \sys{} drawers remain open and the spring has closed the SceneSmith drawer.}{fig:s-visual-joint}
\end{exhibit}

\paragraph{Can a joint open and stay open?} A closer can shut a drawer that opened under load. In Table~\ref{tab:s-visual-joint}, we exclude the room shell and push each limited hinge or slider from rest toward its farther limit for \SimAPushS\,s (\SimAHingeNm\,N\,m per hinge, \SimASlideN\,N per slider), release it for \SimAHoldS\,s, then repeat with springs and closers disabled.
\begin{exhibit}\small\renewcommand{\arraystretch}{.96}
\tabcap{\textbf{Joint response across seven prompts.} Reach halfway counts joints that cover at least half the target travel. Stay open counts those that give back at most \SimAStaysPct\% of that travel after release (79 of 107 for \sys{} in MuJoCo). Counting travel beyond twice the target as a miss gives 95/119 for \sys{} and 12/28 for SceneSmith as exported in MuJoCo. No Isaac Sim joint traveled that far.}{tab:s-visual-joint}
\begin{tabular}{llrrrr}\toprule
 & & \multicolumn{2}{c}{MuJoCo} & \multicolumn{2}{c}{Isaac Sim}\\
System & Springs and closers & Reach halfway & Stay open & Reach halfway & Stay open\\\midrule
\sys{} & As exported & 107/119 & 79/107 & 106/119 & 80/106\\
 & Removed & 109/119 & 94/109 & 111/119 & 96/111\\
SceneSmith & As exported & 13/28 & 0/13 & 13/28 & 0/13\\
 & Removed & 23/28 & 22/23 & 23/28 & 22/23\\\bottomrule
\end{tabular}
\end{exhibit}

\begin{exhibit}
\begingroup
\includegraphics[viewport=0 0 250 113.636,clip,width=.308\linewidth]{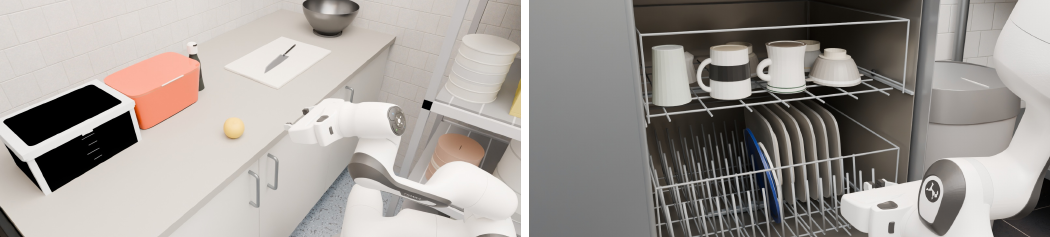}\hspace{1pt}%
\includegraphics[viewport=86 28 140 84.9,clip,width=.132\linewidth]{figures/cvpr/supp/kitchen_cycles_context.pdf}\hspace{8pt}%
\includegraphics[viewport=254 0 504 113.636,clip,width=.308\linewidth]{figures/cvpr/supp/kitchen_cycles_context.pdf}\hspace{1pt}%
\includegraphics[viewport=345 2 399 58.9,clip,width=.132\linewidth]{figures/cvpr/supp/kitchen_cycles_context.pdf}
\endgroup
\excap{\textbf{Where the load goes after release.} Each scene is paired with a detail from the same frame. On the left the lemon rests on the counter with the Franka clear. On the right the blue plate stands among six others in the retracted rack. The scripted tasks start with the refrigerator open or the plate grasped and the rack extended.}{fig:s-appliance-chains}
\end{exhibit}

\paragraph{Did the load stay supported?} After the 4.32\,m transfer, the counter carried at least 1.40\,N for four seconds with zero finger force. A shallower approach recovered a missed grasp at $+12$\,mm. The frozen policy succeeded at $\pm6$\,mm and missed at $+16$\,mm. Six plates settled for 1.5\,s before the Franka loaded a seventh at offsets of $-25$, 0 and $+25$\,mm. Throughout the final 2\,s, the rack floor and at least two tines supported the plate. Its tilt stayed within $13.2^\circ$ of vertical and the door within $0.01^\circ$ of closed. The 5,680 dishwasher control frames show no robot contact with unrelated furniture.

\paragraph{Transfer across appliance widths.} The same controller located the door edge on four alternative appliance widths. At 55\,cm, shifting two loose cups 2 and 6\,mm within the upper basket cleared the housing. Both stayed supported and the complete load succeeded. At 50\,cm the stock did not fit. The 65 and 70\,cm models overlapped the fryer.

\clearpage
\subsection{Robot Policies In Furnished Rooms}\label{sec:s-ers}
Can a mobile arm reach and move objects in a furnished room? All \EXPortTVN{} exports loaded in MuJoCo, Genesis and Isaac Sim. At most \EXPortTVIsMoved{}/\EXPortTVFree{} free bodies moved over 2\,cm in 5\,s at rest. A fixed hash selected up to three grasp sites per household. A Franka reached 9/21 sites in five of seven rooms and 3/18 in a second generation. We tested up to 12 base poses per site and required five approach samples within 1\,cm, $10^\circ$ and 1\,mm penetration. Figure~\ref{fig:s-spoon} follows two separate object transfers.

\begin{exhibit}
\includegraphics[width=.483\linewidth]{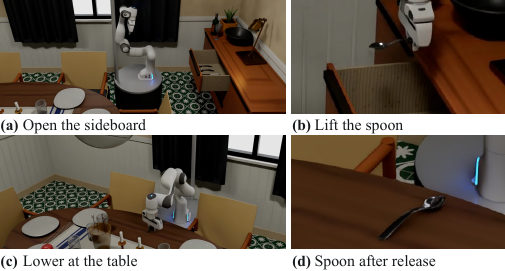}\hfill
\includegraphics[width=.499\linewidth]{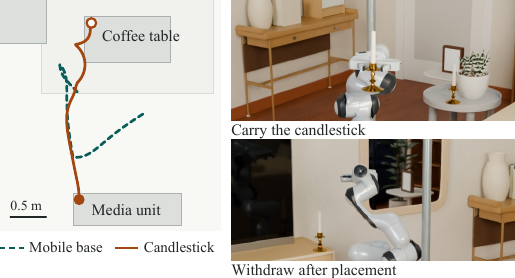}
\excap{\textbf{Mobile manipulation in two furnished rooms.} In the Isaac Sim dining room (left), a Franka opens the sideboard and places the spoon on the dining table. Two seconds later, spoon and tabletop meet at 0.750\,m. In the MuJoCo living room (right), the dashed line tracks the mobile base and the solid line tracks the candlestick. Its two resting places are 2.47\,m apart in plan. During the last 2\,s of simulated time in this excerpt, its underside stays at 0.650\,m and only the cabinet touches it.}{fig:s-spoon}
\end{exhibit}

\noindent\textbf{The same dining-room instruction in two simulators.} Using fixed skills and simulator state, Opus~5.5 wrote one program per trial. The lamp switched on and the spoon reached the table in 5/5 MuJoCo and 3/3 Isaac Sim trials. Of those, 4/5 and 2/3 also attained the requested lamp-head angle and passed the full task.

\pairtext{\textbf{Opening and placing in six worlds.} In preregistered Isaac Sim trials, Haiku~4.5 used fixed skills to open 4/13 joints (95\% interval 9--61\%) and place 0/3 objects (0--71\%) after settling. All 13 joints opened under direct MuJoCo actuation. Five openings failed at the inverse-kinematics step (one drawer stopped at 46\% open), two missed the handle, one lacked a route and one joint was blocked.}
{\textbf{Refrigerator to table in an adapted studio.} In a separate Isaac Sim apartment (seed~2), we removed two dining chairs, cleared the table and stocked the refrigerator with a gripper-sized soda can and juice carton. From five distinct starting poses, a wheeled Franka running Opus~5.5 programs delivered both items in 5/5 trials. After the robot stopped, the bottom of each item and the tabletop beneath it measured 0.750\,m in every trial.}

\subsection{Object Transfer With A Fixed Program}
Can the same program lift and place different objects? After a scripted caf\'e trial, we fixed two tasks. Haiku~4.5 wrote one program for both batches using eight arm and gripper skills and supplied base poses, targets and destinations. Success required a bilateral friction grasp, a 5.5\,cm lift, release within 5.5\,cm of the goal and two seconds at rest on the support.

\begin{exhibit}
\begin{minipage}[c]{.685\linewidth}
\includegraphics[width=\linewidth]{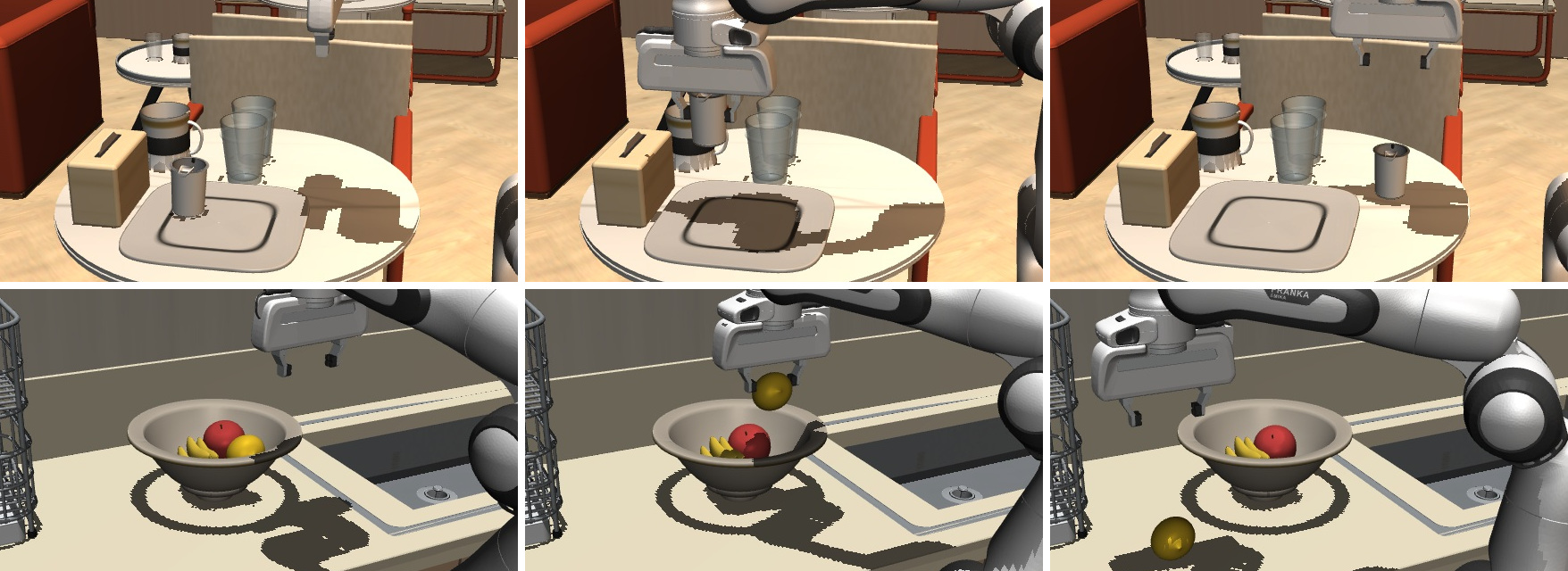}
\end{minipage}\hfill
\begin{minipage}[c]{.297\linewidth}\raggedright
\excap{\textbf{Lift and release.} The creamer (top) and lemon (bottom) rose 11.8 and 11.5\,cm and settled 0.24\,mm and 2.0\,cm from their goals. The grinder and vinegar bottle slipped. The base overlapped a stool at the start of the grinder trial. Each batch passed 1/2.}{fig:s-policy-transfers}
\end{minipage}
\end{exhibit}

\noindent\textbf{Video guide.} The arXiv ancillary files include \texttt{ScenePress\_video.mp4}. In the opening sequence, source lines point to the bedroom furniture they place. At 0:44 the bath bridge leads into the vanity hinge test. PartKit shows cabinet variants (1:16), refrigerator doors and drawers (1:39), and eight articulated assets (1:48). The robot chapter opens with the candlestick transfer at 2:00. The robot takes a lemon from the refrigerator at 2:16 and loads the dishwasher at 2:33. The scene gallery begins at 2:53.

\clearpage
\subsection{Why Check Grasp And Release During Object Transfer?}\label{sec:s-kitchen-transfer}
A bottle can reach the goal during transport and slip as the fingers open. We use contact forces and the settled pose to locate the failure. We ran three conditions once per object with the same Haiku program and supplied simulator state. Each task used one starting base pose, which contact could displace.

\begin{exhibit}
\includegraphics[width=.75\linewidth]{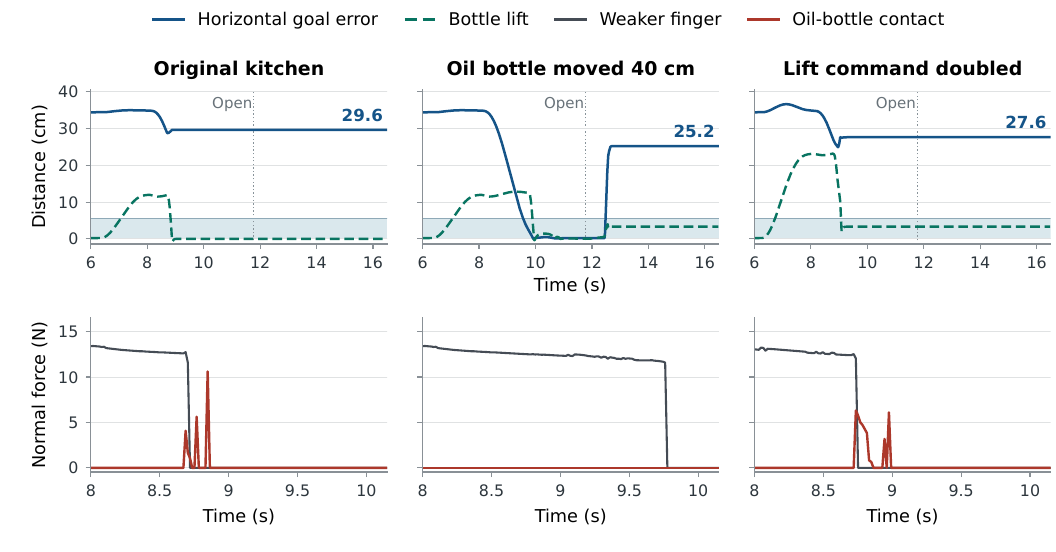}
\excap{\textbf{Contact, transport and release in the same simulated kitchen.}
Top: height above the initial pose (dashed), horizontal goal error (solid), tolerance (shaded) and commanded release (dotted). Bottom: MuJoCo contact forces at the weaker finger and the neighboring oil bottle. In the original scene the bottles touched 32\,ms before the grasp failed. Moving the oil bottle let the target pass within 0.47\,mm of the mark, but a contact impulse displaced it during release. Doubling the commanded lift also missed the goal.}{fig:s-vinegar-contact}
\end{exhibit}

\begin{exhibit}\small
\tabcap{\textbf{Which change affects grasp, lift or placement?} Goal error is horizontal distance after two seconds at rest. A grasp tick is a 16\,ms sample during lift or transfer with both fingers loaded and no other body touching the target.}{tab:s-kitchen-transfer}
\begin{tabular}{llrrrr}\toprule
Object & Single change from original & Peak lift (cm) & Grasp ticks & Goal error (cm) & Passed\\\midrule
Grinder & Original scene & 2.86 & 0 & 41.32 & No\\
 & Move obstructing stool & 6.43 & 0 & 6.10 & No\\
 & Rotate wrist $90^\circ$ & 2.87 & 0 & 39.60 & No\\\midrule
Vinegar & Original scene & 11.99 & 136 & 29.64 & No\\
 & Move adjacent oil bottle 40\,cm & 11.99 & 204 & 25.22 & No\\
 & Raise lift command from 13 to 26\,cm & 23.14 & 92 & 27.65 & No\\\bottomrule
\end{tabular}
\end{exhibit}
Moving the stool reduced base drift from 66.9 to 0.24\,cm. A slower obstacle-aware transfer still passed two of four tasks. Lemon error fell from 1.98 to 0.62\,cm. The vinegar still slipped.

\begin{exhibit}
\begin{minipage}[c]{.60\linewidth}
\includegraphics[width=\linewidth]{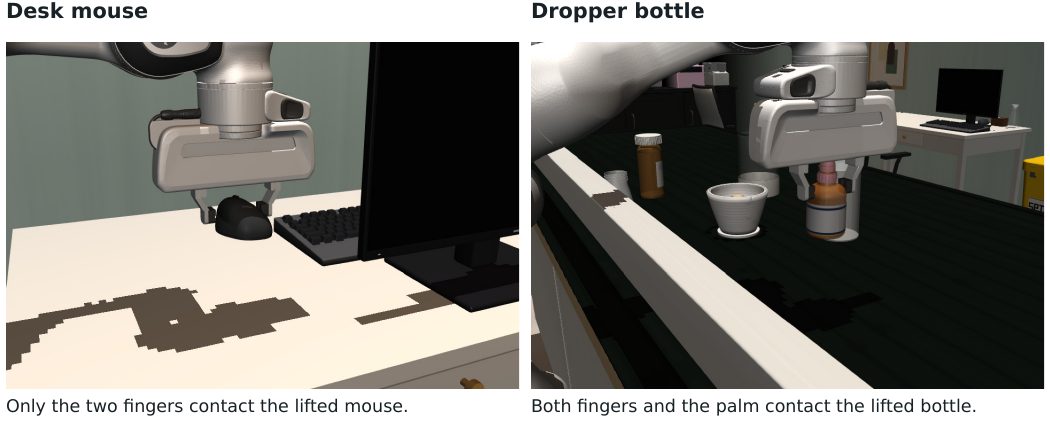}
\end{minipage}\hfill
\begin{minipage}[c]{.375\linewidth}\raggedright
\textbf{Does the gripper hold the load?} Screening 574 objects in four rooms yielded four trials in one lab, with supplied starts and goals. Two mice passed. Both bottles touched the palm. Moving each loaded workstation and goal $\pm$10\,cm gave 4/8 transfers. Two also had no new robot or workstation overlap at reset. Every target remained supported for~two~seconds.
\end{minipage}
\excap{\textbf{A precise final position can conceal palm contact.} The first mouse and bottle in the fixed task order are shown during lift. The bottle finished 3.11\,mm from its mark despite 12.56\,N of palm contact.}{fig:s-lab-grip}
\end{exhibit}

\end{document}